\documentclass[letterpaper]{article} %
\usepackage{aaai2027}  %
\usepackage[hyphens]{url}  %
\usepackage{graphicx} %
\usepackage{natbib}  %
\usepackage{caption} %
\usepackage{algorithm}
\usepackage{algorithmic}

\usepackage{newfloat}
\usepackage{listings}
\DeclareCaptionStyle{ruled}{labelfont=normalfont,labelsep=colon,strut=off} %
\floatstyle{ruled}
\newfloat{listing}{tb}{lst}{}
\floatname{listing}{Listing}

\usepackage{booktabs}

\usepackage{amsmath,amssymb,amsthm,mathtools}
\usepackage{booktabs,array,enumitem,multirow}
\usepackage{etoolbox}
\AtBeginDocument{%
  \setlength{\abovedisplayskip}{2pt plus 1pt minus 1pt}%
  \setlength{\belowdisplayskip}{2pt plus 1pt minus 1pt}%
  \setlength{\abovedisplayshortskip}{1pt plus 1pt}%
  \setlength{\belowdisplayshortskip}{1pt plus 1pt minus 1pt}%
}
\AfterEndEnvironment{proof}{\vspace{-0.5\baselineskip}}

\newtheorem{theorem}{Theorem}[section]
\newtheorem{proposition}[theorem]{Proposition}
\newtheorem{lemma}[theorem]{Lemma}
\newtheorem{corollary}[theorem]{Corollary}
\newtheorem{definition}[theorem]{Definition}
\newtheorem{remark}[theorem]{Remark}

\newcommand{\E}{\mathbb{E}}
\newcommand{\Prob}{\mathbb{P}}
\newcommand{\1}{\mathbf{1}}
\newcommand{\cB}{\mathcal{B}}
\newcommand{\cG}{\mathcal{G}}
\newcommand{\cT}{\mathcal{T}}
\newcommand{\payoff}[2]{U_{#1,#2}}
\newcommand{\Reg}{\mathrm{Reg}}
\newcommand{\UpReg}{\Reg^{\uparrow}}
\newcommand{\DownReg}{\Reg^{\downarrow}}
\newcommand{\kl}{\mathrm{kl}}

\nocopyright

\title{Auditing Rule-Out Safety at a Decision Threshold}
\author{
    T. Duy Nguyen-Hien \qquad
    Wee Sun Lee
}
\affiliations{

    Department of Computer Science\\ 
    School of Computing\\
    National University of Singapore\\
    duynht@u.nus.edu
}

\begin{document}
\setlength\titlebox{1.8in}
\maketitle
\thispagestyle{plain}

\begin{abstract}

Risk predictors often support threshold policies. Such policies take no action on cases with scores below the decision threshold, where a low average event rate can conceal a narrower interval in which action would be worthwhile. We define rule-out safety relative to a collection of below-threshold score sets, requiring that taking action for cases whose scores lie in any one set cannot reduce the expected cost of false negatives and false positives. To audit this condition, we study how many independent observations from the population are needed to detect a small event-rate excess throughout an unknown interval. When the score distribution is known and continuous, we prove a sample-size lower bound and construct an algorithm with a matching upper bound using confidence bounds for bin event rates. The required sample grows inversely with the fraction of affected cases and the square of the excess, with a logarithmic cost for the unknown location. To cover event-rate excesses that hold only on average, we extend the algorithm to test intervals formed by consecutive bins, with additional logarithmic factors. We also use simultaneous confidence bounds to establish rule-out safety for unions of prespecified score bins at every decision threshold.\looseness=-1
\end{abstract}

\section{Introduction}

Many decisions use a risk score to determine whether to act. Using a threshold policy, a decision maker takes action when the score reaches a threshold, while taking no action below it. In a multistep clinical rule-out pathway, for example, a low risk score may be used to rule patients out from further evaluation. We study when a score justifies such rule-out decisions, leaving the assessment of positive decisions to complementary audits.

The threshold encodes the decision maker's relative tradeoff between false positives and false negatives \cite{vickers_decision_2006,vickers_simple_2019}. Suppose, to a decision maker, an unnecessary action costs \(c_{\rm FP}\) and a missed event costs \(c_{\rm FN}\). The threshold event rate $t$ is determined by the point of cost-indifference to the decision maker: $(1-t)c_{\rm FP}=t c_{\rm FN}$, or $\frac{t}{1-t} = \frac{c_{\rm FP}}{c_{\rm FN}}$. That is, to a decision maker deeming a threshold $t=0.20$ as acceptable, one missed event costs as much as four unnecessary actions. Decision-curve analysis, as often used in clinical decision-making, evaluates a policy by its net benefit: the proportion of the population
with a true positive minus the proportion with a false positive, weighted by $t/(1-t)$. For example, acting on everyone in a population with event rate $q$ has net benefit $q-(1-q)\frac{t}{1-t}$, which is positive if and only if $q>t$.

A common way to assess a rule-out decision is via its negative predictive value ($\mathrm{NPV}$; \citealp{kim_defining_2026,sesia_distributionfree_2026}), the proportion of true negatives among ruled-out patients. For example, \citet{kim_defining_2026} define a rule-out safe zone as an interval of low scores with an NPV high enough to justify ruling patients out. For a decision maker with threshold $t$, this amounts to satisfying $\mathrm{NPV} \geq 1-t$. Meeting this requirement means that taking action for \textit{the entire below-threshold population} would not increase expected net benefit. Acting on everyone below the threshold, however, is a coarse-grained recourse. A large low-risk population with an average event rate at most $t$ can still mask a narrower score interval whose event rate exceeds $t$. A decision maker who observes the score can take action on the subpopulation associated with that interval and increase net benefit, even though acting on the whole below-threshold population would not. 

We therefore define rule-out safety relative to a collection of below-threshold score sets. The policy is rule-out safe relative to this collection if, for each of its sets, acting on the patients with scores in the set would not increase net benefit. If the collection contains only the set of all scores below $t$, the definition recovers the NPV criterion. We prove that rule-out safety for all measurable below-threshold score sets is equivalent to zero one-sided prediction swap regret for the threshold loss.

With finite data, testing rule-out safety is a detection problem. A finite-sample audit must obtain enough observations from the affected interval, distinguish its event rate from $t$, and account for its unknown location. 
We first study intervals whose event rates exceed $t$ by at least $\Delta>0$ at almost every score. Under i.i.d. sampling with a known atomless score distribution, we prove a lower bound on the sample size needed to detect such an interval as $\Delta\to0$ and construct an algorithm with a matching upper bound using Bernoulli--KL confidence bounds on quantile bins. To cover intervals with positive average excess, we extend the algorithm to test intervals formed by consecutive bins, with additional logarithmic factors.\looseness=-1 

For rule-out safety guarantees, we fix a partition independently of the audit sample and construct confidence intervals that cover its bin event rates simultaneously. The reported intervals can then be compared with any decision threshold $t$: every union of bins lying below $t$ whose upper bounds are at most $t$ has a rule-out safety guarantee.

\paragraph{Contributions.}
Our paper makes three contributions.
\begin{enumerate}[leftmargin=1.4em,itemsep=1pt,topsep=2pt]
\item We define rule-out safety relative to a collection of below-threshold score sets, requiring that taking action for cases whose scores lie in any one set cannot increase expected net benefit. When the collection contains every measurable below-threshold set, we prove that rule-out safety is equivalent to zero one-sided prediction swap regret for the threshold task (Section~\ref{sec:model}).
\item We prove that detecting an unsafe interval of mass $m$ whose event rate exceeds $t$ by at least $\Delta$ at almost every score requires order $t(1-t)/(m\Delta^2)$ samples as ${\Delta\to0}$, with an additional logarithmic term for its unknown location. We also construct a quantile-bin Bernoulli--KL algorithm with a matching upper bound (Section~\ref{sec:minimax}). At a fixed threshold, a nested version attains the same sample-size order without knowing $m$, for every $m\ge2^{1-L}$ with the depth $L$ fixed before sampling. Extending the algorithm to intervals formed by consecutive bins covers intervals with positive average excess, with additional logarithmic factors.
\item For a partition fixed independently of the audit sample, we use simultaneous upper confidence bounds to establish rule-out safety for any union of below-threshold bins whose bounds are at most the decision threshold (Section~\ref{sec:certificates}). These guarantees hold simultaneously at every threshold and extend to prespecified overlapping groups.
\end{enumerate}

\paragraph{Related work.}
Our analysis of rule-out safety uses swap regret to evaluate rule-out decisions under a fixed threshold policy, following the game- and decision-theoretic approach to calibration \citep{foster_calibrated_1997}. \citet{hu_predict_2024} quantify the loss from miscalibration in a fixed task through \emph{prediction swap regret}, the maximum gain from remapping predictions under the task's proper scoring rule. For the binary threshold task, prediction remappings under the induced proper scoring rule are equivalent to score-measurable binary action rules. Full swap regret allows arbitrary action remappings \citep{fishelson_full_2025,bairaktari_testable_2026}, whereas proximal regret restricts the deviation family \citep{cai_proximal_2026}. Our upward and downward families impose one-sided restrictions for the threshold task, separating the rule-out comparison below the threshold from the complementary comparison for decisions to take action.

Several calibration notions focus directly on threshold decisions. \citet{sahoo_reliable_2021} introduce threshold calibration for distributional forecasts, characterizing accurate prediction of losses from threshold decisions. \citet{rossellini_can_2025} define cutoff calibration error through residuals over score intervals and show that it is testable and controls regret from monotone re-thresholding. \citet{rothblum_decisionmaking_2023} instead select a threshold to minimize worst-case regret given a bound on predictor miscalibration. Decision calibration and swap omniprediction seek guarantees across decision makers or loss functions \citep{zhao_calibrating_2021,gopalan_swap_2023}, and \citet{lu_sample_2025} give learning algorithms with downstream swap-regret guarantees. For a given predictor, \citet{feng_this_2024} develop tests for strong calibration, and \citet{bairaktari_testable_2026} construct a testable calibration measure with downstream swap-regret guarantees. Our statistical question is how much data are needed to detect a below-threshold score set whose event rate exceeds the decision threshold. We characterize the required sample size for an unknown interval in terms of its probability mass and uniform event-rate excess.

The rule-out null is a conditional mean inequality, connecting the problem to multiscale conditional-moment inference \citep{armstrong_multiscale_2016}. Our auditing algorithm uses one-sided Bernoulli likelihood-ratio comparisons over quantile bins with weighted Bonferroni correction, following scan-statistic constructions \citep{walther_optimal_2010,walther_calibrating_2022}. We establish matching sample-size bounds for the fixed-threshold rule-out null and an unknown uniformly elevated interval alternative.

Selective classification controls prediction error among accepted cases \citep{geifman_selective_2017}, while clinical rule-out analyses assess risk among selected low-risk patients \citep{sesia_distributionfree_2026,kim_defining_2026}. These guarantees concern the selected population as a whole. Hidden stratification documents a related masking problem \citep{oakden-rayner_hidden_2020}, although its clinically important subgroups need not be identifiable from the score alone. Multicalibration, multiaccuracy, and multivalidity state guarantees for specified groups or prediction cells \citep{hebert-johnson_multicalibration_2018,kim_multiaccuracy_2019,gupta_online_2022}. Our extension assesses rule-out safety within each prespecified group using simultaneous bounds over group--bin intersections, including when groups overlap.

\section{Rule-out safety and prediction swaps}
\label{sec:model}

Let $(X,Y)\sim D$, where $Y\in\{0,1\}$. The decision maker chooses between taking action ($a=1$) and taking no action ($a=0$). For $t\in(0,1)$, a false positive has normalized cost $t$, and a false negative has normalized cost $1-t$.

Let $p(X)\in[0,1]$ be a fixed score presented as an event probability, and write $p$ for the random score $p(X)$. Let $F$ be the distribution of $p(X)$ and write ${\mu(v)=\E[Y\mid p(X)=v]}$ for the conditional event rate. The threshold policy ${a_t(v)=\1\{v\ge t\}}$ takes no action below $t$.

Taking action rather than taking no action avoids a false-negative cost of $1-t$ when $Y=1$ and incurs a false-positive cost of $t$ when $Y=0$. The resulting loss reduction is $Y-t$. For a score set $S$, the population-weighted loss reduction and net-benefit gain are
\begin{align*}
U_{p,t}(S)
&=\E[(Y-t)\1\{p(X)\in S\}]
=\int_S(\mu(v)-t)\,dF(v),\\
G_t(S)&=\frac{U_{p,t}(S)}{1-t}.
\end{align*}
When $S\subset[0,t)$, $G_t(S)$ is the gain from taking action for cases with scores in $S$ while keeping all other decisions unchanged.
For example, at $t=0.20$, suppose $S\subset[0,t)$ contains $10\%$ of the population and has average event rate $0.40$. Taking action for cases with scores in $S$ would replace 40 false negatives with true positives and introduce 60 false positives per 1,000 population members, in expectation. The gain is therefore $40-60/4=25$ net true positives per 1,000, or $G_t(S)=0.025$.
\begin{definition}[Rule-out safety]
\label{def:ruleout-safety-v2}
Fix $t\in(0,1)$ and a collection $\mathcal{A}_t$ of measurable subsets of $[0,t)$, containing $\varnothing$. The threshold policy is rule-out safe for $\mathcal{A}_t$ if
\begin{equation}
U_{p,t}(S) \leq 0
\quad\text{for every }S \in \mathcal{A}_t.
\end{equation}
When $\mathcal A_t$ is the collection of all measurable subsets of $[0,t)$, we call the condition full score-conditional rule-out safety.
\end{definition}

Thus rule-out safety requires every allowed change from inaction to action to have nonpositive expected gain. We express the comparison as prediction swap regret for the fixed threshold task.
Any binary decision rule $\varphi$ that depends on the score differs from $a_t$ on two sets:
\begin{equation*}
A_\varphi=\{v<t:\varphi(v)=1\},\qquad
B_\varphi=\{v\ge t:\varphi(v)=0\}.
\end{equation*}
The first set changes inaction to action below the threshold; the second changes action to inaction at or above it. Following the direction of these changes, define
\begin{align*}
\UpReg_t(p)\!&=\!\!\!\sup_{A\subset[0,t)}\!\!\frac{1}{1-t}\int_A\!\!\{\mu(v)-t\}\,dF(v) =\!\!\!\!\sup_{A\subset[0,t)}G_t(A),\\
\DownReg_t(p)\!&=\!\!\!\sup_{B\subset[t,1]}
\!\!\frac{1}{1-t}\int_B\!\!\{t-\mu(v)\}\,dF(v)=\!-\!\!\!\!\inf_{B\subset[t, 1]}\!\!G_t(B),
\end{align*}
where the suprema range over measurable sets.

Let $\Phi$ be the measurable maps $\varphi:[0,1]\to\{0,1\}$. The unrestricted fixed-task regret is
\begin{equation*}
\Reg_t(p)\coloneq
\sup_{\varphi\in\Phi}
\left\{
G_t\bigl(\{v\in[0,1]:\varphi(v)=1\}\bigr)-G_t([t,1])
\right\}.
\end{equation*}
Thus $\Reg_t(p)$ is the greatest gain in expected net benefit from replacing the threshold policy with a score-dependent rule.

Every rule $\varphi\in\Phi$ can be implemented by remapping the predicted probability before applying $a_t$. A predicted probability $q$ then gives net-benefit payoff $S_t(q,y)=\1\{q\ge t\}\frac{y-t}{1-t}$. This rule is weakly proper because the true event probability induces an optimal action and all probabilities on the same side of $t$ yield the same payoff. A measurable prediction remapping $\sigma$ induces the binary rule $\varphi(v)=\1\{\sigma(v)\ge t\}$. Conversely, the remapping $\sigma(v)=\varphi(v)$ implements any $\varphi\in\Phi$, since $t\in(0,1)$. Thus $\Reg_t(p)$ is the population form of prediction swap regret for $S_t$ \citep{hu_predict_2024}. Restricting the decision changes to $[0,t)$ or $[t,1]$ gives $\UpReg_t(p)$ or $\DownReg_t(p)$, respectively.

The directional maxima are obtained by selecting positive values of $\mu(v)-t$ below $t$ and of $t-\mu(v)$ at or above $t$. These selections can be made independently because their score sets are disjoint. For a real number $x$, write $x^+=\max\{x,0\}$.

\begin{theorem}[Characterization of rule-out safety (informal)]
\label{thm:directional-informal}
The regrets defined above satisfy
\begin{align}
\UpReg_t(p)&=\frac{\E[(\mu(p(X))-t)^+\1\{p(X)<t\}]}{1-t},\\
\DownReg_t(p)&=\frac{\E[(t-\mu(p(X)))^+\1\{p(X)\ge t\}]}{1-t},\\
\Reg_t(p)&=\UpReg_t(p)+\DownReg_t(p).
\end{align}
Consequently, full score-conditional rule-out safety holds if and only if $\UpReg_t(p)=0$, equivalently,
\begin{equation*}
\mu(v)\le t
\quad\text{for }F\text{-almost every }v<t.
\end{equation*}
\end{theorem}

\begin{proof}[Proof sketch]
The gain of an alternative rule $\varphi$ over the threshold policy is
\begin{equation*}
\frac{1}{1-t}\Biggl\{
\int_{A_\varphi}(\mu-t)\,dF
+\int_{B_\varphi}(t-\mu)\,dF
\Biggr\}.
\end{equation*}
The sets $A_\varphi$ and $B_\varphi$ vary independently. Each integral is maximized by selecting the region where its integrand is positive, which yields the two positive-part expressions and their sum. The below-threshold maximum equals zero exactly when $(\mu-t)^+\1\{p(X)<t\}=0$ almost surely.
\end{proof}

Under full score-conditional rule-out safety, ${\Reg_t(p)=\DownReg_t(p)}$, so any remaining gain comes from reversing decisions to take action.

Detecting a violation requires observations from an unsafe score set and enough outcome information to distinguish its event rate from $t$. We therefore study an unknown interval with lower bounds on its probability mass and on its event-rate excess at almost every score.

\section{Detecting localized violations}
\label{sec:minimax}

\subsection{Testing problem}

For the principal detection result, fix a known atomless (continuous) score distribution $F$. The auditor uses a fixed sample of $n$ i.i.d. score--outcome pairs from the population to test the null hypothesis of full score-conditional rule-out safety,
\begin{equation*}
\mu(v)\le t
\quad\text{for }F\text{-almost every }v\in[0,t).
\end{equation*}
For $0<m\le F([0,t))$ and $0<\Delta\le1-t$, the alternative hypothesis is that an unknown interval $S\subset[0,t)$ satisfies
\begin{equation*}
F(S)\ge m,\qquad
\mu(v)\ge t+\Delta
\quad\text{for }F\text{-almost every }v\in S.
\end{equation*}

We call such an $S$ a uniformly elevated interval. Changing the rule-out decisions on $S$ to action increases expected net benefit by at least $G_t(S)\ge\frac{m\Delta}{1-t}>0$. 

For $\delta,\beta\in(0,1)$, we seek a test that rejects the null hypothesis with probability at most $\delta$ under every null distribution and at least $1-\beta$ under every alternative defined above. The minimax sample complexity is the smallest number of population score--outcome pairs for which a test satisfies both requirements.\looseness=-1

\subsection{Revealed-location benchmark}

First suppose an interval of mass $m$ is supplied before sampling. Its sample count has distribution $\operatorname{Binomial}(n,m)$, and conditional on that count the selected outcomes are i.i.d. Bernoulli with the interval's average event rate. The remaining problem is to distinguish a rate at most $t$ from a rate at least $t+\Delta$, for which the relevant information is the Bernoulli--KL divergence.
For \(u,v\in[0,1]\), write
\[
 \kl(u,v) \coloneq u\log\frac{u}{v}+(1-u)\log\frac{1-u}{1-v}
\]
for the Bernoulli KL divergence, with \(0\log(0/a)=0\) for
\(a\in[0,1]\) and \(a\log(a/0)=+\infty\) for \(a>0\).

\begin{theorem}[Revealed-location benchmark (informal)]
\label{prop:revealed-informal}
Fix $\varepsilon\in(0,1/2)$ and error caps $\bar\delta,\bar\beta\in(0,1)$ with $\bar\delta+\bar\beta<1$. Uniformly over $t\in[\varepsilon,1-\varepsilon]$, $0<\delta\le\bar\delta$, and $0<\beta\le\bar\beta$, the revealed-location sample complexity satisfies, as $\Delta\to0$,
\begin{equation}
\Theta\!\left(
\frac{t(1-t)}{m\Delta^2}
\left\{\log\frac1\delta+\log\frac1\beta\right\}\right).
\end{equation}

\end{theorem}

\begin{proof}[Proof sketch]
The boundary null and least-favorable alternative differ only on a set of mass \(m\), so their one-observation divergences are $m\kl(t,t+\Delta)$ and $m\kl(t+\Delta,t)$. Data processing through the rejection indicator gives
\begin{align}
 nm\kl(t+\Delta,t)&\ge\kl(1-\beta,\delta),\\
 nm\kl(t,t+\Delta)&\ge\kl(\delta,1-\beta).
\end{align}
Both Bernoulli divergences equal \(\Theta(\Delta^2/\{t(1-t)\})\) uniformly over the stated cutoff range. For the upper bound, a binomial concentration bound controls the number of observations in the interval, and inversion of the conditional Bernoulli--Chernoff bound controls their empirical event rate. Together these give a test attaining the sample order.\looseness=-1
\end{proof}

Proposition~\ref{prop:oracle-rate-v2} gives the exact uniformity ranges. The factor \(m^{-1}\) is the number of sampled observations required on average to encounter one observation from the affected score range. Conditional on reaching that range, \(t(1-t)\Delta^{-2}\) is the number of outcomes needed to distinguish its event rate from the decision threshold. The two logarithms set the desired reliability for false declarations and missed violations.

\subsection{Auditing an unknown interval}

We extend the revealed-location test by applying it to bins of a quantile partition fixed before sampling. A bin contained in a uniformly elevated interval inherits the excess $\Delta$, so we choose the partition to guarantee a complete bin of mass comparable to $m$ inside every such interval. A common bin mass $q_m\le m/2$ ensures containment, up to $F$-null boundaries, because an interval containing no complete bin could meet only parts of two adjacent bins and would have mass less than $2q_m\le m$. We choose the largest dyadic mass satisfying this bound, $q_m=2^{-\lceil\log_2(2/m)\rceil}\in(m/4,m/2]$, so the contained bin has the required mass and the partitions can be nested across scales.

The contained bin has event rate at least $t+\Delta$ under the alternative, while every complete bin below $t$ has event rate at most $t$ under the null. We therefore apply the revealed-location test of Theorem~\ref{prop:revealed-informal} to each complete bin below $t$ and reject the rule-out null if any bin rejects (Algorithm~\ref{alg:quantile-bin-audit}). Write $F_t^-=\Prob\{p(X)<t\}$ for the probability mass below $t$. There are order $F_t^-/m$ complete bins to test. We use weighted Bonferroni correction to keep the overall type-I error at most $\delta$ (Appendix~\ref{app:minimax}). 

The correction makes the individual tests more stringent, adding a logarithmic search term to the revealed-location sample requirement. The following theorem shows that this additional cost is unavoidable.

\begin{theorem}[Minimax detection of a uniformly elevated interval (informal)]
\label{thm:minimax-informal}
Let $0<m\le F_t^-/2$. Under the score-distribution and sampling assumptions above and the threshold and error-cap conditions of Theorem~\ref{prop:revealed-informal}, the minimax sample complexity is, as $\Delta\to0$,
\begin{equation}
\label{eq:minimax-rate-informal}
\Theta\!\left[
\frac{t(1-t)}{m\Delta^2}
\left\{\log\left(1+\frac{F_t^-}{m\delta}\right)+\log\frac1\beta\right\}
\right].
\end{equation}
The quantile-bin algorithm gives the matching upper bound.
\end{theorem}

\begin{proof}[Proof sketch]
Pack $J=\lfloor F_t^-/m\rfloor$ disjoint mass-$m$ intervals below $t$. Starting from event rate $t$ everywhere, mix uniformly over alternatives that raise the rate to $t+\Delta$ on one packed interval. Relative to the null, the mixture has chi-squared divergence
\begin{equation*}
\frac{\{1+m\Delta^2/[t(1-t)]\}^n-1}{J}.
\end{equation*}
A test with the required errors separates the mixture and null by at least $1-\delta-\beta$ in total variation, so this divergence is at least $4(1-\delta-\beta)^2$. The error-cap conditions keep this quantity bounded away from zero, yielding the location-search lower bound. Forward and reverse KL comparisons for one fixed packed interval give the two revealed-location error requirements. The maximum of these lower bounds has the stated order.

For the upper bound, assign the binwise error levels $\alpha_C$ of Algorithm~\ref{alg:quantile-bin-audit} in Appendix~\ref{app:minimax} by a summable positionwise allocation. This gives $\log(1/\alpha_C)=O(\log(1/\delta)+\log j)$ for bin position $j$. The elevated bin supplied by the construction has ${j\le4F_t^-/m}$, so
\(
\log(1/\alpha_C)
=O\!\left(\log\left(1+\frac{F_t^-}{m\delta}\right)\right).
\)
Applying the revealed-location power bound to this bin gives the matching upper order.
\end{proof}

Theorem~\ref{thm:location-scale-v2} gives the exact parameter ranges.
Relative to the revealed-location benchmark, an unknown location adds a term of order $\log(1+F_t^-/m)$, up to constant factors in the combined rate. When $\mu$ is nondecreasing, an elevated interval extends toward $t$, so an error allocation favoring bins near the threshold removes this search cost and attains the revealed-location rate (Appendix~\ref{app:new-structure}).

\subsection{Adaptation to unknown interval mass}
The quantile-bin algorithm uses $m$ to choose a partition. To avoid specifying this mass in advance, we form nested quantile partitions with bin masses $2^{-1},\ldots,2^{-L}$, fixing the depth $L$ before sampling. 

Algorithm~\ref{alg:quantile-bin-audit} applies the same one-sided Bernoulli--KL test to every complete bin below $t$ at each level. To control type-I error across the hierarchy, we allocate a total budget of $\delta$ to the binwise tests, since the algorithm rejects the null if any of them rejects. At level $\ell$, let $J_\ell=\lfloor2^\ell F_t^-\rfloor$ be the number of complete bins below $t$. For $J_\ell>0$, we assign each bin the error level $\alpha_{\ell,j}=\frac{\delta}{2J_\ell^2}, \quad j=1,\ldots,J_\ell$.

\begin{theorem}[Adaptation to unknown interval mass (informal)]
\label{thm:multiresolution-informal}
Fix a depth $L\ge1$ before sampling. Under the assumptions of Theorem~\ref{thm:minimax-informal}, for every $2^{1-L}\le m\le F_t^-/2$, the minimax sample complexity for detecting a uniformly elevated interval of mass at least $m$ and excess at least $\Delta$ is, as $\Delta\to0$,
\begin{equation}
\Theta\!\left[
\frac{t(1-t)}{m\Delta^2}
\left\{\log\left(1+\frac{F_t^-}{m\delta}\right)+\log\frac1\beta\right\}
\right].
\end{equation}
The nested quantile-bin algorithm is independent of $m$ and $\Delta$ and attains the upper bound for every $m$ in this range. The comparison constants depend only on the fixed threshold range and error caps.
\end{theorem}
\begin{proof}[Proof sketch]
The nonzero counts $J_\ell$ at least double across levels, so $\sum_{\ell,j}\alpha_{\ell,j}\le\delta$. Bonferroni correction therefore controls type-I error. An alternative of mass at least $m$ contains an elevated bin at a level with $J_\ell<4F_t^-/m$, giving the same logarithmic testing cost as in the fixed-mass construction. The binwise power bound gives the upper order, and the principal minimax lower bound applies at each $m$.
\end{proof}

The same sample therefore covers these mass scales at the same order as when the target mass is known. Theorem~\ref{thm:fixed-threshold-adaptation} gives the full statement and proof.

\subsection{Detection without uniform elevation}

The preceding results use uniform elevation to ensure that any bin contained in the violating interval has event rate at least $t+\Delta$. We can broaden the alternative to intervals whose average event rate exceeds $t$, since they still have positive gain from action. A single elevated bin may then contain little of the interval's mass, so we pool observations over unions of consecutive bins.

We apply the same Bernoulli--KL test (Algorithm~\ref{alg:quantile-bin-audit}) to every such union below $t$ at each level of the nested hierarchy, using the weighted Bonferroni allocation in Appendix~\ref{app:new-average} to control type-I error across positions, lengths, and levels.

\begin{proposition}[Detection with average excess (informal)]
\label{prop:average-informal}
Let $0<m\le F_t^-/2$ and $0<\Delta\le\min(t,1-t)/4$. Fix a depth $L\ge1$ before sampling with $2^{-L}\le m\Delta/\{4(1-t)\}$. Under the score-distribution, sampling, threshold, and error-cap conditions of Theorem~\ref{thm:minimax-informal}, the sample complexity for detecting below-threshold intervals of mass at least $m$ and average event rate at least $t+\Delta$ is
\begin{equation}
\label{eq:average-excess-rate-informal}
\begin{aligned}
O\!\bigg[\frac{t(1-t)}{m\Delta^2}
\bigg\{&\log\left(1+\frac{F_t^-}{m\delta}\right)+\log\frac{1}{\beta}\\
&+\log\frac{1}{\Delta}+\log\log\frac{4}{m}\bigg\}\bigg].
\end{aligned}
\end{equation}
The algorithm described above gives this upper bound. The implicit constant depends only on the fixed threshold range and error caps.
\end{proposition}
\begin{proof}[Proof sketch]
Choose a subinterval of mass in $[m,2m)$ with average excess at least $\Delta$. At the stated resolution, removing its two partial boundary bins leaves a union with mass at least $m/2$ and average excess at least $\Delta/2$. Applying the Bernoulli power bound to this union and correcting across window positions, lengths, and levels gives~\eqref{eq:average-excess-rate-informal}. 
\end{proof}
Theorem~\ref{thm:new-average} provides the full proof. Pooling consecutive bins therefore preserves the $1/(m\Delta^2)$ dependence under average excess. The logarithmic terms introduced by our correction over interval tests are the remaining gap to the lower bound in Theorem~\ref{thm:minimax-informal}, which still applies because uniformly elevated intervals form a subclass. We leave closing this gap to future work through a sharper test or a stronger lower bound.\looseness=-1

The same interval argument also proves consistency of Algorithm~\ref{alg:quantile-bin-audit} with single bins against every fixed violation of full score-conditional rule-out safety when its deterministic depth tends to infinity with sample size (Proposition~\ref{prop:new-consistency}).

\section{Rule-out safety guarantees\\ at finite resolution}
\label{sec:certificates}

The lower confidence bounds in Section~\ref{sec:minimax} identify score sets on which changing the rule-out decisions to action would improve expected net benefit. Establishing rule-out safety requires evidence of nonpositive gain for every set in the specified collection.

\subsection{Simultaneous bounds for bin event rates}

We first assess bins of a partition $\cB=\{B_1,\ldots,B_K\}$ of $[0,1]$ fixed independently of the audit sample. Write its edges as $0=b_0<\cdots<b_K=1$ and its bins as $B_k=[b_{k-1},b_k)$, including $1$ in the last bin. The bins may therefore be chosen using a separate sample of unlabeled scores, allowing their widths to reflect the score distribution. The confidence bounds use the independent audit sample to assess these bins at the chosen resolution.

For each positive-mass bin $B$, let $\theta_B=\E[Y\mid p(X)\in B]$ and construct a confidence interval $[L_B,U_B]$ for this mean. We allocate an error budget of $\delta$ across bins and both confidence tails to control family-wise error \citep{bates_distributionfree_2021,angelopoulos_learn_2025}. The event $\mathcal{E}_\delta$ that all reported intervals cover their bin means then satisfies $\Prob(\mathcal{E}_\delta)\ge1-\delta$.

For threshold $t$, let $\tau_{\cB}(t)$ be the largest partition edge not exceeding $t$, and let $\cB^-(t)$ contain the complete bins in $[0,\tau_{\cB}(t))$. For a positive-mass $B\in\cB^-(t)$, the gain from changing its rule-out decisions to action is
\begin{equation*}
G_t(B)=\frac{\Prob\{p(X)\in B\}}{1-t}(\theta_B-t).
\end{equation*}
The bin is unsafe at $t$ exactly when $\theta_B>t$, so on $\mathcal{E}_\delta$,
\begin{align*}
L_B>t&\ \Longrightarrow\ G_t(B)>0,\\
U_B\le t&\ \Longrightarrow\ G_t(B)\le0.
\end{align*}
The lower-bound comparison detects an unsafe bin, applying the audit in Section~\ref{sec:minimax} to the bins of this partition, and the upper-bound comparison establishes rule-out safety for the bin as a whole. When $L_B\le t<U_B$, the audit remains inconclusive for that bin.

\subsection{Simultaneous guarantees across thresholds}

We can now assess a union of bins by adding their gains, selecting bins whose upper bounds are at most $t$. Because the intervals estimate bin means without using a decision threshold, the same reported bounds can support these comparisons for different values of $t$.

\begin{theorem}[Simultaneous rule-out safety guarantees for bin unions (informal)]
\label{thm:certificate-informal}
With probability at least $1-\delta$, simultaneously for every $t\in(0,1)$, every union $A$ of positive-mass bins $B\in\cB^-(t)$ satisfying $U_B\le t$ obeys
\begin{equation}
\label{eq:bin-union-safety-informal}
\E[(Y-t)\1\{p(X)\in A\}]\le0.
\end{equation}
If every positive-mass bin in $\cB^-(t)$ satisfies $U_B\le t$, the policy is rule-out safe for the entire collection of their unions, covering the complete bins through $\tau_{\cB}(t)$.
\end{theorem}

\begin{proof}[Proof sketch]
On $\mathcal{E}_\delta$, each selected bin has $\theta_B\le U_B\le t$. Its contribution $\Prob\{p(X)\in B\}(\theta_B-t)$ is therefore nonpositive, and summing over the disjoint bins gives~\eqref{eq:bin-union-safety-informal}. The event $\mathcal{E}_\delta$ does not depend on $t$, so this argument holds simultaneously for every threshold and every selected union.
\end{proof}

We can therefore read off rule-out safety guarantees at any threshold from the same binwise intervals (Algorithm~\ref{alg:bin-interval-report}). This includes unions selected after inspecting the bounds, since the coverage event already holds for every bin that could be included. If the policy's operating threshold $c$ differs from the threshold $u$ implied by its error costs, we use bins below $c$ and compare their means with $u$. Appendix~\ref{app:new-two-thresholds} gives the simultaneous guarantee and corresponding detection rate.

\subsection{Limits of finite resolution}

A rule-out safety guarantee for bin unions can coexist with an unsafe subinterval inside one bin. Suppose a subinterval holds a fraction $f$ of the bin's probability mass and has event rate $t+\Delta$, while the rest has event rate zero. The bin mean is then $\theta_B=f(t+\Delta)\le t$ whenever $f\le t/(t+\Delta)$, so taking action for all cases in the bin has nonpositive gain despite positive gain for those in the subinterval. More observations estimate the bin mean more precisely, but assessing the narrower decision change requires a collection that includes the subinterval.\looseness=-1

The partition also determines how close the guarantee can reach to $t$. If $t$ lies inside a bin, a bound for the whole bin does not bound the mean of its below-threshold portion, so the theorem covers only complete bins through $\tau_{\cB}(t)$. Refining the partition reduces this score-width gap, which is less than $h_{\cB}=\max_k(b_k-b_{k-1})$. A small gap on the score axis need not have small probability mass if scores concentrate near the threshold. Refining the partition there reduces the omitted range, but also gives fewer observations per bin on average. The choice of resolution therefore affects both which decision changes can be assessed and how much data are needed to assess them.

\subsection{Rule-out safety guarantees within groups}

A bin may similarly be unsafe for a group even when its pooled mean is at most $t$. If membership in a prespecified group $g$ is available at decision time, a decision maker can take action for its members in $B$ without acting on everyone in $B$. The mean $\theta_{g,B}=\E[Y\mid g(X)=1,\ p(X)\in B]$ determines the sign of the gain from this change for each positive-mass intersection. Allocating error across the specified group--bin intersections gives simultaneous bounds, so the binwise comparisons and rule-out safety guarantees for bin unions apply within each group even when groups overlap (Appendix~\ref{app:groups}).\looseness=-1

For detection, the relevant mass is $q_{g,B}=\Prob\{g(X)=1,\ p(X)\in B\}$ because only observations in the intersection inform its mean (Theorem~\ref{thm:location-groups-v2}). Even a large group may have few members in the affected score bin, so group prevalence alone does not determine the required sample size.

\subsection{Alternative observation settings}

The bin-union proof uses only simultaneous coverage of the relevant means, so the same decision comparisons apply under another outcome or sampling model when its bounds provide that coverage. Appendix~\ref{app:confidence} develops the corresponding constructions for bounded outcomes, repeated inspection, missing outcomes, and sampling restricted to ruled-out cases.\looseness=-1

\section{Experimental results}

We demonstrate empirically how searching for an unknown unsafe interval increases the sample needed for detection and how a coarse-bin rule-out safety guarantee can coexist with a finer or group-specific violation.

At each setting and sample size, we repeat the simulation independently 4,000 times with the predictor held fixed, constructing fixed-sample Bernoulli--KL bounds each time. A $0.05$ family-wise error budget covers all comparisons made by each detection test or shown in each comparison panel. Appendix~\ref{app:supporting-interval-experiments-v2} gives the designs, error allocations, and Monte Carlo confidence bounds.

\paragraph{Synthetic interval detection.}
To isolate the cost of searching for an unsafe interval, we draw scores uniformly below $t=0.20$ and raise the event probability from $t$ to $t+\Delta$ on an interval of probability mass $m$. We compare a test given the interval with two versions of the quantile-bin algorithm, one using a partition chosen for $m$ and the other using five nested partitions. For a group-specific version of the nested test, we assign group membership independently of the score with prevalence $0.25$. In a dataset of $n$ observations, an expected fraction $0.25m$ belongs to both the group and the affected interval.\looseness=-1

For tests that search for the interval, we report the lowest detection frequency and lowest Monte Carlo lower confidence bound across the tested locations. We compare the smallest tested sample sizes at which the lower bound on detection probability reaches $0.80$.

\begin{figure}[t]
\centering
\includegraphics[width=\columnwidth]{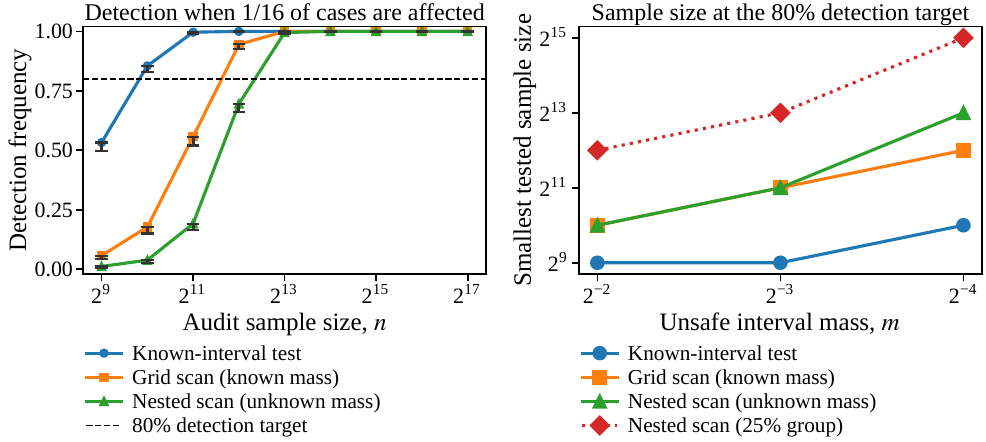}
\caption{Detection of an unsafe interval at $t=0.20$, with event rate $0.40$ inside the interval and $0.20$ elsewhere. Left: Detection frequencies at interval mass $m=0.0625$. Right: Smallest tested sample size at which the lower confidence bound on detection probability reaches $0.80$. Downward bars are simultaneous one-sided 95\% Clopper--Pearson Monte Carlo lower bounds from 4,000 simulated datasets per setting. \looseness=-1}
\label{fig:location}
\end{figure}

Searching for the interval increases the required sample, with a further increase for the nested test at the smallest simulated mass (Figure~\ref{fig:location}). In the group-specific experiment, the fourfold reduction in joint mass moves the target sizes fourfold along the tested sample-size grid, illustrating the cost of obtaining fewer informative observations. Smaller interval masses and excesses also increase the required sample, as shown for both excesses in Table~\ref{tab:location-crossings} of Appendix~\ref{app:supporting-interval-experiments-v2}.

Across 63 null settings, the largest observed rejection rate was $0.85\%$, corresponding to 34 rejections in 4,000 simulated datasets. With confidence at least $95\%$, the rejection probability in each of the 63 null settings is at most its reported Monte Carlo upper bound. The largest upper bound is $1.42\%$, below the $5\%$ target.

\paragraph{Score resolution.}
The next experiment compares score resolutions in a population that satisfies the pooled NPV criterion. At $t=0.20$, the fine bin $[0.10,0.12)$ has event rate $0.60$, and the remainder of its containing coarse bin $[0.10,0.20)$ has rate $0.04$, giving the coarse bin a mean of $0.152$. We analyze partitions with bin widths $0.02$ and $0.10$ on the same simulated datasets, sharing one $0.05$ family-wise error budget across their bounds.

\begin{figure}[t]
\centering
\includegraphics[width=\columnwidth]{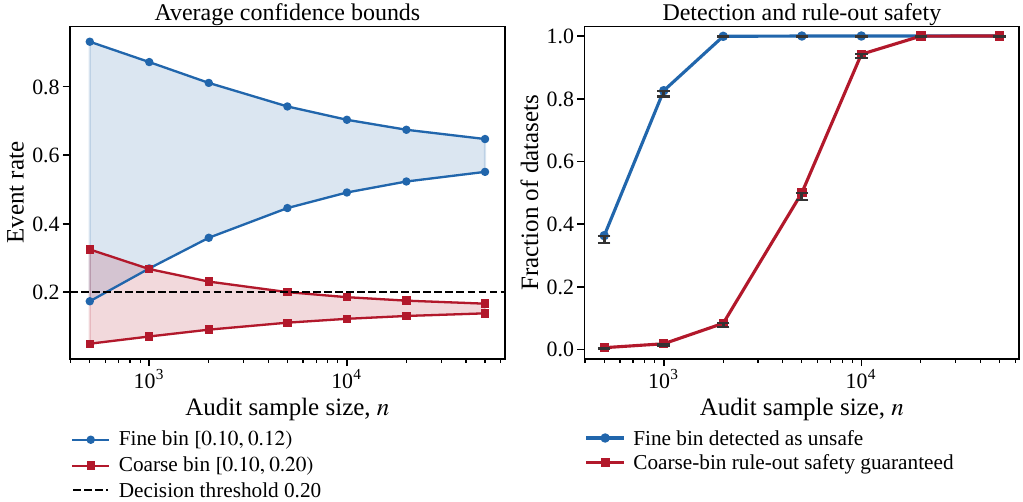}
\caption{At $t=0.20$, the coarse score bin $[0.10,0.20)$ has event rate $0.152$, while the finer bin $[0.10,0.12)$ inside it has event rate $0.60$. Left: Lower and upper confidence bounds averaged over 4,000 simulated datasets. Right: Fractions of datasets for which the fine bin is detected as unsafe (lower bound $>t$, blue) or coarse-bin rule-out safety is guaranteed (upper bound $\le t$, red). Downward bars are simultaneous one-sided 95\% Clopper--Pearson Monte Carlo lower bounds.}
\label{fig:bernkl-resolution}
\end{figure}

Figure~\ref{fig:bernkl-resolution} shows that the fine bin is detected as unsafe with fewer observations than are needed to establish coarse-bin rule-out safety, reflecting the much larger fine-bin excess above $t$. Taking action for the fine-bin cases increases expected net benefit, while taking action for everyone in the coarse bin decreases it, so the two findings support different decisions at their respective resolutions. Increasing the sample size sharpens both comparisons without removing this difference.\looseness=-1

\paragraph{Group comparisons and score resolution with NHANES covariates.}
We next use NHANES covariates to demonstrate how these comparisons behave with unequal score-bin and group--bin masses. We form each simulated cohort by drawing records with replacement from the unweighted empirical distribution of complete-case adults in the 2015--2016 and 2017--2018 cycles \citep{nchs_national_2015,nchs_national_2017} and generating a new binary outcome for each draw. A fixed logistic function $r_0(x)$ specifies the event probability and serves as a calibrated baseline score. To create group-specific underprediction, we obtain $p(x)$ by applying a constant downward offset to its log-odds for Non-Hispanic Black adults, preserving their score ordering while retaining the outcome law $Y\mid X=x\sim\operatorname{Bernoulli}(r_0(x))$.

\begin{figure}[t]
\centering
\includegraphics[width=\columnwidth]{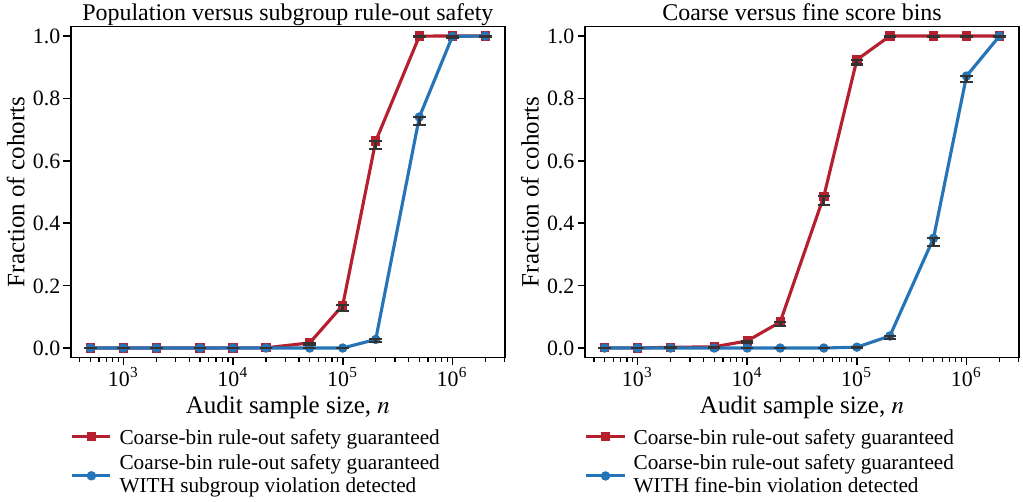}
\caption{Left: A coarse-bin rule-out safety guarantee for $[0.02,0.04)$ with a violation detected among subgroup members in the same bin, at $t=0.04$. Right: A rule-out safety guarantee for $[0.10,0.20)$ with a violation detected in the finer bin $[0.10,0.12)$ inside it, at $t=0.20$. Red shows how often coarse-bin rule-out safety is guaranteed (upper bound $\le t$). Blue shows how often coarse-bin rule-out safety is guaranteed while a violation is still detected (lower bound $>t$) on the same simulated cohort. In each panel, both frequencies are computed from the same 4,000 simulated cohorts formed from resampled NHANES covariates and generated outcomes. Downward bars are simultaneous one-sided 95\% Clopper--Pearson Monte Carlo lower bounds.}
\label{fig:nhanes-bernkl}
\end{figure}

Figure~\ref{fig:nhanes-bernkl} (left) shows that the upper bound can establish a coarse-bin rule-out safety guarantee while the subgroup's lower bound detects a violation at the same threshold. Taking action for subgroup members in the bin can therefore improve expected net benefit even when taking action for all cases in the bin would not.

For the right panel, we retain $p(x)$ but set the event probability to $0.21$ on $[0.10,0.12)$ and to $r_0(x)$ elsewhere. The containing bin $[0.10,0.20)$ then has mean $0.18435$, below the common threshold $t=0.20$. The red curve approaches one at smaller sample sizes than the blue curve, so establishing coarse-bin rule-out safety takes fewer observations here than simultaneously detecting the unsafe fine bin in a guaranteed rule-out safe coarse bin. The fine bin contains about $4.3\%$ of the population and has excess only $0.01$, illustrating why detecting a small excess in an unsafe fine bin can require substantially more data than assessing its containing bin.

\section{Discussion and Conclusion}

We define rule-out safety relative to a collection of below-threshold score sets, making explicit which changes from a rule-out decision to action must have nonpositive expected gain. This allows the assessment to follow the information available to the decision maker, from a pooled NPV comparison to changes based on finer score sets or group membership. To assess violations with finite data, we characterize the minimax sample size for an unknown uniformly elevated interval and give a quantile-bin algorithm with a matching upper bound. Its binwise confidence intervals also establish rule-out safety for unions of bins, so the tested partition specifies the scope of these guarantees.

Our empirical demonstrations show why this resolution matters even with large samples. With a large sample, we can estimate a bin mean precisely while taking action for cases in a finer interval or group would still improve net benefit. Audit design should therefore specify the score sets and groups to be assessed, together with the population mass and excess worth detecting, so that the sample-size bounds address the intended decision changes. Extending these bounds to clustered or longitudinal observations would support the same planning under dependent sampling.

\section*{Acknowledgments}
This research is supported by the National Research Foundation, Singapore, and the Ministry of Digital Development and Information (MDDI) under the Singapore Global AI Visiting Professorship Program (Award No. AIVP-2024-002), and the National Research Foundation, Singapore under its AI Singapore Programme (AISG Award No: AISG3-PhD 2023-08-053).

\bibliography{zotero}

\appendix
\counterwithin{algorithm}{section}
\counterwithin{table}{section}
\section*{APPENDIX}
\section{Decomposition of swap regret}
\label{app:directional}

We decompose the gain from a score-dependent decision change into contributions below and above the threshold, which can be optimized separately. Assume $p$ is measurable, let $F$ be the distribution of $p(X)$, and fix a measurable version $\mu(v)=\E[Y\mid p(X)=v]$ of the conditional event rate.

For a measurable score set $S$, define
\begin{equation*}
 \payoff{p}{t}(S) \coloneq \E[(Y-t)\1\{p(X)\in S\}]
 =\int_S\{\mu(v)-t\}\,dF(v).
\end{equation*}
Write the threshold policy as $a_t(v) \coloneq \1\{v\ge t\}$. A measurable set $A\subset[0,t)$ specifies the scores switched from no action to action, while a measurable set $B\subset[t,1]$ specifies the scores switched from action to no action. The corresponding maps are
\begin{equation*}
\begin{aligned}
 \varphi_A^{\uparrow}(v) &\coloneq 
 \begin{cases}
  1,&v\ge t\text{ or }v\in A,\\
  0,&v<t\text{ and }v\notin A,
 \end{cases}
 \\
 \varphi_B^{\downarrow}(v) &\coloneq 
 \begin{cases}
  0,&v<t\text{ or }v\in B,\\
  1,&v\ge t\text{ and }v\notin B.
 \end{cases}
\end{aligned}
\end{equation*}
The following families allow decision changes on one side of $t$ while retaining the default decisions on the other.

\begin{definition}[Score-measurable decision rules]
\label{def:classes-v2}
Let $\Phi$ be the measurable maps $\varphi:[0,1]\to\{0,1\}$. Define
\begin{align*}
 \Phi_t^{\uparrow}& \coloneq \{\varphi\in\Phi:\varphi(v)=1\text{ for every }v\ge t\},\\
 \Phi_t^{\downarrow}& \coloneq \{\varphi\in\Phi:\varphi(v)=0\text{ for every }v<t\}.
\end{align*}
Equivalently, a member of $\Phi_t^{\uparrow}$ agrees with the default policy above $t$ and may swap no action to action on an arbitrary measurable subset below $t$; a member of $\Phi_t^{\downarrow}$ agrees with the default policy below $t$ and may swap action to no action on an arbitrary measurable subset at or above $t$. Define
\begin{align*}
 \Reg_t(p) \coloneq \sup_{\varphi\in\Phi}\frac{1}{1-t}
   \Big(&\payoff{p}{t}(\{v\in[0,1]:\varphi(v)=1\})\Big.\\
   &\Big.-\payoff{p}{t}([t,1])\Big),\\
 \UpReg_t(p) \coloneq \sup_{\varphi\in\Phi_t^{\uparrow}}\frac{1}{1-t}
   \Big(&\payoff{p}{t}(\{v\in[0,1]:\varphi(v)=1\})\Big.\\
   &\Big. -\payoff{p}{t}([t,1])\Big.\Big),\\
 \DownReg_t(p) \coloneq \sup_{\varphi\in\Phi_t^{\downarrow}}\frac{1}{1-t}
   \Big(&\payoff{p}{t}(\{v\in[0,1]:\varphi(v)=1\})\Big.\\
   &\Big. -\payoff{p}{t}([t,1])\Big).
\end{align*}
\end{definition}

Since $t\in(0,1)$, any binary rule $\varphi$ can be implemented by the prediction remapping $v\mapsto\varphi(v)$, for which $a_t(\varphi(v))=\varphi(v)$. The two families therefore give population instances of $\Phi$-regret \citep{greenwald_general_2003}, restricting which decisions may change while retaining dependence on the observed score.

Because the two directions of change affect disjoint score sets, we can maximize each gain separately by selecting the scores where its integrand is positive.

\begin{theorem}[Exact directional characterization]
\label{thm:decomp-v2}
For every predictor $p$ and threshold $t\in(0,1)$,
\begin{align}
 \UpReg_t(p)&=\frac{1}{1-t}\E[(\mu(p(X))-t)^+\1\{p(X)<t\}],\\
 \DownReg_t(p)&=\frac{1}{1-t}\E[(t-\mu(p(X)))^+\1\{p(X)\ge t\}].
\end{align}
Moreover, $\UpReg_t(p)=0$ if and only if $\mu(v)\le t$ for $F$-almost every $v<t$, and $\DownReg_t(p)=0$ if and only if $\mu(v)\ge t$ for $F$-almost every $v\ge t$.
\end{theorem}

\begin{corollary}[Swap-regret decomposition at a fixed threshold]
\label{cor:full-swap-decomp-v2}
For every predictor $p$ and threshold $t\in(0,1)$,
\begin{equation}
 \Reg_t(p)=\UpReg_t(p)+\DownReg_t(p).
\end{equation}
\end{corollary}

\begin{proof}[Proof of Theorem~\ref{thm:decomp-v2} and Corollary~\ref{cor:full-swap-decomp-v2}]
A score-measurable binary rule reverses the default decision on measurable sets $A\subset[0,t)$ and $B\subset[t,1]$. Conversely, every such pair defines the rule acting on $A\cup([t,1]\setminus B)$. Its gain is
\begin{equation*}
\frac{1}{1-t}\left\{\int_A(\mu-t)\,dF+\int_B(t-\mu)\,dF\right\}.
\end{equation*}
The upward family sets $B=\varnothing$, and the downward family sets $A=\varnothing$. Taking $A=\{v<t:\mu(v)>t\}$ and $B=\{v\ge t:\mu(v)<t\}$ maximizes their respective integrals, giving the two positive-part formulas. For the unrestricted family the sets can be chosen independently, so the two maxima add. Each integrand is nonnegative and has zero expectation exactly when it is zero almost surely. Thus the upward term vanishes exactly when $\mu(v)\le t$ almost everywhere below $t$, and the downward term exactly when $\mu(v)\ge t$ almost everywhere at or above $t$.
\end{proof}

Full score-conditional rule-out safety requires the upward component to vanish, leaving the downward component to assess decisions to take action. Both gains incorporate the stated cost of false positives through net benefit, so this separation concerns which decisions are assessed under the given costs.

\begin{remark}[Scope of full score-conditional rule-out safety]
The condition $\mu(v)\le t$ below $t$ is pointwise in the prediction value, up to $F$-null sets. It makes the threshold policy rule-out safe against every subset identifiable from the observed score. The average event rate among all ruled-out cases can therefore be at most the threshold while full score-conditional rule-out safety fails.
\end{remark}

\section{Minimax detection of an unsafe interval}
\label{app:minimax}
\label{sec:location-scale-v2}

We first derive the sample size needed when the affected set is known, then quantify the additional cost of searching for its location. Throughout, $F$ is a known atomless score law, $F_t^- \coloneq F([0,t))$, and
\begin{equation*}
 \kl(u,v) \coloneq u\log\frac{u}{v}+(1-u)\log\frac{1-u}{1-v}.
\end{equation*}
Each summand uses the endpoint conventions $0\log(0/a)=0$ for $a\in[0,1]$ and $a\log(a/0)=+\infty$ for $a>0$. Let $\mathcal{P}_0(F,t)$ contain the binary-outcome laws with score marginal $F$ and $\mu(v)\le t$ for $F$-almost every $v<t$. Let $\mathcal{P}_1(F,t,m,\Delta)$ contain the laws with the same score marginal for which an interval $S\subset[0,t)$ satisfies $F(S)\ge m$ and $\mu(v)\ge t+\Delta$ almost everywhere on $S$. Define $n^\star(t,m,\Delta,\delta,\beta)$ as the least sample size of a test with rejection probability at most $\delta$ uniformly over $\mathcal{P}_0$ and detection probability at least $1-\beta$ uniformly over $\mathcal{P}_1$. Dependence of $n^\star$ on the fixed distribution $F$ is suppressed. The parameter domain is $m\in(0,F_t^-]$, $\Delta\in(0,1-t]$, and $\delta,\beta\in(0,1)$ with $\delta+\beta<1$.

\subsection{Known-location benchmark}
\label{app:revealed}

We first supply the affected set before sampling, so the test needs only enough observations from that set to distinguish its event rate from $t$. This isolates the sample requirement to which the unknown-location problem adds a search cost.

\begin{definition}[Revealed-location test]
\label{def:oracle-test-v2}
Fix a measurable region $S$ revealed before sampling, with known mass $q \coloneq \Prob(S)\in(0,1]$, a decision threshold $t\in(0,1)$, an excess $\Delta\in(0,1-t]$, and error levels $\delta,\beta\in(0,1)$ with $\delta+\beta<1$. A test $\varphi_n\in\{0,1\}$ based on $n$ i.i.d. binary-outcome observations is a $(t,\Delta,q,\delta,\beta)$ revealed-location test if it uses the known membership indicators $\1\{p(X_i)\in S\}$ and satisfies
\begin{align*}
 \sup_{P:\,\E_P[Y\mid S]\le t}P^{\otimes n}(\varphi_n=1)&\le\delta,\\
 \sup_{P:\,\E_P[Y\mid S]\ge t+\Delta}P^{\otimes n}(\varphi_n=0)&\le\beta.
\end{align*}
The suprema range over i.i.d. laws with $Y\in\{0,1\}$ and $\Prob(S)=q$; behavior outside $S$ is unrestricted. Let $n_{\mathrm{rev}}^\star(t,q,\Delta,\delta,\beta)$ be the least $n$ for which such a revealed-location test exists, with value $+\infty$ if no such $n$ exists.
\end{definition}

For $r\ge1$, define
\begin{equation*}
\begin{aligned}
 \mathcal{H}_r^{\mathrm{rev}}(\alpha,t)
  \coloneq \biggl\{s\in\{0,\ldots,r\}:\
 &\frac{s}{r}>t,\\[-2pt]
 &r\kl\left(\frac{s}{r},t\right)>\log(1/\alpha)
 \biggr\}.
\end{aligned}
\end{equation*}
Set $\mathcal{H}_0^{\mathrm{rev}}(\alpha,t)=\varnothing$. Let $b(N,k;\rho) \coloneq \Prob\{\operatorname{Binomial}(N,\rho)=k\}$; equivalently, $b(N,k;\rho)=\binom{N}{k}\rho^k(1-\rho)^{N-k}$ under the standard convention $0^0=1$. Put
\begin{equation*}
 \Pi_{\mathrm{rev}}(n)=
 \sum_{r=0}^n b(n,r;q)\quad\times
 \sum_{s\in\mathcal{H}_r^{\mathrm{rev}}(\delta,t)}b(r,s;t+\Delta).
\end{equation*}
Whenever a finite numerator is divided by $+\infty$ in the following result, the quotient is defined as zero.

\begin{theorem}[Necessary sample size at a revealed location]
\label{thm:oracle-v2}
Every $(t,\Delta,q,\delta,\beta)$ revealed-location test must satisfy both
\begin{align}
 n&\ge
 \frac{\kl(1-\beta,\delta)}{q\,\kl(t+\Delta,t)},\\
 n&\ge
 \frac{\kl(\delta,1-\beta)}{q\,\kl(t,t+\Delta)}.
\end{align}
\end{theorem}

\begin{proposition}[Bernoulli--KL test at a revealed location]
\label{prop:oracle-achieving-v2}
For achievability, reject when the realized in-region count $N_S=r$ and event count $s$ satisfy $s\in\mathcal{H}_r^{\mathrm{rev}}(\delta,t)$. This test has type-I error at most $\delta$, and its power is at least $\Pi_{\mathrm{rev}}(n)$ under every alternative in Definition~\ref{def:oracle-test-v2}. Hence every $n$ with $\Pi_{\mathrm{rev}}(n)\ge1-\beta$ is sufficient.

For an explicit sufficient condition, put
\begin{align*}
D_0^{\mathrm{rev}}&=\kl(t+\Delta/2,t),\\
D_1^{\mathrm{rev}}&=\kl(t+\Delta/2,t+\Delta),\\
A_\beta&=\log(2/\beta),\\
k_{\mathrm{rev}}&=\left\lfloor\max\left\{
\frac{\log(1/\delta)}{D_0^{\mathrm{rev}}},
\frac{A_\beta}{D_1^{\mathrm{rev}}}\right\}\right\rfloor+1,\\
\mu_{\mathrm{rev}}^\star&=k_{\mathrm{rev}}+A_\beta
+\sqrt{A_\beta^2+2k_{\mathrm{rev}}A_\beta}.
\end{align*}
Then $\Pi_{\mathrm{rev}}(n)\ge1-\beta$ whenever
\begin{equation}
n\ge\left\lceil\frac{\mu_{\mathrm{rev}}^\star}{q}\right\rceil,
\label{eq:revealed-sufficient}
\end{equation}
using the stated extended-value convention when $D_1^{\mathrm{rev}}=+\infty$.
\end{proposition}

\begin{proof}[Proof of Theorem~\ref{thm:oracle-v2} and
Proposition~\ref{prop:oracle-achieving-v2}]

\textbf{Step 1: the two necessary KL inequalities.}
Fix any score law with $\Prob(S)=q$. Construct two joint distributions that share this score law and agree on the conditional distribution of $Y$ outside $S$. On $S$, choose label kernels that do not depend on the score:
\begin{equation*}
\begin{aligned}
 P_0(Y=1\mid p(X)=v)&=t,\\
 P_1(Y=1\mid p(X)=v)&=t+\Delta.
\end{aligned}
\end{equation*}
These identities hold for $F$-almost every $v\in S$. The first law belongs to the null class and the second belongs to the alternative class. Because the laws agree off $S$, the chain rule for relative entropy gives
\begin{align*}
 \operatorname{KL}(P_1\|P_0)&=q\,\kl(t+\Delta,t),\\
 \operatorname{KL}(P_0\|P_1)&=q\,\kl(t,t+\Delta).
\end{align*}
Independence tensorizes both divergences:
\begin{align*}
 \operatorname{KL}(P_1^{\otimes n}\|P_0^{\otimes n})
 &=nq\,\kl(t+\Delta,t),\\
 \operatorname{KL}(P_0^{\otimes n}\|P_1^{\otimes n})
 &=nq\,\kl(t,t+\Delta).
\end{align*}

Apply the data-processing inequality for relative entropy to the binary statistic $\varphi_n$
\cite{kullback_information_1959}. Write
$a_j \coloneq P_j^{\otimes n}(\varphi_n=1)$. The testing requirements give $a_0\le\delta<1-\beta\le a_1$. Hence
\begin{equation*}
 nq\,\kl(t+\Delta,t)
 \ge\kl(a_1,a_0)
 \ge\kl(1-\beta,\delta).
\end{equation*}
For interior arguments with first coordinate larger than the second, differentiating binary KL shows that it increases with the first coordinate and decreases with the second. If $a_0=0$, then $a_1\ge1-\beta>0$ and $\kl(a_1,a_0)=+\infty$. If $a_0>0$ and $a_1=1$, monotonicity in the first coordinate up to the endpoint gives $\kl(a_1,a_0)\ge\kl(1-\beta,a_0)\ge\kl(1-\beta,\delta)$. Applying data processing in the reverse direction to the same statistic gives
\begin{equation*}
 nq\,\kl(t,t+\Delta)
 \ge\kl(a_0,a_1)
 \ge\kl(\delta,1-\beta).
\end{equation*}
Here the interior derivative signs reverse because the first coordinate lies below the second. If $a_1=1$, then $a_0\le\delta<1$ and $\kl(a_0,a_1)=+\infty$. If $a_1<1$ and $a_0=0$, monotonicity in the first coordinate down to the endpoint gives $\kl(a_0,a_1)\ge\kl(\delta,a_1)\ge\kl(\delta,1-\beta)$. If $\Delta<1-t$, both signal divergences are finite and positive, so division gives the two necessary inequalities. If $\Delta=1-t$, then $\kl(t+\Delta,t)=\kl(1,t)$ is finite and positive, whereas $\kl(t,t+\Delta)=\kl(t,1)=+\infty$. The first inequality follows by ordinary division, and the second reduces to $n\ge0$ under the extended-value convention $a/(+\infty)=0$ for finite $a$. This covers the endpoint and proves both necessary inequalities.

\textbf{Step 2: validity and exact detection probability of the revealed-location test.}
Let $N_S$ be the number of observations in $S$ and let $K_S$ be their event count. Each observation belongs to exactly one of three categories: outside $S$, inside $S$ with $Y=0$, or inside $S$ with $Y=1$. Their probabilities are respectively $1-q$, $q(1-\theta_S)$, and $q\theta_S$, where $\theta_S \coloneq \E[Y\mid S]$. The multinomial factorization therefore gives $N_S\sim\operatorname{Binomial}(n,q)$ and, conditional on $N_S=r$, $K_S\sim\operatorname{Binomial}(r,\theta_S)$. Conditional on $N_S=r$, the $r$ outcomes in $S$ are i.i.d. Bernoulli with mean $\theta_S$. For $r\ge1$, the function $x\mapsto\kl(x,t)$ is strictly increasing on $(t,1]$. Consequently $\mathcal{H}_r^{\mathrm{rev}}(\delta,t)$ is either empty or an upper set of integers. If it is nonempty, let $s_r$ be its least element. Under the boundary null $\theta_S=t$, the Bernoulli Chernoff bound \cite{hoeffding_probability_1963} gives
\begin{equation*}
\begin{aligned}
 \Prob_t(K_S\ge s_r\mid N_S=r)
 &\le\exp\left\{-r\kl\left(\frac{s_r}{r},t\right)\right\}\\
 &<\delta.
\end{aligned}
\end{equation*}
To verify the stochastic monotonicity, let $U_1,\ldots,U_r$ be independent uniform random variables and set $W_i(\theta)=\1\{U_i\le\theta\}$. Then $\sum_iW_i(\theta)$ is binomial with parameter $\theta$ and is nondecreasing in $\theta$ for every realization. Because $\mathcal{H}_r^{\mathrm{rev}}(\delta,t)$ is an upper set, every $\theta_S\le t$ therefore has rejection probability no larger than the boundary null. When $r=0$ or the rejection set is empty, it is zero. Averaging over $N_S$ proves that the unconditional type-I error is at most $\delta$.

Under an alternative $\theta_S\ge t+\Delta$, the same stochastic monotonicity makes the conditional rejection probability at least its value at $t+\Delta$ for every count $r$. Moreover $N_S\sim\operatorname{Binomial}(n,q)$ under every law in the revealed-location problem. Averaging the boundary conditional probability over this count gives exactly $\Pi_{\mathrm{rev}}(n)$. Hence the rejection probability under the alternative is at least $\Pi_{\mathrm{rev}}(n)$, and every $n$ for which this quantity is at least $1-\beta$ is sufficient.

\textbf{Step 3: the closed-form sufficient condition.}
Use the quantities defined in Proposition~\ref{prop:oracle-achieving-v2}.

The preceding extended-quotient convention gives $A_\beta/(+\infty)=0$. When $t+\Delta=1$, the alternative-side midpoint divergence is infinite and its label-failure probability is zero. It suffices to prove that
\begin{equation*}
 n\ge\left\lceil\frac{\mu_{\mathrm{rev}}^\star}{q}\right\rceil
\end{equation*}
implies $\Pi_{\mathrm{rev}}(n)\ge1-\beta$. Write $k=k_{\mathrm{rev}}$ and $\mu^\star=\mu_{\mathrm{rev}}^\star$. The floor-plus-one definition gives the strict inequalities
\begin{equation*}
 kD_0^{\mathrm{rev}}>\log(1/\delta),
 \qquad
 kD_1^{\mathrm{rev}}>A_\beta.
\end{equation*}
Suppose $N_S=r\ge k$ and $K_S/r\ge t+\Delta/2$. Monotonicity of $x\mapsto\kl(x,t)$ above $t$ gives
\begin{equation*}
 r\kl(K_S/r,t)
 \ge k\kl(t+\Delta/2,t)
 =kD_0^{\mathrm{rev}}
 >\log(1/\delta).
\end{equation*}
Thus $K_S\in\mathcal{H}_r^{\mathrm{rev}}(\delta,t)$, so this event forces rejection.

The following two lower-tail inequalities control failures of these premises. If $N\sim\operatorname{Binomial}(n,q)$ has mean $\mu=nq$ and $a\in(0,\mu)$, then for every $\lambda>0$, Markov's inequality applied to the decreasing transform $e^{-\lambda N}$ gives
\begin{align*}
 \Prob(N\le\mu-a)
 &\le e^{\lambda(\mu-a)}\E[e^{-\lambda N}]\\
 &=e^{\lambda(\mu-a)}(1-q+qe^{-\lambda})^n\\
 &\le\exp\{\lambda(\mu-a)+\mu(e^{-\lambda}-1)\},
\end{align*}
where the last inequality uses $1+u\le e^u$. Put $x \coloneq a/\mu$ and choose $\lambda=-\log(1-x)$. The exponent becomes
\begin{equation*}
 -\mu\{x+(1-x)\log(1-x)\}.
\end{equation*}
The function $h(x) \coloneq x+(1-x)\log(1-x)-x^2/2$ satisfies $h(0)=0$ and $h'(x)=-\log(1-x)-x\ge0$ on $[0,1)$; the final inequality follows by integrating $1/(1-u)\ge1$ from $u=0$ to $u=x$. Consequently,
\begin{equation*}
 \Prob(N\le\mu-a)\le\exp\left(-\frac{a^2}{2\mu}\right).
\end{equation*}

For the label tail, let $W_1,\ldots,W_r$ be i.i.d.\ Bernoulli with mean $\rho$ and fix $z<\rho$. For every $\lambda>0$, the same exponential-Markov argument gives
\begin{equation*}
 \Prob(\bar{W}\le z)
 \le e^{\lambda rz}(1-\rho+\rho e^{-\lambda})^r.
\end{equation*}
When $z\in(0,\rho)$, the minimizing value satisfies $e^{-\lambda}=z(1-\rho)/\{\rho(1-z)\}$, and substitution gives
\begin{equation*}
 \Prob(\bar{W}\le z)\le e^{-r\kl(z,\rho)}.
\end{equation*}
The case $z=0$ follows by continuity, while $\rho=1$ makes the lower-tail probability zero whenever $z<1$.

It remains to bound the probability that either rejection premise fails under the conservative alternative $\theta_S=t+\Delta$. The count has mean $\mu=nq$. The sample-size condition gives $\mu\ge\mu^\star>k$. Apply the derived count bound with $a=\mu-k$ to obtain
\begin{equation*}
 \Prob(N_S\le k)
 \le\exp\left\{-\frac{(\mu-k)^2}{2\mu}\right\}.
\end{equation*}
Since $\{N_S<k\}\subseteq\{N_S\le k\}$, the same upper bound controls $\Prob(N_S<k)$. For $\mu>k$, the exponent is increasing in $\mu$. Direct substitution shows that $\mu^\star$ is the larger root of
\begin{equation*}
 \frac{(\mu-k)^2}{2\mu}=A_\beta.
\end{equation*}
Therefore
\begin{equation*}
 \Prob(N_S<k)\le e^{-A_\beta}=\frac{\beta}{2}.
\end{equation*}

Conditional on any $N_S=r\ge k$, apply the derived label bound with $\rho=t+\Delta$ and $z=t+\Delta/2$:
\begin{equation*}
\begin{aligned}
&\Prob\left(\frac{K_S}{r}<t+\frac{\Delta}{2}\,\middle|\,N_S=r\right)\\
&\quad\le\exp\{-r\kl(t+\Delta/2,t+\Delta)\}\\
&\quad\le\exp(-kD_1^{\mathrm{rev}})
<e^{-A_\beta}=\frac{\beta}{2}.
\end{aligned}
\end{equation*}
Adding the count and label failures shows that the sufficient rejection event has probability at least $1-\beta$. The event summed by $\Pi_{\mathrm{rev}}(n)$ includes it, so $\Pi_{\mathrm{rev}}(n)\ge1-\beta$. This proves the closed-form sufficient condition and completes the proposition.

\end{proof}

The exact inequalities reduce to the following rate for thresholds bounded away from 0 and 1, which is the benchmark used to identify the cost of hiding the interval.

\begin{proposition}[Sample-size rate when the interval is revealed]
\label{prop:oracle-rate-v2}
For every fixed $\varepsilon>0$ and $\bar{\delta},\bar{\beta}\in(0,1)$ with $\bar{\delta}+\bar{\beta}<1$, uniformly over $t\in[\varepsilon,1-\varepsilon]$, $m\in(0,1]$, $\delta\in(0,\bar{\delta}]$, and $\beta\in(0,\bar{\beta}]$, as $\Delta\to0$ the minimum labeled sample size for the revealed-location problem satisfies
\begin{equation}
\begin{aligned}
&n_{\mathrm{rev}}^\star(t,m,\Delta,\delta,\beta)\\
&\quad=\Theta_{\varepsilon,\bar{\delta},\bar{\beta}}\!\left(
\frac{t(1-t)}{m\Delta^2}
\left\{\log\frac{1}{\delta}+\log\frac{1}{\beta}\right\}\right).
\end{aligned}
\end{equation}
\end{proposition}

\begin{proof}[Proof of Proposition~\ref{prop:oracle-rate-v2}]
Set $q=m$ in Theorem~\ref{thm:oracle-v2}. For $a,b\in\{0,1/2,1\}$, define $g_{t,a,b}(z) \coloneq \kl(t+az,t+bz)$. When $t\in[\varepsilon,1-\varepsilon]$ and $0\le z\le\varepsilon/2$, both Bernoulli parameters lie in $[\varepsilon/2,1-\varepsilon/2]$. The third derivative of $g_{t,a,b}$ with respect to $z$ is therefore bounded uniformly over this compact set and the finite collection of pairs $(a,b)$. Direct differentiation at zero gives
\begin{equation*}
 g_{t,a,b}(0)=g_{t,a,b}'(0)=0,
 \qquad
 g_{t,a,b}''(0)=\frac{(a-b)^2}{t(1-t)}.
\end{equation*}
Taylor's theorem with its Lagrange remainder now gives, uniformly for $t\in[\varepsilon,1-\varepsilon]$,
\begin{align*}
 \kl(t+\Delta,t)
 &=\frac{\Delta^2}{2t(1-t)}
   +O_\varepsilon(\Delta^3),\\
 \kl(t,t+\Delta)
 &=\frac{\Delta^2}{2t(1-t)}
   +O_\varepsilon(\Delta^3),\\
 \kl(t+\Delta/2,t)
 &=\frac{\Delta^2}{8t(1-t)}
   +O_\varepsilon(\Delta^3),\\
 \kl(t+\Delta/2,t+\Delta)
 &=\frac{\Delta^2}{8t(1-t)}
   +O_\varepsilon(\Delta^3).
\end{align*}

The testing-error divergences in the exact lower bound obey
\begin{equation*}
 \kl(1-\beta,\delta)\ge c_1\log(1/\delta),
 \qquad
 \kl(\delta,1-\beta)\ge c_2\log(1/\beta)
\end{equation*}
for positive constants determined only by $\bar{\delta}$ and $\bar{\beta}$. For the first comparison, divide by $\log(1/\delta)$. As $\delta\to0$, the limit inferior is at least $1-\bar{\beta}>0$; away from zero, continuity and $1-\beta\ge1-\bar{\beta}>\bar{\delta}\ge\delta$ give a positive minimum. The second comparison follows by the same argument with $\beta\to0$ and $1-\delta\ge1-\bar{\delta}>\bar{\beta}\ge\beta$.

The two necessary inequalities in Theorem~\ref{thm:oracle-v2} now give
\begin{equation*}
 n_{\mathrm{rev}}^\star
 \ge c_{\varepsilon,\bar{\delta},\bar{\beta}}\frac{t(1-t)}{m\Delta^2}
 \max\left\{\log\frac{1}{\delta},\log\frac{1}{\beta}\right\}.
\end{equation*}
The maximum of two nonnegative numbers is at least half their sum, which proves the lower rate.

For the upper rate, substitute the two midpoint expansions into the theorem's definitions of $k_{\mathrm{rev}}$ and $\mu_{\mathrm{rev}}^\star$. For all sufficiently small $\Delta$, the two midpoint divergences are bounded below by a positive $\varepsilon$-dependent multiple of $\Delta^2/\{t(1-t)\}$. The floor-plus-one definition therefore gives
\begin{equation*}
 k_{\mathrm{rev}}
 \le C_\varepsilon\frac{t(1-t)}{\Delta^2}
 \left\{\log\frac{1}{\delta}+A_\beta\right\}+1,
 \qquad A_\beta \coloneq \log\frac{2}{\beta}.
\end{equation*}
Because $\beta\le\bar{\beta}<1$,
\begin{equation*}
 A_\beta=\log(1/\beta)+\log2
 \le\left\{1+\frac{\log2}{\log(1/\bar{\beta})}\right\}\log(1/\beta),
\end{equation*}
so this comparison is uniform over the stated error range. The square-root term satisfies
\begin{equation*}
 \sqrt{A_\beta^2+2k_{\mathrm{rev}}A_\beta}\le A_\beta+k_{\mathrm{rev}},
\end{equation*}
so $\mu_{\mathrm{rev}}^\star\le2(k_{\mathrm{rev}}+A_\beta)$. Finally, $\lceil u\rceil\le u+1$ gives
\begin{equation*}
 \left\lceil\frac{\mu_{\mathrm{rev}}^\star}{m}\right\rceil
 \le\frac{2(k_{\mathrm{rev}}+A_\beta)}{m}+1.
\end{equation*}
The threshold restriction gives $t(1-t)\ge\varepsilon(1-\varepsilon)$, $\log(1/\delta)\ge\log(1/\bar{\delta})>0$, and $\log(1/\beta)\ge\log(1/\bar{\beta})>0$. Since $m\le1$, these positive lower bounds and $\Delta\to0$ absorb the additive terms $1/m$ and $1$ uniformly into the leading expression. Consequently, for all sufficiently small $\Delta$,
\begin{equation*}
 \left\lceil\frac{\mu_{\mathrm{rev}}^\star}{m}\right\rceil
 \le C_{\varepsilon,\bar{\delta},\bar{\beta}}\frac{t(1-t)}{m\Delta^2}
 \left\{\log\frac{1}{\delta}+\log\frac{1}{\beta}\right\}.
\end{equation*}
The closed-form calculation in the proof of Proposition~\ref{prop:oracle-achieving-v2} proves the upper rate and completes the proposition.
\end{proof}

\subsection{Unknown-location lower bound}

Packing disjoint mass-$m$ intervals and mixing their locations yields a restriction on every valid audit, independent of its construction.

\begin{proposition}[Unknown-location lower rate]
\label{prop:location-lower-v2}
Fix $\varepsilon>0$ and $\bar{\delta},\bar{\beta}\in(0,1)$ with $\bar{\delta}+\bar{\beta}<1$. Uniformly over $t\in[\varepsilon,1-\varepsilon]$, $\delta\in(0,\bar{\delta}]$, $\beta\in(0,\bar{\beta}]$, and $m\le F_t^-/2$, the testing problem satisfies, as $\Delta\to0$,
\begin{equation}
\begin{aligned}
 n^\star(t,m,\Delta,\delta,\beta)
 =\Omega_{\varepsilon,\bar{\delta},\bar{\beta}}\!\left(
 \frac{t(1-t)}{m\Delta^2}
 \left\{
  \log\left(1+\frac{F_t^-}{m\delta}\right)\right.\right.\\
  \left. \left. +\log\frac{1}{\beta}
 \right\}\right).
\end{aligned}
\end{equation}
\end{proposition}

\begin{proof}[Proof of Proposition~\ref{prop:location-lower-v2}]
Let $J=\lfloor F_t^-/m\rfloor$ and $d_t(\Delta)=\Delta^2/[t(1-t)]$. Atomlessness supplies $J$ disjoint below-threshold intervals of mass $m$. Take a null distribution $Q$ with mean $t$ and alternatives $P_j$ that increase the mean to $t+\Delta$ on interval $j$, leaving the score distribution and all other conditional means unchanged.

Let $L_j=dP_j^{\otimes n}/dQ^{\otimes n}$. For one observation the likelihood ratio equals 1 outside interval $j$, and its conditional second moment inside is $1+d_t(\Delta)$. Distinct intervals have cross moment 1. Independence across observations therefore gives
\begin{equation*}
\E_Q[L_j^2]=\{1+m d_t(\Delta)\}^n,\qquad \E_Q[L_jL_k]=1\quad(j\ne k).
\end{equation*}
The uniform mixture of the alternatives has chi-squared divergence $[\{1+m d_t(\Delta)\}^n-1]/J$. A test with size at most $\delta$ and power at least $1-\beta$ against every alternative separates the mixture from $Q^{\otimes n}$ by total variation at least $1-\delta-\beta$. The TV--chi-squared inequality, followed by the revealed-location data-processing inequalities for one packed interval, gives
\begin{align*}
n&\ge\frac{\log\{1+4J(1-\delta-\beta)^2\}}{\log\{1+m d_t(\Delta)\}},\\
n&\ge\frac{\kl(1-\beta,\delta)}{m\kl(t+\Delta,t)},\\
n&\ge\frac{\kl(\delta,1-\beta)}{m\kl(t,t+\Delta)}.
\end{align*}
For sufficiently small $\Delta$ in the stated interior threshold range, both signal KL divergences are comparable to $\Delta^2/[t(1-t)]$ and $\log(1+m d_t(\Delta))\le m d_t(\Delta)$. Put $s_0=1-\bar{\delta}-\bar{\beta}>0$. The first bound supplies a constant multiple of $\log(1+J)$ after this common scaling. Each binary error divergence in the last two bounds is at least $2s_0^2$ by Pinsker's inequality. They are also at least $(1-\bar{\beta})\log(1/\delta)-\log2$ and $(1-\bar{\delta})\log(1/\beta)-\log2$, respectively. Using the entropy bound when a logarithm is large and the positive Pinsker bound otherwise shows that they dominate the corresponding error logarithms uniformly under the fixed caps. Finally, $J$ is comparable to $F_t^-/m$ because $m\le F_t^-/2$. The maximum of the three necessary bounds is therefore of the claimed order.
\end{proof}

\subsection{Quantile-bin construction}

Fix a bin $C$ before observing an i.i.d.\ binary-outcome sample and write $N_C$ and $\bar{Y}_C$ for its random count and empirical event rate. When $N_C>0$, define the one-sided Bernoulli--KL lower endpoint at error level $\alpha$ by
\begin{equation*}
\begin{aligned}
 L_{C,n}^{\mathrm{KL}}(\alpha)
 & \coloneq \inf\{u\in[0,\bar{Y}_C]:\\[-2pt]
 &\quad N_C\kl(\bar{Y}_C,u)\le\log(1/\alpha)\}.
\end{aligned}
\end{equation*}
When $N_C=0$, set $L_{C,n}^{\mathrm{KL}}(\alpha)=0$. For $r\ge1$, let
\begin{equation*}
\begin{aligned}
 \mathcal{H}_r(\alpha,t)
  \coloneq \biggl\{s\in\{0,\ldots,r\}:\
 &\frac{s}{r}>t,\\[-2pt]
 &r\kl\left(\frac{s}{r},t\right)>\log(1/\alpha)
 \biggr\}.
\end{aligned}
\end{equation*}
Set $\mathcal{H}_0(\alpha,t)=\varnothing$, and define the exact reference-bin rejection probability
\begin{equation*}
\begin{aligned}
 \Pi_{\mathrm{bin}}(n;q,\alpha,t,\Delta)
  \coloneq &\sum_{r=0}^n b(n,r;q)\\[-2pt]
 &{}\times
   \sum_{s\in\mathcal{H}_r(\alpha,t)}b(r,s;t+\Delta).
\end{aligned}
\end{equation*}
The following lemma transfers the revealed-location random-count calculation to a specified bin and its Bernoulli--KL lower endpoint.

\begin{lemma}[One-bin Bernoulli--KL detection rate]
\label{lem:random-count-kl-v2}
Let $C$ be a positive-mass bin fixed independently of an i.i.d. binary-outcome audit sample, with $q_C \coloneq \Prob(C)$ and $\theta_C \coloneq \E[Y\mid C]$. For every $\varepsilon\in(0,1/2)$ and $\bar{\alpha},\bar{\beta}\in(0,1)$ with $\bar{\alpha}+\bar{\beta}<1$, uniformly over $t\in[\varepsilon,1-\varepsilon]$, $\alpha\in(0,\bar{\alpha}]$, and $\beta\in(0,\bar{\beta}]$ as $\Delta\to0$, a sufficient labeled sample size for any bin with $\theta_C\ge t+\Delta$ to satisfy $\Prob\{L_{C,n}^{\mathrm{KL}}(\alpha)>t\}\ge1-\beta$ is
\begin{equation}
 O_{\varepsilon,\bar{\alpha},\bar{\beta}}\!\left(
 \frac{t(1-t)}{q_C\Delta^2}
 \left\{\log\frac{1}{\alpha}+\log\frac{1}{\beta}\right\}
 \right)
\end{equation}
labeled observations.
\end{lemma}

\begin{proof}[Proof of Lemma~\ref{lem:random-count-kl-v2}]
Fix the bin $C$ and abbreviate
\begin{equation*}
 q \coloneq \Prob(C)>0,\qquad
 \theta \coloneq \E[Y\mid C].
\end{equation*}
For observation $i$, let $A_i$ indicate membership in $C$, and write
\begin{equation*}
\begin{aligned}
 N &\coloneq \sum_{i=1}^n A_i,\qquad
 K \coloneq \sum_{i=1}^n A_iY_i,\\
 \bar{Y} &\coloneq K/N\quad\text{when }N>0.
\end{aligned}
\end{equation*}
Thus $N\sim\operatorname{Binomial}(n,q)$, and conditional on $N=r$, the count $K$ is $\operatorname{Binomial}(r,\theta)$.

Apply the revealed-location calculation with region $S=C$, mass $q$, and false-alarm budget $\alpha_0\in(0,\alpha]$. Because $\alpha_0\le\bar{\alpha}$ and $\beta\le\bar{\beta}$, the fixed error range gives $\alpha_0+\beta\le\bar{\alpha}+\bar{\beta}<1$. The rejection set $\mathcal{H}_r^{\mathrm{rev}}(\alpha_0,t)$ in Proposition~\ref{prop:oracle-achieving-v2} is exactly $\mathcal{H}_r(\alpha_0,t)$ defined above, and its reference probability $\Pi_{\mathrm{rev}}(n)$ is exactly $\Pi_{\mathrm{bin}}(n;q,\alpha_0,t,\Delta)$. The proposition's power conclusion therefore gives, whenever $\theta\ge t+\Delta$,
\begin{equation*}
 \Prob\{K\in\mathcal{H}_N(\alpha_0,t)\}
 \ge\Pi_{\mathrm{bin}}(n;q,\alpha_0,t,\Delta).
\end{equation*}

It remains to connect that test event to the reported confidence endpoint. On $K\in\mathcal{H}_N(\alpha_0,t)$, one has $N>0$, $\bar{Y}>t$, and
\begin{equation*}
 N\kl(\bar{Y},t)>\log(1/\alpha_0)\ge\log(1/\alpha).
\end{equation*}
For fixed $\bar{Y}>t$, the map $u\mapsto N\kl(\bar{Y},u)$ is continuous near $t$ and has derivative
\begin{equation*}
 N\frac{u-\bar{Y}}{u(1-u)}<0
 \qquad(0<u<\bar{Y}).
\end{equation*}
Its value at $t$ is strictly above the inversion threshold. Continuity therefore supplies $\eta>0$ such that the value remains above the threshold on $[t,t+\eta]$. Strict decrease in $u$ makes the divergence still larger for every $u<t$; at $u=0$, the same conclusion follows from the binary-KL endpoint convention. Hence the inversion set contains no $u\le t+\eta$, and
\begin{equation*}
 K\in\mathcal{H}_N(\alpha_0,t)
 \quad\Longrightarrow\quad
 L_{C,n}^{\mathrm{KL}}(\alpha)>t.
\end{equation*}
Combining the last two displays yields the exact transfer inequality
\begin{equation*}
 \Prob\{L_{C,n}^{\mathrm{KL}}(\alpha)>t\}
 \ge\Pi_{\mathrm{bin}}(n;q,\alpha_0,t,\Delta).
\end{equation*}

Finally set $\alpha_0=\alpha$. Step 3 of the proof of Proposition~\ref{prop:oracle-achieving-v2} gives the complete random-count and label-separation calculation for this same rejection event. The upper-bound clause in the proof of Proposition~\ref{prop:oracle-rate-v2}, with the revealed mass set to $q=q_C$ and the false-alarm budget set to $\alpha$, reduces that closed-form condition uniformly to
\begin{equation*}
 O_{\varepsilon,\bar{\alpha},\bar{\beta}}\!\left(
 \frac{t(1-t)}{q_C\Delta^2}
 \left\{\log\frac{1}{\alpha}+\log\frac{1}{\beta}\right\}
 \right).
\end{equation*}
At any sample size satisfying that order, the same calculation makes $\Pi_{\mathrm{bin}}(n;q,\alpha,t,\Delta)\ge1-\beta$. The exact transfer inequality then proves the claimed probability that the confidence bound exceeds the threshold and completes the lemma.
\end{proof}

For the finite-sample extensions below, we use an explicit version of the fixed-set bound under the same i.i.d. binary-outcome sampling model. Fix error caps $\bar{\delta},\bar{\beta}\in(0,1)$ with $\bar{\delta}+\bar{\beta}<1$, and suppose $0<t<1$, $0<\Delta\le\min(t,1-t)/4$, $0<\delta\le\bar{\delta}$, and $0<\beta\le\bar{\beta}$. The relative-gap restriction permits uniform Bernoulli information bounds without fixing an interior threshold range; on any fixed interior range it holds for all sufficiently small excesses. The interval results continue to assume known atomless $F$ unless stated otherwise, whereas fixed-bin coverage does not require either assumption. All logarithms are natural, and the constants in these finite-sample bounds may depend on the error caps but not on $F,t,m,\Delta,\delta$, or $\beta$. For a score set $A$, write
\begin{equation*}
\begin{aligned}
U_{p,t}(A)&=\E[(Y-t)\1\{p(X)\in A\}],\\
G_t(A)&=\frac{U_{p,t}(A)}{1-t}.
\end{aligned}
\end{equation*}
Sets and grids are fixed independently of the audit sample. If an independent design sample determines them, every coverage argument is conditional on that sample.

Algorithm~\ref{alg:quantile-bin-audit} states the detection test used by the upper bounds below. We fix all of its inputs before observing any outcome, so the level set may depend on the target mass and excess but never on the audit sample. Because $\kl(\bar{Y}_C,\cdot)$ is continuous and strictly decreasing on $[0,\bar{Y}_C]$ when $\bar{Y}_C>0$, the rejection condition holds exactly when $L_{C,n}^{\mathrm{KL}}(\alpha_{\ell,j,k})>t$, and the test therefore needs no root finding. Theorem~\ref{thm:location-scale-v2} tests the single level $\ell_m=\lceil\log_2(2/m)\rceil$ with $K=1$ and $\alpha_{\ell_m,j,1}=6\delta/(\pi^2j^2)$. Theorem~\ref{thm:fixed-threshold-adaptation} uses levels $1,\ldots,L$ with $K=1$ and the allocation~\eqref{eq:fixed-threshold-allocation}, and Theorem~\ref{thm:new-average} uses the same levels with $K=\infty$ and the allocation~\eqref{eq:new-window-allocation}. Proposition~\ref{prop:new-consistency} lets the depth $L_n$ grow with $n$, with $K=1$ and $\alpha_{\ell,j,1}=36\delta/(\pi^4\ell^2j^2)$.

\begin{algorithm}[tb]
\caption{Quantile-bin Bernoulli--KL audit}
\label{alg:quantile-bin-audit}
\begin{algorithmic}[1]
\REQUIRE atomless $F$, threshold $t$, levels $\mathcal{L}$, $K\in\{1,\infty\}$, error levels $\alpha_{\ell,j,k}$ with $\sum\alpha_{\ell,j,k}\le\delta$, all fixed before sampling; sample $(X_i,Y_i)_{i=1}^n$
\ENSURE reject or retain the null $\mu\le t$ $F$-a.e.\ on $[0,t)$
\FOR{$\ell\in\mathcal{L}$}
\STATE $B_{\ell,1},\ldots,B_{\ell,2^\ell}\gets$ quantile bins of mass $2^{-\ell}$, in score order
\STATE $J_\ell\gets\lfloor2^\ell F_t^-\rfloor$ \COMMENT{complete bins below $t$}
\FOR{$j\le J_\ell$ and $k\le\min(j,K)$}
\STATE $C\gets B_{\ell,j-k+1}\cup\cdots\cup B_{\ell,j}$
\STATE $N_C\gets\#\{i:p(X_i)\in C\}$
\IF{$N_C>0$, $\bar{Y}_C>t$, and $N_C\kl(\bar{Y}_C,t)>\log(1/\alpha_{\ell,j,k})$}
\RETURN reject
\ENDIF
\ENDFOR
\ENDFOR
\RETURN retain
\end{algorithmic}
\end{algorithm}

\subsection{Detection for a fixed score set}
\label{app:new-fixed-set}

All the upper bounds need the same sampling calculation. Conditioning on the number of scores in a fixed set leaves independent Bernoulli outcomes with the set's conditional mean, even when the conditional mean varies across scores inside that set.

\begin{lemma}[Fixed-set detection]
\label{lem:new-fixed-set}
Let $C$ have mass $q>0$ and mean $\theta_C=\E[Y\mid p(X)\in C]$. Let $L_C(\alpha)$ be the one-sided Bernoulli--KL lower confidence bound, with value zero when the set receives no observations. Reject when $L_C(\alpha)>t$. The rejection probability is at most $\alpha$ if $\theta_C\le t$. If $\theta_C\ge t+g$, where $0<g\le\min(t,1-t)/4$, then power is at least $1-\beta$ whenever
\begin{equation}
n\ge\frac{100t(1-t)}{qg^2}\left\{\log\frac{1}{\alpha}+\log\frac{2}{\beta}\right\}.
\label{eq:new-fixed-set-bound}
\end{equation}
\end{lemma}

\begin{proof}
The count $N_C$ has distribution $\operatorname{Binomial}(n,q)$. Conditional on $N_C=r$, the selected outcomes have the product distribution of $r$ independent draws from $Y\mid p(X)\in C$, hence their sum is $\operatorname{Binomial}(r,\theta_C)$. Chernoff inversion gives the stated type-I bound, including the case $r=0$.

For power, set $z=t+g/2$. For $u\in[t,t+g]$, $u(1-u)\le(5/4)t(1-t)$. The integral expression for Bernoulli KL therefore gives
\begin{equation*}
\kl(z,t)\ge\frac{g^2}{10t(1-t)},\qquad \kl(z,t+g)\ge\frac{g^2}{10t(1-t)}.
\end{equation*}
The count bound and the conditional lower-tail bound imply
\begin{align*}
\Prob(N_C<nq/2)&\le e^{-nq/8},\\
\Prob(\bar{Y}_C<z,\ N_C\ge nq/2)&\le e^{-nqg^2/(20t(1-t))}.
\end{align*}
For the second inequality, the binomial lower-tail probability decreases as its mean increases, so it is enough to use mean $t+g$. On the complement of these two events,
\begin{equation*}
N_C\kl(\bar{Y}_C,t)\ge\frac{nqg^2}{20t(1-t)}>\log(1/\alpha)
\end{equation*}
under \eqref{eq:new-fixed-set-bound}, and $\bar{Y}_C>t$. Thus $L_C(\alpha)>t$. Also $g^2/\{t(1-t)\}\le1/16$, so the same sample bound makes each failure probability at most $\beta/2$.
\end{proof}

The lemma also applies to group--bin intersections and to a union of consecutive bins. These are fixed sets, so overlap between different tested sets does not alter their individual bounds. A summable allocation over those sets controls their joint error without an independence assumption.

For the lower bounds, the two binary error divergences obey $\kl(1-\beta,\delta)\ge c\log(1/\delta)$ and $\kl(\delta,1-\beta)\ge c\log(1/\beta)$ under the fixed caps. To verify this, put $s_0=1-\bar{\delta}-\bar{\beta}>0$. Each divergence is at least $2s_0^2$ by the Bernoulli Pinsker inequality. They are also at least $(1-\bar{\beta})\log(1/\delta)-\log2$ and $(1-\bar{\delta})\log(1/\beta)-\log2$, respectively, by bounding binary entropy by $\log2$. For each logarithm, the latter inequality handles large values and the former handles the remaining bounded range. Signal divergences satisfy $\kl(t+h,t)\le h^2/\{t(1-t)\}$ and $\kl(t,t+h)\le2h^2/\{t(1-t)\}$ for $0\le h\le\min(t,1-t)/4$, by the chi-squared bound on KL and $(t+h)(1-t-h)\ge3t(1-t)/4$.

\subsection{Minimax characterization}

To attain the lower bound, we need a tested bin inside every elevated interval with enough mass and a sufficiently large error allocation. We first express the resulting sample requirement for a general fixed grid, then show that the quantile partition supplies both properties at the required order.

\begin{theorem}[Minimax sample complexity for an unknown interval location]
\label{thm:location-scale-v2}
For the testing problem above, fix $\varepsilon>0$ and $\bar{\delta},\bar{\beta}\in(0,1)$ with $\bar{\delta}+\bar{\beta}<1$. Restrict $t\in[\varepsilon,1-\varepsilon]$, $\delta\in(0,\bar{\delta}]$, $\beta\in(0,\bar{\beta}]$, and $m\le F_t^-/2$. As $\Delta\to0$, the minimax labeled sample size satisfies
\begin{equation}
\begin{aligned}
 n^\star(t,m,\Delta,\delta,\beta)
 =\Theta_{\varepsilon,\bar{\delta},\bar{\beta}}\!\left(
 \frac{t(1-t)}{m\Delta^2}
 \left\{ 
 \log\left(1+\frac{F_t^-}{m\delta} \right) \right. \right.\\
  \left.\left.+\log\frac{1}{\beta}
 \right\}\right).
\end{aligned}
\end{equation}
\end{theorem}

\begin{proof}[Proof of Theorem~\ref{thm:location-scale-v2}]
Proposition~\ref{prop:location-lower-v2} supplies the necessary sample order. For the upper bound, a general fixed-grid reduction applies first; the subsequent argument verifies that the dyadic quantile grid used by the theorem satisfies it with the required order. Throughout, constants may depend on $\varepsilon$, $\bar{\delta}$, and $\bar{\beta}$, but not on $m$, $\Delta$, $\delta$, or $\beta$.

\textbf{General fixed-grid reduction.}
Let $\mathcal{B}$ be any finite family of specified score intervals, fixed independently of the audit outcomes, and assign positive lower-tail budgets $\{\alpha_B:B\in\mathcal{B}\}$ satisfying
\begin{equation*}
 \sum_{B\in\mathcal{B}}\alpha_B\le\delta.
\end{equation*}
For every positive-mass bin, let $L_{B,n}^{\mathrm{KL}}(\alpha_B)$ be its one-sided Bernoulli--KL lower endpoint and define
\begin{equation*}
\begin{aligned}
 \mathcal{R}_{\mathcal{B}}(t)
  \coloneq \left\{\exists B\in\mathcal{B}:
 F(B)>0,\ F(B\setminus[0,t))=0,\right.\\
 \left. L_{B,n}^{\mathrm{KL}}(\alpha_B)>t\right\}.
\end{aligned}
\end{equation*}
The binwise Chernoff-inversion calculation gives
\begin{equation*}
 \Prob\{L_{B,n}^{\mathrm{KL}}(\alpha_B)>\theta_B\}\le\alpha_B,
 \qquad \theta_B \coloneq \E[Y\mid p(X)\in B].
\end{equation*}
A union bound therefore places all lower endpoints below their corresponding bin means with probability at least $1-\delta$. Under every law in $\mathcal{P}_0(F,t)$, each specified bin contained below $t$ up to an $F$-null set has $\theta_B\le t$. Hence
\begin{equation*}
 \sup_{P\in\mathcal{P}_0(F,t)}
 P\{\mathcal{R}_{\mathcal{B}}(t)\}\le\delta.
\end{equation*}

For an interval $S\subset[0,t)$, let
\begin{equation*}
\begin{aligned}
 \mathcal{W}_{\mathcal{B}}(S)
  \coloneq \{& B\in\mathcal{B}:F(B)>0,\\
&F(B\setminus[0,t))=0,\ F(B\setminus S)=0\}
\end{aligned}
\end{equation*}
be its positive-mass specified witness bins. Define
\begin{equation*}
\mathfrak{C}_{\mathcal{B},\alpha}(m,t,\beta)
=\sup_S\ \inf_{B\in\mathcal{W}_{\mathcal{B}}(S)}
\frac{\log(1/\alpha_B)+\log(1/\beta)}{F(B)},
\end{equation*}
where the outer supremum ranges over intervals $S\subset[0,t)$ with $F(S)\ge m$. The inner infimum is $+\infty$ if no positive-mass tested bin lies inside $S$ up to an $F$-null set; otherwise it is attained because the tested family is finite.

Fix an alternative and a witnessing interval $S$. When the displayed complexity is finite, choose a minimizing bin $B_S\in\mathcal{W}_{\mathcal{B}}(S)$. Since $\mu(v)\ge t+\Delta$ for $F$-almost every $v\in S$ and $F(B_S\setminus S)=0$,
\begin{equation*}
 \theta_{B_S}
 =\frac{1}{F(B_S)}\int_{B_S}\mu(v)\,dF(v)
 \ge t+\Delta.
\end{equation*}
Moreover, $\alpha_{B_S}\le\delta\le\bar{\delta}$. Apply Lemma~\ref{lem:random-count-kl-v2} with $\bar{\alpha}=\bar{\delta}$ and the fixed cap $\bar{\beta}$. Uniformly over the alternative class, a sufficient sample order is
\begin{equation*}
 O_{\varepsilon,\bar{\delta},\bar{\beta}}\!\left\{
 \frac{t(1-t)}{\Delta^2}
 \mathfrak{C}_{\mathcal{B},\alpha}(m,t,\beta)
 \right\}.
\end{equation*}
At that order the chosen witness has $\Prob\{L_{B_S,n}^{\mathrm{KL}}(\alpha_{B_S})>t\}\ge1-\beta$, and its crossing belongs to $\mathcal{R}_{\mathcal{B}}(t)$. This proves the fixed-grid detection reduction.

Its geometric component can be displayed separately as
\begin{equation*}
 \gamma_{\mathcal{B}}(m;t)
  \coloneq 
 \inf_{\substack{S\subset[0,t)\ {\mathrm{interval}}\\F(S)\ge m}}
 \max_{B\in\mathcal{W}_{\mathcal{B}}(S)}F(B),
\end{equation*}
with the maximum over an empty witness family defined as zero. If every eligible interval has a witness bin whose mass is at least some $\gamma>0$ and whose budget is at least $\underline{\alpha}>0$, then the preceding complexity obeys
\begin{equation*}
 \mathfrak{C}_{\mathcal{B},\alpha}(m,t,\beta)
 \le
 \frac{\log(1/\underline{\alpha})+\log(1/\beta)}{\gamma}.
\end{equation*}
One may take $\gamma=\gamma_{\mathcal{B}}(m;t)$ when a bin attaining the maximum in every witness family also receives budget at least $\underline{\alpha}$.

\textbf{Dyadic quantile-grid specialization.}
Define
\begin{equation*}
\begin{aligned}
 \ell_m& \coloneq \left\lceil\log_2\frac{2}{m}\right\rceil,&
 q_m& \coloneq 2^{-\ell_m},\\
 j_m& \coloneq \left\lfloor\frac{F_t^-}{q_m}\right\rfloor.
\end{aligned}
\end{equation*}
Atomlessness permits an ordered population-quantile partition $\mathcal{B}_m=\{B_{\ell_m,1},\ldots,B_{\ell_m,2^{\ell_m}}\}$ of the score support, with $F(B_{\ell_m,j})=q_m$ for every position $j$. Assign
\begin{equation*}
 \widetilde{\alpha}_j \coloneq \frac{6\delta}{\pi^2j^2}.
\end{equation*}
The grid and allocations are fixed before outcomes, and $\sum_{j\ge1}\widetilde{\alpha}_j\le\delta$. Thus they meet the general reduction's validity premise.

Put $x \coloneq F_t^-/m$ and fix an alternative witness interval $S$. The definition of $\ell_m$ gives $m/4<q_m\le m/2$. If $S$ contained no complete level-$\ell_m$ bin up to an $F$-null set, it could intersect only its two endpoint bins without containing either and would have $F(S)<2q_m\le m$, a contradiction. Thus $S$ contains a witness bin $B_{\ell_m,j}$ up to an $F$-null set, of mass $q_m>m/4$. Because $F(B_{\ell_m,j}\setminus[0,t))=0$,
\begin{equation*}
 j\le j_m\le\frac{F_t^-}{q_m}<\frac{4F_t^-}{m}=4x.
\end{equation*}
The allocation decreases with position, so every possible witness has budget at least $\widetilde{\alpha}_m \coloneq \widetilde{\alpha}_{j_m}$, and
\begin{equation*}
 \log(1/\widetilde{\alpha}_m)
 =\log\frac{\pi^2}{6\delta}+2\log j_m
 =O\!\left(\log(1+x/\delta)\right).
\end{equation*}
Consequently,
\begin{equation*}
 \mathfrak{C}_{\mathcal{B}_m,\widetilde{\alpha}}(m,t,\beta)
 =
 O\!\left[
 \frac{1}{m}
 \left\{\log(1+x/\delta)+\log(1/\beta)\right\}
 \right].
\end{equation*}
Substitution into the general fixed-grid reduction yields
\begin{equation*}
 n=O_{\varepsilon,\bar{\delta},\bar{\beta}}\!\left(
 \frac{t(1-t)}{m\Delta^2}
 \left\{\log(1+x/\delta)+\log(1/\beta)\right\}
 \right).
\end{equation*}
The corresponding audit has false-alarm probability at most $\delta$ and detection probability at least $1-\beta$ uniformly over the null and alternative classes. The lower bound has the same order, proving the minimax rate. The later multiresolution construction nests these dyadic partitions across levels.

\end{proof}

\begin{remark}[Choice of quantile-bin mass]
\label{rem:bin-mass}
Under the parameter conditions of Theorem~\ref{thm:location-scale-v2}, consider an equal-probability quantile partition with common bin mass $q\le m/2$. Write $J=\lfloor F_t^-/q\rfloor$ for the number of complete bins below $t$ and assign position $j$ the error probability $\alpha_j=6\delta/(\pi^2j^2)$. For sufficiently small $\Delta>0$, a sufficient sample size for power at least $1-\beta$ against every uniformly elevated interval of mass at least $m$ is
\begin{equation*}
n\ge C\frac{t(1-t)}{q\Delta^2}
\left\{\log\frac{\pi^2J^2}{6\delta}+\log\frac{1}{\beta}\right\},
\end{equation*}
where $C$ depends only on the fixed threshold range and error caps. Every such interval contains a complete bin of mass $q$, and that bin receives error probability at least $6\delta/(\pi^2J^2)$. Lemma~\ref{lem:random-count-kl-v2} gives the bound. Any admissible choice with $q\ge c m$ for fixed $c>0$ therefore attains the rate of Theorem~\ref{thm:location-scale-v2}, with constants depending on $c$.
\end{remark}

\subsection{Monotonicity and approximate calibration}
\label{app:new-structure}

Monotonicity and a pointwise calibration bound can restrict where an elevated interval occurs. To exploit that information, fix $t$ before the audit, choose a dyadic bin mass $q\in(m/4,m/2]$, and rank complete bins downward from the threshold. Giving rank $r$ budget $6\delta/(\pi^2r^2)$ favors nearby bins while preserving type-I control over all locations.

\begin{proposition}[Monotone conditional means]
\label{prop:new-monotone}
Suppose $\mu$ has a nondecreasing version on $[0,t)$. Under the uniformly elevated interval alternative of mass at least $m$, where $0<m\le F_t^-/2$, the ranked-bin algorithm detects the violation with probability at least $1-\beta$ whenever
\begin{equation}
n\ge C\left[\frac{t(1-t)}{m\Delta^2}\left\{\log\frac{1}{\delta}+\log\frac{1}{\beta}\right\}\right].
\label{eq:new-monotone-rate}
\end{equation}
This order is minimax over nondecreasing conditional means. Without monotonicity the same algorithm retains the unknown-location upper bound of Theorem~\ref{thm:location-scale-v2}.
\end{proposition}

\begin{proof}
A nondecreasing mean that exceeds $t+\Delta$ on an interval of mass at least $m$ also exceeds it on the terminal mass-$m$ portion below $t$, up to null sets. The highest complete grid bin below $t$ lies in this portion: its mass is $q$ and the untested boundary piece has mass less than $q$, so their total mass is at most $2q\le m$. This bin has rank one and mass comparable to $m$. Lemma~\ref{lem:new-fixed-set} proves \eqref{eq:new-monotone-rate}.

For necessity, let $[a,t)$ have mass $m$. Take $\mu_0=t$ below $t$ and $\mu_0=t+\Delta$ at or above $t$. Take $\mu_1=t$ below $a$ and $\mu_1=t+\Delta$ at or above $a$. Both are globally nondecreasing, the first is a rule-out null, and they differ only on $[a,t)$. Their one-observation divergences are exactly $m\kl(t,t+\Delta)$ and $m\kl(t+\Delta,t)$. The revealed-location lower bound gives the required order. Choosing identical means above $t$ is essential; otherwise those observations could reveal the alternative.

Without monotonicity, a uniformly elevated interval still contains a complete bin of mass $q$. Its downward rank is at most $F_t^-/q\le4F_t^-/m$, so its log inverse budget is $O(\log(1+F_t^-/(m\delta)))$. The fixed-set lemma gives the general upper order.
\end{proof}

\begin{proposition}[A pointwise calibration bound]
\label{prop:new-pointwise-calibration}
If $\mu(v)\le v+\eta$ almost everywhere below $t$, then every uniformly elevated interval lies in $(t-\eta,t)$ up to null sets. Put $R=F((t-\eta,t))$. The same downward-ranked algorithm detects the violation with probability at least $1-\beta$ whenever
\begin{equation}
n\ge C\left[\frac{t(1-t)}{m\Delta^2}\left\{\log\left(1+\frac{R}{m\delta}\right)+\log\frac{1}{\beta}\right\}\right].
\label{eq:new-pointwise-calibration-rate}
\end{equation}
The ranking and error allocations are independent of $\eta$.
\end{proposition}

\begin{proof}
The two inequalities $t+\Delta\le\mu(v)\le v+\eta$ force $v\ge t+\Delta-\eta>t-\eta$. In particular, existence implies $R\ge m$. A contained bin has downward rank at most $R/q+1\le4R/m+1$. Apply Lemma~\ref{lem:new-fixed-set} with its assigned budget.
\end{proof}

An average calibration bound has a different consequence. Define $\operatorname{CutCE}(p)=\sup_I|\E[(Y-p(X))\1\{p(X)\in I\}]|$, with the supremum over score intervals. If this is at most $\eta$, an interval $S\subset[0,t)$ of mass $m_S$ and average excess $\Delta_S>0$ satisfies
\begin{equation}
\begin{aligned}
&m_S\Delta_S+\E[(t-p(X))\1\{p(X)\in S\}]\\
&\qquad=\E[(Y-p(X))\1\{p(X)\in S\}]\le\eta.
\end{aligned}
\label{eq:new-average-calibration}
\end{equation}
Thus $m_S\Delta_S\le\eta$. If all its scores are at least $b$ below $t$, then $m_S(\Delta_S+b)\le\eta$. The essential supremum of its scores must therefore approach $t$ within $\eta/m_S-\Delta_S$. This constrains the interval's upper end, whereas the pointwise condition above confines the interval to $(t-\eta,t)$ up to null sets. The conclusion follows from the displayed identity and nonnegativity of $t-p(X)$ on $S$.

The ranking and allocation in these power refinements are fixed for $t$. Guarantees across thresholds follow from the common bin-mean coverage event.

\subsection{Lipschitz conditional means}
\label{app:new-smooth}

Smoothness limits how sharply the conditional event rate can rise, but it does not determine where an unsafe interval occurs. A packing of separated smooth bumps makes this distinction precise.

\begin{proposition}[Smooth alternatives with unknown location]
\label{prop:new-smooth}
Suppose $F$ has a density bounded above by $f_{\max}<\infty$ on $[0,t)$, and fix $L>0$. Restrict both nulls and alternatives to $L$-Lipschitz conditional means on $[0,1]$. If $f_{\max}\Delta/L\le m\le F_t^-/2$, then the minimax sample complexity for uniformly elevated intervals remains
\begin{equation}
\Theta\left[\frac{t(1-t)}{m\Delta^2}\left\{\log\left(1+\frac{F_t^-}{m\delta}\right)+\log\frac{1}{\beta}\right\}\right]
\label{eq:new-smooth-rate}
\end{equation}
under $0<\Delta\le\min(t,1-t)/4$ and the fixed error caps.
\end{proposition}

\begin{proof}
The existing algorithm's upper bound holds on this subclass, so only necessity needs proof. First suppose $m\le F_t^-/8$. Form $J=\lfloor F_t^-/(4m)\rfloor$ disjoint consecutive blocks of score probability $4m$ below $t$. In each block choose a central interval $S_j$ of mass $m$, leaving probability at least $m$ on each side. A buffer of probability $m$ has score width at least $m/f_{\max}\ge\Delta/L$. Hence
\begin{equation*}
h_j(x)=\max\{\Delta-L\operatorname{dist}(x,S_j),0\}
\end{equation*}
is supported inside its own block, up to boundary points where it is zero. It is $L$-Lipschitz, equals $\Delta$ on $S_j$, and its support has probability at most $m+2f_{\max}\Delta/L\le3m$.

Take null mean $\mu_0=t$ and alternative mean $\mu_j=t+h_j$ on $[0,1]$. These means are admissible and the alternative has a uniformly elevated mass-$m$ interval. Write $\Lambda_j$ for the $n$-sample likelihood ratio with respect to the null. For one observation, the likelihood-ratio increment is $1+h_j(p(X))(Y-t)/\{t(1-t)\}$. Disjoint supports and conditional mean zero under the null give
\begin{equation*}
\begin{aligned}
\E_0[\Lambda_j\Lambda_k]&=1\quad(j\ne k),\\
\E_0[\Lambda_j^2]&=\left(1+\frac{\E[h_j(p(X))^2]}{t(1-t)}\right)^n\\
&\le\left(1+\frac{3m\Delta^2}{t(1-t)}\right)^n.
\end{aligned}
\end{equation*}
For the uniform mixture, its chi-squared divergence from the null is therefore at most $\{(1+3m\Delta^2/\{t(1-t)\})^n-1\}/J$. A test of size at most $\delta$ and power at least $1-\beta$ against each alternative forces total variation at least $1-\delta-\beta\ge s_0$, where $s_0=1-\bar{\delta}-\bar{\beta}>0$. The TV--chi-squared inequality gives
\begin{equation*}
\chi^2\ge4s_0^2.
\end{equation*}
It follows that
\begin{equation*}
n\ge\frac{t(1-t)}{3m\Delta^2}\log(1+4Js_0^2).
\end{equation*}
For any one bump, the signal-divergence comparisons above and its support mass at most $3m$ bound each one-observation KL divergence by $6m\Delta^2/\{t(1-t)\}$. Forward and reverse data processing therefore also give $n\ge c t(1-t)\log(1/\delta)/(m\Delta^2)$ and $n\ge c t(1-t)\log(1/\beta)/(m\Delta^2)$. The maximum of these three necessary bounds gives their sum up to a constant. Since $J$ is comparable to $F_t^-/m$, this is the claimed lower order.

If $F_t^-/8<m\le F_t^-/2$, use a single mass-$m$ prefix interval below $t$. Set $h=\Delta$ on it, decrease linearly at slope $L$ to its right, and then set $h=0$. The remaining probability below $t$ is at least $m$, hence there is enough score width for the ramp. The support mass is at most $2m$. Forward and reverse KL comparisons give the revealed-location order, which agrees with \eqref{eq:new-smooth-rate} because $F_t^-/m<8$.
\end{proof}

\subsection{Quantile bins from independent unlabeled scores}
\label{app:new-estimated-grid}

When the score distribution must be estimated, we can construct the grid from an independent sample of unlabeled scores. Conditioning on that sample preserves binwise coverage, while accuracy of the estimated quantiles determines whether the bins retain enough mass for the detection bound.

\begin{proposition}[Independent estimated quantiles]
\label{prop:new-estimated-grid}
Let $0<m\le F_t^-/2$ and $0<\xi<1$. Draw an independent sample of $N$ unlabeled scores from the atomless distribution $F$. Put $K=\lceil4/m\rceil$, take interior cutpoints at empirical quantiles with ranks $\lceil Nj/K\rceil$, $1\le j<K$, and use 0 and 1 as the exterior edges. If
\begin{equation}
N\ge2048m^{-2}\log(2/\xi),
\label{eq:new-design-size}
\end{equation}
then, with probability at least $1-\xi$, every true bin mass is between $m/8$ and $3m/8$. Conditional on any such design, a mass-$m$ uniformly elevated interval contains a complete bin and is detected at the sample order in Theorem~\ref{thm:location-scale-v2}. Unconditional power is at least $1-\beta-\xi$. Simultaneous bin-mean coverage has error at most $\delta$ unconditionally, without adding $\xi$ to that error.
\end{proposition}

\begin{proof}
Write $q=1/K\in[m/5,m/4]$ and let $\widehat{H}_N$ be the empirical CDF of the design scores, estimating $H(v)=F([0,v])$. The Dvoretzky--Kiefer--Wolfowitz inequality with Massart's constant gives
\begin{equation*}
\Prob\left(\sup_x|\widehat{H}_N(x)-H(x)|>\epsilon\right)\le2e^{-2N\epsilon^2}.
\end{equation*}
Take $\epsilon=\sqrt{\log(2/\xi)/(2N)}$. Almost surely there are no sample ties. On the displayed event's complement, the difference between a true bin mass and $q$ is at most $2\epsilon+1/N$. Exterior bins obey the same conservative bound. Under \eqref{eq:new-design-size}, $\epsilon\le m/64$ and $1/N\le m/64$, so
\begin{equation*}
m/8\le q-3m/64\le F(B)\le q+3m/64\le3m/8.
\end{equation*}
An interval containing no complete bin meets at most two bins and has mass less than $3m/4$. It cannot have mass at least $m$. A contained bin therefore exists, has mass at least $m/8$, and inherits the uniform gap. Order bins upward and use $\alpha_j=6\delta/(\pi^2j^2)$. Since preceding bins also have mass at least $m/8$, an eligible contained bin has index at most $8F_t^-/m+1$. Lemma~\ref{lem:new-fixed-set} gives the upper bound in Theorem~\ref{thm:location-scale-v2}.

For every independent design, whether or not its masses satisfy these bounds, conditioning fixes the bins and leaves the audit pairs i.i.d. Conditional union-bound coverage thus has error at most $\delta$ for every design; averaging preserves that bound. The good-design event is needed only for the power calculation, which gives unconditional failure at most $\beta+\xi$.
\end{proof}

For an overall missed-detection target $\beta$, we can divide the budget between grid estimation and detection by using $\xi=\beta/2$ and audit power at least $1-\beta/2$.

\subsection{Discrete scores and atoms}
\label{app:new-atoms}

For a finite-valued score, testing each distinct value separately represents every score-measurable decision change. With smaller atoms in a more general distribution, we can instead retain whole score values while constructing bins of comparable mass.

\begin{proposition}[Singleton bins and whole atoms]
\label{prop:new-atoms}
For a score with a known finite set of possible values, singleton-bin confidence intervals give simultaneous coverage of the event probabilities at all positive-mass score values. If the upper bounds for every below-threshold positive-mass singleton are at most $t$, then the policy is fully score-conditionally rule-out safe, with the stated simultaneous confidence.

More generally, suppose $F$ is known, $m\le F_t^-$, and every atom below $t$ has mass at most $m/8$. There is a partition of $[0,t)$ into consecutive whole-value bins with masses between $3m/40$ and $3m/8$. Applying the fixed-set algorithm to this partition gives the upper bound in Theorem~\ref{thm:location-scale-v2} for uniformly elevated intervals when $m\le F_t^-/2$.
\end{proposition}

\begin{proof}
Every score-measurable set for a finite-valued score is a union of its singleton bins. On the simultaneous coverage event, the claimed upper conditions imply $\mu(v)\le t$ at each below-threshold value of positive probability. Additivity gives the result for every such union.

For the second assertion, let $K=\lceil4F_t^-/m\rceil$ and $q=F_t^-/K\in[m/5,m/4]$. Place successive cutpoints at the $q,2q,\ldots,(K-1)q$ quantiles of the measure restricted to $[0,t)$, assigning a cutpoint's entire atom to the lower bin. If $e_j$ is the cumulative overshoot at cut $j$, then $0\le e_j\le m/8$ and $e_0=e_K=0$. Bin $j$ has mass
\begin{equation*}
q+e_j-e_{j-1}\in[q-m/8,q+m/8]\subseteq[3m/40,3m/8].
\end{equation*}
Since $q>m/8$, successive cuts do not coincide at one atom. Each bin contains whole score values. An interval of mass at least $m$ cannot meet only two partial bins, since their total mass is less than $m$. A contained bin inherits the uniform gap. Allocating $\delta/K$ to each bin and applying Lemma~\ref{lem:new-fixed-set} gives log inverse budget $O(\log(1+F_t^-/(m\delta)))$ and the claimed upper order.
\end{proof}

The small-atom assumption ensures bins of comparable mass for the detection bound. Large atoms can be retained as individual bins. Simultaneous guarantees across thresholds follow by applying the bin-union theorem to a common partition.

\subsection{Comparison with the pooled rule-out test}
\label{app:new-pooled}

A pooled test retains only membership in $[0,t)$ and the pooled outcome count, discarding the pairing between scores and outcomes within that region. Averaging can then dilute an elevated interval's excess or offset it entirely with lower event rates elsewhere, as the two cases below show.

\begin{proposition}[Dilution and masking]
\label{prop:new-pooled}
Suppose an interval $S\subset[0,t)$ has mass $m$ and mean $t+\Delta$, while the rest of $[0,t)$ has mean $t$. The pooled conditional mean is $t+m\Delta/F_t^-$. The minimax sample complexity for testing that pooled mean against $t$ is
\begin{equation}
\Theta\left[\frac{t(1-t)F_t^-}{m^2\Delta^2}\left\{\log\frac{1}{\delta}+\log\frac{1}{\beta}\right\}\right]
\label{eq:new-pooled-rate}
\end{equation}
under $0<\Delta\le\min(t,1-t)/4$ and the fixed error caps. If the background instead has mean $r<t$ and $m\Delta\le(F_t^- -m)(t-r)$, then any level-$\delta$ test based only on the pooled observations has rejection probability at most $\delta$ under this distribution, for every sample size.
\end{proposition}

\begin{proof}
The pooled mean is the mass-weighted average of the interval and background means. With background $t$, its gap is $d=m\Delta/F_t^-$. The revealed-location theorem applied to the known region $[0,t)$ of mass $F_t^-$ gives $t(1-t)/(F_t^-d^2)$ times the error logarithms, which is \eqref{eq:new-pooled-rate}. This is a lower as well as upper bound for the pooled experiment, because each retained observation has exactly the membership probability $F_t^-$ and conditional Bernoulli mean $t+d$.

With background $r$, the masking condition makes the pooled mean $\bar{\theta}$ at most $t$. Take another distribution with the same score marginal and mean identically $\bar{\theta}$ below $t$, leaving the retained outside-region information unchanged. This is a full rule-out null. The two distributions induce the same distribution of the pooled observations, so a level-$\delta$ pooled test has the same rejection probability under both. The fine interval nevertheless has gain $m\Delta/(1-t)>0$.
\end{proof}

Relative to the unknown-location rate in Theorem~\ref{thm:location-scale-v2}, the ratio in the first case is, up to constants,
\begin{equation*}
\frac{F_t^-}{m}\frac{\log(1/\delta)+\log(1/\beta)}{\log(1+F_t^-/(m\delta))+\log(1/\beta)}.
\end{equation*}
The factor $F_t^-/m$ describes the loss from dilution before accounting for the different logarithmic terms. In the second case, averaging removes the detectable pooled excess altogether, so even an arbitrarily large pooled sample cannot distinguish the local violation from a rule-out null.

\subsection{Audit design in net-benefit units}
\label{app:new-design-interpretation}

For a set of exact mass $m$ and average excess $\Delta$, the gain $G_t(S)=m\Delta/(1-t)$ converts an audit design into net-benefit units. A target gain $G$ at that mass corresponds to $\Delta=(1-t)G/m$, but the conversion changes with mass because a larger set can achieve the same gain with a smaller average excess. Audit planning should therefore specify mass and excess separately, together with whether the excess holds almost everywhere, as in Theorem~\ref{thm:location-scale-v2}, or only on average, as in Theorem~\ref{thm:new-average}.

\section{Detection across score resolutions}
\label{app:multiresolution}

We can avoid specifying the interval mass by testing nested quantile partitions. The error allocation determines the resulting detection rate: a common allocation supports comparisons across thresholds, while an allocation tuned to a fixed threshold attains the fixed-mass minimax rate. We give these constructions in turn.

\begin{theorem}[Detection across score resolutions]
\label{thm:location-upper-v2}
Under the testing model above, fix $L\ge1$. For every $\delta\in(0,1)$ there exists a nested quantile-bin algorithm, fixed independently of the audit outcomes, whose false-alarm probability is at most $\delta$ uniformly over $\mathcal{P}_0(F,t)$ for every downstream threshold $t$. For every $\varepsilon\in(0,1/2)$ and $\bar{\delta},\bar{\beta}\in(0,1)$ with $\bar{\delta}+\bar{\beta}<1$, uniformly over $\delta\in(0,\bar{\delta}]$, $t\in[\varepsilon,1-\varepsilon]$, $\beta\in(0,\bar{\beta}]$, and $m\in[2^{1-L},F_t^-/2]$ as $\Delta\to0$, a sufficient labeled sample size for detection probability at least $1-\beta$ uniformly over $\mathcal{P}_1(F,t,m,\Delta)$ is
\begin{equation}
\begin{aligned}
O_{\varepsilon,\bar{\delta},\bar{\beta}}\!\biggl(&
\frac{t(1-t)}{m\Delta^2}\biggl\{
\log\left(1+\frac{F_t^-}{m\delta}\right)\\
&{}+\log\frac{1}{\beta}+\log\log\frac{4}{m}
\biggr\}\biggr)
\end{aligned}
\end{equation}
labeled observations.
\end{theorem}

\begin{proof}[Proof of Theorem~\ref{thm:location-upper-v2}]

\textbf{Construction.}
Fix $L\ge1$ and $\delta\in(0,1)$. Atomlessness permits a nested quantile partition at every level $\ell=1,\ldots,L$. Write
\begin{equation*}
 \cB_\ell=\{B_{\ell,1},\ldots,B_{\ell,2^\ell}\},
 \qquad F(B_{\ell,j})=q_\ell \coloneq 2^{-\ell},
\end{equation*}
with the bins ordered along the score axis and each level-$\ell$ bin equal, up to an $F$-null boundary, to the union of its two children at level $\ell+1$. All bins are fixed before outcomes are observed. Throughout this construction, a bin is eligible below a threshold or contained in an affected interval when the corresponding set difference has $F$-mass zero. This essential containment convention is invariant to the choice of quantile-boundary representatives.

Assign the binwise error budgets
\begin{equation*}
 \alpha_{\ell,j} \coloneq \frac{36\delta}{\pi^4\ell^2j^2},
\end{equation*}
and let
\begin{equation*}
 L_{\ell,j}^{\mathrm{KL}}
  \coloneq L_{B_{\ell,j},n}^{\mathrm{KL}}(\alpha_{\ell,j})
\end{equation*}
be the one-sided Bernoulli--KL confidence bound introduced above. For a downstream threshold $t$, define the rejection event
\begin{equation*}
\begin{aligned}
\mathcal{R}_L(t)\coloneq\bigl\{&\exists\,\ell\le L,\ j\le2^\ell:\\
&F(B_{\ell,j}\setminus[0,t))=0,\\
&L_{\ell,j}^{\mathrm{KL}}>t\bigr\}.
\end{aligned}
\end{equation*}
The hierarchy and binwise allocations are independent of the audit outcomes, so the same reported bounds can be compared with each threshold using its eligible bins.

\textbf{Simultaneous guarantee.}
Fix a bin $B_{\ell,j}$ and set
\begin{equation*}
\begin{aligned}
 A_i& \coloneq \1\{p(X_i)\in B_{\ell,j}\},&
 q& \coloneq q_\ell,\\
 \theta& \coloneq \theta_{\ell,j}
  \coloneq \E[Y\mid p(X)\in B_{\ell,j}],&
 \alpha& \coloneq \alpha_{\ell,j}.
\end{aligned}
\end{equation*}
The observations $(A_i,Y_i)$ are i.i.d., $q>0$, and the reported lower confidence limit is exactly $L_{B_{\ell,j},n}^{\mathrm{KL}}(\alpha_{\ell,j})$. The binwise calculation above therefore gives
\begin{equation*}
 \Prob\{L_{\ell,j}^{\mathrm{KL}}>\theta_{\ell,j}\}
 \le\alpha_{\ell,j}.
\end{equation*}

Now sum the binwise budgets. Since the hierarchy is finite,
\begin{align*}
 \sum_{\ell=1}^L\sum_{j=1}^{2^\ell}\alpha_{\ell,j}
 &\le\frac{36\delta}{\pi^4}
 \left(\sum_{\ell=1}^\infty\frac{1}{\ell^2}\right)
 \left(\sum_{j=1}^\infty\frac{1}{j^2}\right)\\
 &=\frac{36\delta}{\pi^4}\cdot\frac{\pi^2}{6}\cdot\frac{\pi^2}{6}
 =\delta.
\end{align*}
A union bound proves simultaneous coverage. No independence among nested bin statistics is used. On the coverage event, $L_{\ell,j}^{\mathrm{KL}}>t$ implies $\theta_{\ell,j}\ge L_{\ell,j}^{\mathrm{KL}}>t$. The same coverage event supports these implications for every $t\in(0,1)$. Under $\mathcal{P}_0(F,t)$, every specified bin essentially contained below $t$ has mean at most $t$, because its portion outside $[0,t)$ has $F$-mass zero. Thus the test cannot reject on the coverage event, and its false-alarm probability is at most $\delta$.

\textbf{Interval containment and uniform detection at the target mass.}
Fix an arbitrary law $P\in\mathcal{P}_1(F,t,m,\Delta)$, and let $S$ be an interval that witnesses its membership in the alternative class. All probabilities in this part of the proof are under $P$. Introduce the proof indices
\begin{equation*}
\begin{aligned}
 \ell_m& \coloneq \left\lceil\log_2\frac{2}{m}\right\rceil,&
 q_m& \coloneq 2^{-\ell_m},\\
 j_m& \coloneq \left\lfloor\frac{F_t^-}{q_m}\right\rfloor,&
 \alpha_m& \coloneq \frac{36\delta}{\pi^4\ell_m^2j_m^2}.
\end{aligned}
\end{equation*}
The index $j_m$ is the last level-$\ell_m$ bin that can lie below $t$. Because the allocated budget decreases with the bin index, $\alpha_m$ is the smallest allocation among those bins. By the definition of $\ell_m$,
\begin{equation*}
 \ell_m-1<\log_2(2/m)\le\ell_m.
\end{equation*}
Exponentiating the two sides after multiplying by $-1$ gives
\begin{equation*}
 \frac{m}{4}<2^{-\ell_m}\le\frac{m}{2},
\end{equation*}
which is $m/4<q_m\le m/2$. The condition $m\ge2^{1-L}$ gives $\log_2(2/m)\le L$ and hence $\ell_m\le L$.

The interval $S$ contains a full bin at level $\ell_m$ up to an $F$-null set. Otherwise, because $S$ and the bins are ordered intervals, $S$ would intersect only its left and right endpoint bins without containing either bin up to an $F$-null set. Atomlessness makes boundary points null, so
\begin{equation*}
 F(S)<q_m+q_m\le m,
\end{equation*}
contradicting $F(S)\ge m$. Thus $S$ contains some $B_{\ell_m,j}$ up to an $F$-null set. Since $S\subset[0,t)$, this same bin satisfies $F(B_{\ell_m,j}\setminus[0,t))=0$. Its cumulative mass through the right edge, after ignoring score-support gaps and null boundary points, is at most $F_t^-$. Every level-$\ell_m$ bin has mass $q_m$, so
\begin{equation*}
 jq_m\le F_t^-,
 \qquad j\le\left\lfloor\frac{F_t^-}{q_m}\right\rfloor=j_m.
\end{equation*}
The error budgets decrease with $j$, hence $\alpha_{\ell_m,j}\ge\alpha_m$.

On the contained bin, the population mean satisfies
\begin{equation*}
 \theta_{\ell_m,j}
 =\frac{1}{q_m}\int_{B_{\ell_m,j}}\mu(v)dF(v)
 \ge t+\Delta.
\end{equation*}
The bin was fixed before observing outcomes, has mass $q_m$, and receives allocation $\alpha_{\ell_m,j}\ge\alpha_m$. It therefore meets the one-bin lemma's assumptions. The sample reduction below verifies the lemma's detection condition uniformly over every possible contained bin.

\textbf{Sample-rate reduction.}
Now impose the parameter range in the theorem and put $x \coloneq F_t^-/m$. The preceding geometry gives $q_m>m/4$, $j_m<4x$, and $\ell_m\le\log_2(4/m)$. Hence
\begin{align*}
 \log(1/\alpha_m)
 &=\log\frac{\pi^4}{36\delta}+2\log\ell_m+2\log j_m\\
 &=O\!\left(
   \log\left(1+\frac{x}{\delta}\right)+\log\log\frac{4}{m}
  \right).
\end{align*}
The fixed error range and the budget allocation give $\alpha_{\ell_m,j}\le\delta\le\bar{\delta}$. Apply the rate clause of Lemma~\ref{lem:random-count-kl-v2} with caps $\bar{\alpha}=\bar{\delta}$ and $\bar{\beta}$ to the contained bin using its actual allocation $\alpha_{\ell_m,j}\ge\alpha_m$. A sample size of order
\begin{equation*}
 \frac{t(1-t)}{q_m\Delta^2}
 \left\{
  \log\frac{1}{\alpha_m}+\log\frac{1}{\beta}
 \right\}
\end{equation*}
therefore makes $P\{L_{\ell_m,j}^{\mathrm{KL}}>t\}\ge1-\beta$. Substituting the bounds on $q_m$ and $\alpha_m$ gives the sufficient sample order displayed in the theorem. Since the contained bin is eligible below $t$ under the essential-containment convention, its lower-endpoint crossing implies $\mathcal{R}_L(t)$. The alternative law was arbitrary, so detection holds uniformly over $\mathcal{P}_1(F,t,m,\Delta)$. The hierarchy and its allocations were fixed before outcomes and did not change with $t$, $m$, or $\Delta$; those parameters only identify which already fixed bin witnesses detection. This proves the adaptive guarantee and completes the proof.
\end{proof}

\subsection{Rate-optimal mass adaptation at a fixed threshold}
\label{app:fixed-threshold-adaptation}

Fixing the threshold permits error allocation according to the number of bins that can be tested below it. These counts grow geometrically across levels, so an allocation based on them can cover the hierarchy without a separate penalty for the level index.

\begin{theorem}[Mass adaptation at a fixed threshold]
\label{thm:fixed-threshold-adaptation}
Use the known atomless score distribution and i.i.d. sampling model of Theorem~\ref{thm:location-scale-v2}. Fix $t$ and $L\ge1$ before observing the audit outcomes. There exists an algorithm using the nested quantile partitions at levels $1,\ldots,L$, independent of $m$ and $\Delta$, with type-I error at most $\delta$ under full score-conditional rule-out safety. Under the threshold and error-cap conditions of Proposition~\ref{prop:oracle-rate-v2}, for every $2^{1-L}\le m\le F_t^-/2$, it has power at least $1-\beta$ against every uniformly elevated interval of mass at least $m$ and excess at least $\Delta$, for sufficiently small $\Delta>0$, whenever
\begin{equation}
n\ge C\frac{t(1-t)}{m\Delta^2}
\left\{\log\left(1+\frac{F_t^-}{m\delta}\right)+\log\frac{1}{\beta}\right\}.
\label{eq:fixed-threshold-adaptation}
\end{equation}
The constant $C$ depends only on the fixed threshold range and error caps. At each represented $m$, this order is minimax by Theorem~\ref{thm:location-scale-v2}.
\end{theorem}

\begin{proof}
At level $\ell$, let $J_\ell=\lfloor2^\ell F_t^-\rfloor$ be the number of complete quantile bins below $t$, using the essential-containment convention. Skip levels with $J_\ell=0$. For every tested bin in a nonempty level, assign
\begin{equation}
\alpha_{\ell,j}=\frac{\delta}{2J_\ell^2},
\qquad 1\le j\le J_\ell,
\label{eq:fixed-threshold-allocation}
\end{equation}
and apply the existing one-sided Bernoulli--KL test. Reject the null if any tested bin rejects. The partition and error levels depend only on $F,t,L,\delta$, so they are fixed independently of the audit outcomes and do not use $m$ or $\Delta$.

Since $\lfloor2x\rfloor\ge2\lfloor x\rfloor$, the nonzero counts $J_\ell$ at least double at each successive level. If $\ell_0$ is the first nonempty level, then $J_{\ell_0+r}\ge2^rJ_{\ell_0}\ge2^r$. Consequently,
\begin{align*}
\sum_{\ell=1}^L\sum_{j=1}^{J_\ell}\alpha_{\ell,j}
&=\frac{\delta}{2}
\sum_{\substack{1\le\ell\le L\\J_\ell>0}}\frac{1}{J_\ell}\\
&\le\frac{\delta}{2}\sum_{r=0}^{\infty}2^{-r}
=\delta.
\end{align*}
A union bound over the binwise Chernoff bounds gives type-I error at most $\delta$. Dependence among the nested-bin statistics does not affect this argument.

Fix a uniformly elevated alternative. At level $\ell_m=\lceil\log_2(2/m)\rceil\le L$, the bin mass $q_m=2^{-\ell_m}$ lies in $(m/4,m/2]$. The containment argument supplies a complete bin inside the unsafe interval, up to an $F$-null set. This bin has mean at least $t+\Delta$ and
\begin{equation*}
1\le J_{\ell_m}
\le\frac{F_t^-}{q_m}
<\frac{4F_t^-}{m}.
\end{equation*}
Its allocated error level therefore satisfies
\begin{align*}
\log(1/\alpha_{\ell_m,j})
&=\log\frac{2J_{\ell_m}^2}{\delta}\\
&\le\log\frac{32(F_t^-/m)^2}{\delta}\\
&=O\!\left(\log\left(1+\frac{F_t^-}{m\delta}\right)\right).
\end{align*}
The last comparison is uniform for $F_t^-/m\ge2$ and $0<\delta<1$. Lemma~\ref{lem:random-count-kl-v2}, applied to this bin of mass greater than $m/4$, gives power at least $1-\beta$ under \eqref{eq:fixed-threshold-adaptation}. Its rejection implies rejection by the full algorithm, proving the upper bound uniformly over the alternative class.

For each represented $m$, the lower bound of Theorem~\ref{thm:location-scale-v2} applies to every level-$\delta$ test, including an algorithm that also tests other mass scales. It remains valid even if the test is supplied with $m$. Thus the single algorithm above attains the minimax sample order at each represented mass.
\end{proof}

The allocation \eqref{eq:fixed-threshold-allocation} is tuned to the fixed threshold through $J_\ell$. Its lower confidence bounds remain jointly valid on their reported bins. The following extension retains the fixed-threshold rate while also supplying bounds across the entire hierarchy.

\begin{remark}[Combining the fixed-threshold and common allocations]
\label{rem:combined-adaptation-allocation}
Reserve half the lower-tail error budget for each construction. For every bin $j=1,\ldots,2^\ell$ at every level $\ell=1,\ldots,L$, use
\begin{equation*}
\widetilde{\alpha}_{\ell,j}
=\frac{18\delta}{\pi^4\ell^2j^2}
+\begin{cases}
\displaystyle\frac{\delta}{4J_\ell^2},
&1\le j\le J_\ell,\\[4pt]
0,&J_\ell<j\le2^\ell.
\end{cases}
\end{equation*}
The first component sums to at most $\delta/2$ over the entire hierarchy. The preceding geometric-count argument bounds the second component's sum by $\delta/2$. Thus the combined lower bounds have simultaneous coverage at least $1-\delta$ over all bins, supporting valid comparisons at every threshold.

At the threshold used to define $J_\ell$, the combined level is at least $\delta/(4J_\ell^2)$, so the fixed-threshold minimax order is retained. At every other threshold, it is at least the level from the original allocation with budget $\delta/2$, so Theorem~\ref{thm:location-upper-v2} supplies its stated power bound up to constant factors. Increasing a bin's error level enlarges its rejection region, which gives both comparisons. All allocations are fixed before the audit outcomes.

For joint lower- and upper-bound reporting, first split the overall confidence error budget between the two tails as in Proposition~\ref{prop:kl-bounds-v2}, then apply the construction within the lower-tail share. This changes the detection rates only by constant factors.
\end{remark}

The combined allocation thus retains the minimax rate at the prespecified threshold and the bound of Theorem~\ref{thm:location-upper-v2} at other thresholds. We leave to future work whether one allocation can attain the fixed-threshold minimax rate at every threshold and mass scale.

\subsection{Detection without uniform elevation}
\label{app:new-average}

Uniform excess lets a contained bin inherit the full gap. With average excess, trimming an interval to complete bins can discard some of its positive gain. The next calculation controls that loss and determines how fine the grid must be.

\begin{lemma}[Trimming an interval]
\label{lem:new-trim}
Suppose $S\subset[0,t)$ is an interval with mass $m_S=F(S)>0$ and average excess $\Delta_S=U_{p,t}(S)/m_S>0$. Let a quantile partition have bin mass $q\le m_S\Delta_S/\{4(1-t)\}$, and let $S'$ be the union of all its complete bins inside $S$, up to $F$-null sets. Then
\begin{equation}
\begin{aligned}
F(S')&\ge m_S/2,\\
U_{p,t}(S')&\ge m_S\Delta_S/2,\\
\E[Y\mid p(X)\in S']&\ge t+\Delta_S/2.
\end{aligned}
\label{eq:new-trimming}
\end{equation}
\end{lemma}

\begin{proof}
Only the two end pieces are removed, so $F(S\setminus S')\le2q$. Since $\mu-t\le1-t$,
\begin{equation*}
U_{p,t}(S')\ge m_S\Delta_S-2q(1-t)\ge m_S\Delta_S/2.
\end{equation*}
Also $\Delta_S\le1-t$, giving $2q\le m_S/2$ and hence $F(S')\ge m_S/2$. Finally $F(S')\le m_S$, so $U_{p,t}(S')/F(S')\ge \Delta_S/2$.
\end{proof}

Let $H(v)=F([0,v])$ be the score CDF. Use the dyadic quantile partitions with bin masses $2^{-\ell}$, $\ell\ge1$. Bin endpoints and containment can equivalently be defined in the uniform coordinate $H(p(X))$; the atomless assumption makes this representation valid up to null sets. At level $\ell$, let $W_{\ell,j,k}$ be the window of $k$ consecutive bins ending at bin $j$, where $1\le k\le j\le2^\ell$. Assign its lower bound the budget
\begin{equation}
\alpha_{\ell,j,k}=\frac{216\delta}{\pi^6\ell^2j^2k^2}.
\label{eq:new-window-allocation}
\end{equation}
The sum over all windows and levels is at most $\delta$. At a fixed sample size, reject if a tested window below $t$ has lower bound above $t$.

\begin{theorem}[Detection with average excess]
\label{thm:new-average}
The window algorithm has type-I error at most $\delta$ under $\mu\le t$ almost everywhere below $t$. For an interval $S\subset[0,t)$ of mass $m_S$ and average excess $0<\Delta_S\le\min(t,1-t)/4$, its power is at least $1-\beta$ for
\begin{equation}
\begin{aligned}
n\ge{}&C\frac{t(1-t)}{m_S\Delta_S^2}\left\{
\log\left(1+\frac{F_t^-}{m_S\delta}\right)\right.\\
&\left.{}+\log\frac{1}{\Delta_S}
+\log\log\frac{4}{m_S}+\log\frac{1}{\beta}\right\}.
\end{aligned}
\label{eq:new-average-rate}
\end{equation}
For a finite hierarchy through level $L$, the same statement holds provided $2^{-L}\le m_S\Delta_S/\{4(1-t)\}$. Consequently, for the class of intervals of mass at least $m$ and average excess at least $\Delta$, with $m\le F_t^-/2$, the lower bound in Theorem~\ref{thm:location-scale-v2} still applies, and the upper bound has its order up to the two additional logarithmic terms displayed above, with $m,\Delta$ in place of $m_S,\Delta_S$.
\end{theorem}

\begin{proof}
Conditional binomial validity and \eqref{eq:new-window-allocation} give simultaneous lower coverage. Under the null, every window below $t$ has mean at most $t$, proving type-I control.

For power, choose the coarsest level with $q=2^{-\ell}\le m_S\Delta_S/\{4(1-t)\}$. Then $q>m_S\Delta_S/\{8(1-t)\}$. Lemma~\ref{lem:new-trim} gives a tested window $S'$ of mass at least $m_S/2$ and mean at least $t+\Delta_S/2$. Its ending position satisfies $j\le F_t^-/q$, its length satisfies $k\le m_S/q$, and
\begin{equation*}
\ell\le 1+\log_2\frac{4(1-t)}{m_S\Delta_S}.
\end{equation*}
Thus
\begin{equation*}
\begin{aligned}
\log(1/\alpha_{\ell,j,k})\le{}&C_0\left\{
\log\left(1+\frac{F_t^-}{m_S\delta}\right)\right.\\
&\left.{}+\log\frac{1}{\Delta_S}+\log\log\frac{4}{m_S}\right\}.
\end{aligned}
\end{equation*}
Here $\log\ell$ is bounded by a constant times $\log\log(4/m_S)+\log(1/\Delta_S)$; $F_t^-/m_S\ge1$ and $\Delta_S\le1/4$ absorb fixed constants. Lemma~\ref{lem:new-fixed-set} with $q_C\ge m_S/2$ and $g=\Delta_S/2$ proves \eqref{eq:new-average-rate}. The finite-depth condition ensures this level is included.

To obtain a uniform upper bound for the minimum-mass class, partition any witnessing interval of mass $m_S\ge m$ into $\lfloor m_S/m\rfloor$ consecutive intervals of equal mass. Each piece has mass in $[m,2m)$, and at least one has average excess at least $\Delta$. Apply the preceding argument to that piece using $\Delta$ as a lower bound on its average excess. The trimming and power calculations remain valid with any smaller positive excess parameter in place of the actual $\Delta_S$. Its mass is comparable to $m$, giving the stated upper order. The lower bound transfers because uniformly elevated intervals form a subclass of these average-excess alternatives.
\end{proof}

To report rule-out safety guarantees alongside window detections, we can also construct upper bounds for partition bins, sharing the total error budget between the two families. Those disjoint bins support the union argument of Appendix~\ref{app:certificates}; overlapping windows do not supply the same additivity.

\subsection{Fine-bin detection and consistency}
\label{app:new-consistency}

The trimming argument also finds an unsafe bin, but using that bin alone loses observations compared with testing the entire window. This gives both a quantitative bound for average-excess intervals and a consistency result for unsafe measurable score sets.

\begin{proposition}[Fine-bin detection and consistency]
\label{prop:new-consistency}
Assign the dyadic bins the lower-tail budgets $\alpha_{\ell,j}=36\delta/(\pi^4\ell^2j^2)$. For an interval of mass $m_S$ and average excess $\Delta_S$ as in Theorem~\ref{thm:new-average}, the single-bin algorithm has power at least $1-\beta$ when the required level is included and
\begin{equation}
\begin{aligned}
n\ge{}&C\frac{t(1-t)}{m_S\Delta_S^3}\left\{
\log\left(1+\frac{F_t^-}{m_S\delta}\right)\right.\\
&\left.{}+\log\frac{1}{\Delta_S}
+\log\log\frac{4}{m_S}+\log\frac{1}{\beta}\right\}.
\end{aligned}
\label{eq:new-single-average-rate}
\end{equation}
More generally, if $\mu>t$ on a below-threshold set of positive probability, then an algorithm with deterministic depths $L_n\to\infty$ and these same budgets has rejection probability tending to one as $n\to\infty$. At each fixed $n$, its type-I error is at most $\delta$.
\end{proposition}

\begin{proof}
At the level used in Lemma~\ref{lem:new-trim}, the complete-bin union has average excess at least $\Delta_S/2$. At least one bin in that union therefore has excess at least $\Delta_S/2$. Its mass is greater than $m_S\Delta_S/\{8(1-t)\}$, and its index and level obey the preceding logarithmic bounds. Lemma~\ref{lem:new-fixed-set} proves \eqref{eq:new-single-average-rate}.

For the general claim, choose a measurable $A\subset[0,t)$ with $U_{p,t}(A)>0$. This is possible when $\mu>t$ on a set of positive probability. Finite Borel measures on the real line are regular, so there is a relatively open $O\subset[0,t)$ containing $A$ up to a null set with $F(O\setminus A)<U_{p,t}(A)/2$. Since $|\mu-t|\le1$, $U_{p,t}(O)>0$. Decompose $O$ into its countably many disjoint interval components. Absolute summability of their integrals implies that at least one component $S$ has $U_{p,t}(S)>0$.

The first part, or the same trimming argument with any positive lower gap parameter, supplies a fixed dyadic bin $C\subset S$ with positive mean excess. It enters the tested hierarchy for all sufficiently large $n$. Its budget is fixed and positive, $N_C/n\to F(C)>0$, and its empirical mean converges to $\theta_C>t$. Hence its KL rejection statistic diverges and it is eventually rejected almost surely on a coupled infinite i.i.d. sequence. This implies power tending to one. The sum of the budgets proves fixed-$n$ type-I control.
\end{proof}

Consistency concerns each fixed violation as $n$ grows, whereas the mass and excess restrictions yield a sample bound uniform over an alternative class.

\section{Rule-out safety guarantees at finite resolution}
\label{app:certificates}

A rule-out safety guarantee obtained from bin-mean bounds depends on the partition. A bin can have nonpositive gain even when a strict subset has positive gain, regardless of how precisely its mean is known.

Fix grid edges $0=b_0<\cdots<b_K=1$. Let $B_k=[b_{k-1},b_k)$, with the top bin including 1, and let $\cB$ be this full-support partition. Write
\begin{equation*}
 h_{\cB} \coloneq \max_k(b_k-b_{k-1}),\qquad
 \tau_{\cB}(t) \coloneq \max\{b_k:b_k\le t\}.
\end{equation*}
Let $\cB^-(t)$ contain the full bins whose upper edges are at most $\tau_{\cB}(t)$. For each positive-mass bin, write $\theta_B=\E[Y\mid p(X)\in B]$, and assume the intervals satisfy the following simultaneous coverage guarantee
\begin{equation*}
\begin{aligned}
 \mathcal{E}_\delta^{\mathrm{bin}}
 & \coloneq \{\forall B:q_B>0,\
 L_B\le\theta_B\le U_B\},\\
 \Prob(\mathcal{E}_\delta^{\mathrm{bin}})
 &\ge1-\delta.
\end{aligned}
\end{equation*}
\label{app:masking}

\begin{proposition}[Within-bin masking]
\label{prop:masking-v2}
Fix $t\in(0,1)$, a bin $B\subset[0,t)$ with $F(B)>0$, and a measurable subset $S\subset B$ with $0<F(S)<F(B)$. Write $f \coloneq F(S)/F(B)\in(0,1)$. Put $\mu=t+\Delta$ on $S$ and $\mu=0$ on $B\setminus S$, where $0<\Delta\le1-t$. Then
\begin{equation}
 \E[Y\mid p(X)\in B]=f(t+\Delta).
\end{equation}
Consequently, the bin-mean inequality $\E[Y\mid p(X)\in B]\le t$ holds despite the unsafe subset if and only if $f\le t/(t+\Delta)$. No amount of additional sampling can make that bin-mean constraint exclude the masked slice.
\end{proposition}

\begin{proof}
The construction gives $\theta_B=f(t+\Delta)$, so $\theta_B\le t$ exactly when $f\le t/(t+\Delta)$. Meanwhile the elevated subset has $G_t(S)=F(S)\Delta/(1-t)>0$. Thus a nonpositive-gain conclusion for the whole bin can coexist with positive gain on $S$. More observations can determine $\theta_B$ more precisely, but that mean alone cannot exclude an unsafe subset.
\end{proof}

The same calculation describes what a finer tested set can reveal. For $C\subset B$ with $F(C)>0$,
\begin{equation*}
\E[Y\mid p(X)\in C]=\frac{F(C\cap S)}{F(C)}(t+\Delta).
\end{equation*}
Its mean exceeds $t$ exactly when $F(C\cap S)/F(C)>t/(t+\Delta)$. Containment in the elevated set is sufficient, but the overlap condition states precisely how much dilution the mean can tolerate.

For unions of complete bins, in contrast, additivity transfers an upper bound on each mean directly to an upper bound on the gain. We first prove this implication deterministically, then apply it on the simultaneous coverage event.

\begin{lemma}[Transfer from bin means to union gains]
\label{lem:partition-transfer-v2}
Let $Q$ be any probability law for $(p(X),Y)$ with $p(X)\in[0,1]$ and $\E_Q|Y|<\infty$, and let $\cB$ be the fixed full-support bin grid above. Suppose each positive-$Q$-mass bin has an upper bound $U_B\ge\E_Q[Y\mid p(X)\in B]$. For every threshold $t\in(0,1)$ and every union $A$ of bins in $\cB^-(t)$ whose positive-$Q$-mass constituents satisfy $U_B\le t$,
\begin{equation}
 \E_Q[(Y-t)\1\{p(X)\in A\}]\le0.
\end{equation}
The bins in $\cB^-(t)$ have union $[0,\tau_{\cB}(t))$, where $0\le t-\tau_{\cB}(t)<h_{\cB}$.
\end{lemma}

\begin{proof}[Proof of Lemma~\ref{lem:partition-transfer-v2}]
Integrability of $Y$ makes every positive-mass bin mean and every restricted expectation used below finite. Fix a threshold $t\in(0,1)$ and a bin $B\in\cB^-(t)$ with $Q(p(X)\in B)>0$. Write
\begin{equation*}
 q_B^Q \coloneq Q(p(X)\in B),\qquad \theta_B^Q \coloneq \E_Q[Y\mid p(X)\in B].
\end{equation*}
The assumed upper bound and the comparison $U_B\le t$ give
\begin{equation*}
 \theta_B^Q\le U_B\le t.
\end{equation*}
The bin's contribution to the gain from changing rule-out decisions to action is
\begin{equation*}
\begin{aligned}
&\E_Q[(Y-t)\1\{p(X)\in B\}]\\
&\quad=\E_Q[Y\1\{p(X)\in B\}]-tQ(p(X)\in B)\\
&\quad=q_B^Q\theta_B^Q-tq_B^Q
=q_B^Q(\theta_B^Q-t)\le0.
\end{aligned}
\end{equation*}
The second equality is the definition of the conditional mean on a positive-mass bin. The last inequality uses both $q_B^Q\ge0$ and $\theta_B^Q-t\le0$.

Now let $A$ be any union of eligible bins whose positive-$Q$-mass members satisfy $U_B\le t$. The bins are disjoint. A zero-$Q$-mass bin contributes zero, while the preceding calculation controls every positive-mass member. Finite additivity therefore gives
\begin{equation*}
\begin{aligned}
&\E_Q[(Y-t)\1\{p(X)\in A\}]\\
&\quad=\sum_{\substack{B\in\cB\\B\subseteq A}}
\E_Q[(Y-t)\1\{p(X)\in B\}]\le0.
\end{aligned}
\end{equation*}

The definitions of $\cB^-(t)$ and $\tau_{\cB}(t)$ identify the resolved score region: the eligible full bins have union $[0,\tau_{\cB}(t))$. If $t$ is a grid edge, then $\tau_{\cB}(t)=t$. Otherwise $t$ and $\tau_{\cB}(t)$ lie in the same specified bin, so $0<t-\tau_{\cB}(t)<h_{\cB}$. Since $t$ was arbitrary, the deterministic implication holds for every threshold.
\end{proof}

The comparison $U_B\le t$ establishes rule-out safety for every union assembled from bins satisfying that comparison. The policy is rule-out safe relative to the entire fixed collection $\mathcal{A}_{\cB,t}$ when every positive-mass eligible bin satisfies $U_B\le t$.

\begin{theorem}[Simultaneous rule-out safety guarantees for bin unions]
\label{thm:cutoff-v2}
Suppose $\Prob(\mathcal{E}_\delta^{\mathrm{bin}})\ge1-\delta$. With probability at least $1-\delta$, simultaneously for every threshold $t\in(0,1)$  and every union $A$ of bins in $\cB^-(t)$ whose positive-mass constituents satisfy $U_B\le t$,
\begin{equation}
 \E[(Y-t)\1\{p(X)\in A\}]\le0.
\end{equation}
For a given $t$, define the fixed collection of bin unions
\begin{equation}
 \mathcal{A}_{\cB,t}
  \coloneq \left\{\bigcup_{B\in\mathcal{S}}B:\mathcal{S}\subseteq\cB^-(t)\right\}.
\end{equation}
For every such threshold $t$, if every positive-mass bin in $\cB^-(t)$ satisfies $U_B\le t$, the threshold policy is rule-out safe relative to $\mathcal{A}_{\cB,t}$. This collection covers $[0,\tau_{\cB}(t))$ and leaves a boundary buffer $[\tau_{\cB}(t),t)$ of score width less than $h_{\cB}$.
\end{theorem}

\begin{proof}[Proof of Theorem~\ref{thm:cutoff-v2}]
On the simultaneous coverage event, each passing bin has $\theta_B\le U_B\le t$. Lemma~\ref{lem:partition-transfer-v2}, applied to the population distribution, gives nonpositive gain for every union of these disjoint bins. If all eligible bins pass, every member of $\mathcal{A}_{\cB,t}$ meets that premise, giving rule-out safety for the whole family. The lemma also supplies the covered region and its boundary-width statement. The same event contains no threshold, so these implications hold for every $t$; its probability is at least $1-\delta$.
\end{proof}

Algorithm~\ref{alg:bin-interval-report} computes the intervals used in Theorem~\ref{thm:cutoff-v2}. The intervals do not depend on a threshold, so they can be compared with any $t$ after they are reported. Their lower endpoints are the one-sided Bernoulli--KL bounds that Algorithm~\ref{alg:quantile-bin-audit} compares with $t$, and their upper endpoints come from the same inversion in the other tail. We use the Bernoulli--KL intervals of Appendix~\ref{app:confidence}, and any other construction there with simultaneous coverage can replace them.

\begin{algorithm}[tb]
\caption{Bin-interval report for rule-out safety}
\label{alg:bin-interval-report}
\begin{algorithmic}[1]
\REQUIRE partition $\cB$ and positive budgets $\alpha_B^-,\alpha_B^+$ with $\sum_B(\alpha_B^-+\alpha_B^+)\le\delta$, fixed independently of the sample; sample $(X_i,Y_i)_{i=1}^n$
\ENSURE intervals $[L_B,U_B]$ for $B\in\cB$
\FOR{$B\in\cB$}
\STATE $[L_B,U_B]\gets[L_B^{\mathrm{KL}},U_B^{\mathrm{KL}}]$
\ENDFOR
\RETURN $\{[L_B,U_B]:B\in\cB\}$
\end{algorithmic}
\end{algorithm}

\subsection{Distinct operating and utility thresholds}
\label{app:new-two-thresholds}

So far, the same threshold has determined both who receives action and the tradeoff between false positives and false negatives. We can separate these roles by letting $c$ determine the policy and $u$ determine the error costs. Bin eligibility then depends on $c$, while comparing its mean with $u$ determines the sign of the gain.

\begin{theorem}[Two-threshold extension]
\label{thm:new-two-thresholds}
Fix operating threshold $c\in(0,1)$ and utility threshold $u\in(0,1)$. The policy takes action when $p(X)\ge c$, and a change on $S\subset[0,c)$ has gain
\begin{equation}
G_{c,u}(S)=\frac{\E[(Y-u)\1\{p(X)\in S\}]}{1-u}.
\label{eq:new-two-threshold-gain}
\end{equation}
For any fixed partition with simultaneous bin-mean bounds, the same coverage event supports $L_B>u\Rightarrow G_{c,u}(B)>0$ and $U_B\le u\Rightarrow G_{c,u}(B)\le0$ for complete bins below $c$, simultaneously for all $c,u\in(0,1)$. Nonpositive gains add over disjoint passing bins.

For fixed known atomless $F$, write $F_c^-=F([0,c))$. Testing $\mu\le u$ below $c$ against an unknown interval of mass at least $m$ on which $\mu\ge u+\Delta$ almost everywhere has minimax rate
\begin{equation}
\Theta\left[\frac{u(1-u)}{m\Delta^2}\left\{\log\left(1+\frac{F_c^-}{m\delta}\right)+\log\frac{1}{\beta}\right\}\right]
\label{eq:new-two-threshold-rate}
\end{equation}
for $m\le F_c^-/2$, with the same interior-utility, local-excess, and error-cap conditions as Theorem~\ref{thm:location-scale-v2}, replacing $t$ there by $u$.
\end{theorem}

\begin{proof}
For a bin below $c$, \eqref{eq:new-two-threshold-gain} equals $F(B)(\theta_B-u)/(1-u)$. All comparisons and disjoint-union implications therefore hold on the original common coverage event, which contains neither $c$ nor $u$.

For the minimax claim define the increasing piecewise-linear bijection
\begin{equation*}
h_{c,u}(x)=
\begin{cases}
ux/c,&0\le x<c,\\
u+(1-u)(x-c)/(1-c),&c\le x\le1.
\end{cases}
\end{equation*}
The transformed score $p'=h_{c,u}\circ p$ has known atomless pushforward distribution $F'$. It satisfies $p(X)<c$ exactly when $p'(X)<u$, and $F'([0,u))=F_c^-$. This invertible transformation maps intervals to intervals, preserves their probability masses, and preserves conditional outcome means through $\mu'(h_{c,u}(x))=\mu(x)$ almost everywhere. It therefore maps the two-threshold null and alternative exactly onto the testing problem of Theorem~\ref{thm:location-scale-v2} at threshold $u$, for every distribution in either class. Transforming observations in either direction also maps every test to a test with identical error probabilities and sample size. The minimax sample sizes are consequently equal, and Theorem~\ref{thm:location-scale-v2} gives \eqref{eq:new-two-threshold-rate}.
\end{proof}

The common confidence intervals support all pairs $(c,u)$ simultaneously. For the rate result, the pair is fixed, and the invertible transformation transfers the testing problem to Theorem~\ref{thm:location-scale-v2}.

\section{Rule-out safety guarantees and detection within groups}
\label{app:groups}

We can apply the bin-union argument under the conditional distribution for each specified group. Simultaneous bounds over the group--bin intersections give rule-out safety guarantees for all groups, including overlapping groups.

Let $\cG$ be a finite class of possibly overlapping group indicators and define $C_{g,B}=\{p(X)\in B,g(X)=1\}$, $q_{g,B}=\Prob(C_{g,B})$, and $\theta_{g,B}=\E[Y\mid C_{g,B}]$ for positive-mass bins. Define the joint coverage event by
\begin{equation*}
 \mathcal{E}_\delta
  \coloneq \{\forall(g,B):q_{g,B}>0,\ L_{g,B}\le\theta_{g,B}\le U_{g,B}\}.
\end{equation*}

\begin{theorem}[Simultaneous rule-out safety guarantees within groups]
\label{thm:cutoff-groups-v2}
Suppose $\Prob(\mathcal{E}_\delta)\ge1-\delta$. With probability at least $1-\delta$, simultaneously for every threshold $t\in(0,1)$ , every specified group $g$ with $\Prob\{g(X)=1\}>0$, and every union $A$ of bins in $\cB^-(t)$ whose positive-mass group--bins satisfy $U_{g,B}\le t$,
\begin{equation}
 \E[(Y-t)\1\{p(X)\in A\}\mid g(X)=1]\le0.
\end{equation}
For every such threshold $t$ and group $g$, if every positive-mass group--bin with $B\in\cB^-(t)$ satisfies $U_{g,B}\le t$, the threshold policy is rule-out safe within group $g$ relative to the fixed collection
\begin{equation}
 \mathcal{A}_{\cB,t}
  \coloneq \left\{\bigcup_{B\in\mathcal{S}}B:\mathcal{S}\subseteq\cB^-(t)\right\}.
\end{equation}
This collection covers $[0,\tau_{\cB}(t))$ and leaves the same boundary buffer of score width less than $h_{\cB}$. The simultaneous-coverage argument permits overlapping groups and does not assume independence among bin statistics.
\end{theorem}

\begin{proof}[Proof of Theorem~\ref{thm:cutoff-groups-v2}]
On the common coverage event, fix a positive-probability group $g$ and work under $D_g=D(\cdot\mid g=1)$. A bin has positive mass under $D_g$ exactly when its joint group--bin mass is positive, and its conditional mean is $\theta_{g,B}$. A passing bin therefore has mean at most $U_{g,B}\le t$. Lemma~\ref{lem:partition-transfer-v2} gives nonpositive gain for every union of these disjoint score bins within $g$. If all eligible bins pass, it also gives the full eligible union family and its boundary-width statement. The same coverage event supports every threshold and group, with no independence or disjointness assumption on the groups. Its probability is at least $1-\delta$, proving the simultaneous conclusion.
\end{proof}

For detection, choose positive specified group--bin budgets satisfying
\begin{equation*}
 \sum_{g,\ell,j}\alpha_{g,\ell,j}\le\delta.
\end{equation*}
For
\begin{equation*}
 C_{g,\ell,j} \coloneq \{p(X)\in B_{\ell,j},\ g(X)=1\},
\end{equation*}
write $q_{g,\ell,j} \coloneq \Prob(C_{g,\ell,j})$ and $\theta_{g,\ell,j} \coloneq \E[Y\mid C_{g,\ell,j}]$ when $q_{g,\ell,j}>0$, and define
\begin{equation*}
 L_{g,\ell,j}^{\mathrm{KL}}
  \coloneq L_{C_{g,\ell,j},n}^{\mathrm{KL}}(\alpha_{g,\ell,j}).
\end{equation*}
With probability at least $1-\delta$, every reported lower bound for a positive-mass group--bin is at most its corresponding conditional mean, even when groups overlap. Equal division of a hierarchy-bin budget across the specified groups provides one admissible allocation. The bin mass in the detection rate is the unconditional joint probability $q_{g,\ell,j}$.

\begin{theorem}[Detection within a group--bin intersection]
\label{thm:location-groups-v2}
Under the specified group audit above, for every $\varepsilon\in(0,1/2)$ and $\bar{\alpha},\bar{\beta}\in(0,1)$ with $\bar{\alpha}+\bar{\beta}<1$, uniformly over $t\in[\varepsilon,1-\varepsilon]$, bins whose allocation satisfies $\alpha_{g,\ell,j}\in(0,\bar{\alpha}]$, and $\beta\in(0,\bar{\beta}]$ as $\Delta\to0$, a sufficient total labeled sample size for any positive-mass group--bin $C=C_{g,\ell,j}$ below $t$ with $\theta_C\ge t+\Delta$ to satisfy $\Prob\{L_{g,\ell,j}^{\mathrm{KL}}>t\}\ge1-\beta$ is
\begin{equation}
 O_{\varepsilon,\bar{\alpha},\bar{\beta}}\!\left(
 \frac{t(1-t)}{q_C\Delta^2}
 \left\{\log\frac{1}{\alpha_{g,\ell,j}}+\log\frac{1}{\beta}\right\}
 \right)
\end{equation}
labeled observations.
\end{theorem}

\begin{proof}[Proof of Theorem~\ref{thm:location-groups-v2}]
Fix a positive-mass group--bin $C=C_{g,\ell,j}$ and define
\begin{equation*}
 A_i \coloneq \1\{p(X_i)\in B_{\ell,j}\}\1\{g_i=1\},
\end{equation*}
where $g_i$ is observation $i$'s membership indicator for the specified group $g$. Because the audit observations are i.i.d. and the group and score bin were specified before observing outcomes, the pairs $(A_i,Y_i)$ satisfy the setup of Lemma~\ref{lem:random-count-kl-v2} with
\begin{equation*}
 q=q_C,
\qquad \theta=\theta_C,
 \qquad \alpha=\alpha_{g,\ell,j}.
\end{equation*}
Suppose $B_{\ell,j}\subset[0,t)$ and $\theta_C\ge t+\Delta$. Apply the detection clause of Lemma~\ref{lem:random-count-kl-v2} with caps $\bar{\alpha},\bar{\beta}$, bin mass $q_C$, and allocation $\alpha_{g,\ell,j}$. It gives the sufficient sample order displayed in the theorem. Its mass parameter is the actual intersection probability $q_C$, which proves the detection conclusion and its total audit-sample scaling.

\end{proof}

The detection bound depends on joint mass because only members of the group in the affected bin inform its mean. To see why the two marginal prevalences cannot replace that mass, we give their sharp universal lower bound.

\begin{lemma}[Sharp marginal lower bound for group--bin mass]
\label{lem:group-cell-mass-v2}
Let $G$ and $B$ be any two measurable events, and write $r \coloneq \Prob(G)$, $s \coloneq \Prob(B)$, and $q \coloneq \Prob(G\cap B)$. Then
\begin{equation}
 q\ge\max\{0,r+s-1\}.
\end{equation}
This bound is sharp, and the marginals alone do not imply $q\ge rs$.
\end{lemma}

\begin{proof}
Let $r=\Prob(G)$ and $s=\Prob(B)$. Inclusion--exclusion and nonnegativity give $\Prob(G\cap B)\ge\max\{0,r+s-1\}$. For sharpness put $a=\max\{0,r+s-1\}$ and assign masses $a$, $r-a$, $s-a$, and $1-r-s+a$ to $G\cap B$, $G\setminus B$, $B\setminus G$, and $(G\cup B)^c$. These masses are nonnegative, have the required marginals, and attain intersection mass $a$.
\end{proof}

Independence gives $q=rs$. More generally, $\Prob(G\mid B)\ge\rho$ implies $q\ge\rho s$ when $s>0$.

\section{Confidence bounds for conditional means}
\label{app:confidence}
\label{sec:formal-inference-v2}

We construct simultaneous confidence bounds for the conditional means used in the detection tests and rule-out safety guarantees. Let $C$ range over a finite family of $M$ conditioning events fixed independently of the audit sample; if an independent design sample specifies the family, we condition on that sample. Write $I_{C,i}=\1\{(X_i,Y_i)\in C\}$, $q_C=\Prob(C)$, $N_C=\sum_{i=1}^{n}I_{C,i}$, and $\theta_C=\E[Y\mid C]$ when $q_C>0$. When $N_C>0$, let $\bar{Y}_C=N_C^{-1}\sum_{i=1}^{n}I_{C,i}Y_i$.

Conditional on the count in a fixed bin or group--bin intersection, the selected outcomes are i.i.d. from its conditional population distribution. This reduces coverage to a familiar mean-estimation problem, first for binary outcomes using Bernoulli--KL inversion and then for bounded outcomes using Hoeffding and empirical-Bernstein bounds.

\subsection{Bernoulli--KL intervals}

We use Bernoulli Chernoff inversion to construct simultaneous two-sided cell-mean intervals \cite{hoeffding_probability_1963}. Choose positive budgets with $\sum_C(\alpha_C^-+\alpha_C^+)\le\delta$. For $N_C>0$, define
\begin{align*}
 L_C^{\mathrm{KL}}
 & \coloneq \inf\{u\in[0,\bar{Y}_C]:
 N_C\kl(\bar{Y}_C,u)\le\log(1/\alpha_C^-)\},\\
 U_C^{\mathrm{KL}}
 & \coloneq \sup\{u\in[\bar{Y}_C,1]:
 N_C\kl(\bar{Y}_C,u)\le\log(1/\alpha_C^+)\},
\end{align*}
and report $[0,1]$ when $N_C=0$.

\begin{proposition}[Simultaneous Bernoulli--KL cell bounds]
\label{prop:kl-bounds-v2}
Assume the audit observations are i.i.d.\ with $Y\in\{0,1\}$, and fix the finite specified family independently of the audit sample. Equivalently, an independent design sample may fix the family, after which the conclusion holds conditionally on that design sample. Then
\begin{equation}
\begin{aligned}
&\Prob\left(\forall C\text{ with }q_C>0:
L_C^{\mathrm{KL}}\le\theta_C\le U_C^{\mathrm{KL}}\right)\\
&\quad\ge1-\sum_C(\alpha_C^-+\alpha_C^+)\ge1-\delta.
\end{aligned}
\end{equation}
The conclusion remains valid under random cell counts and overlapping groups.
\end{proposition}

\begin{proof}[Proof of Proposition~\ref{prop:kl-bounds-v2}]
Fix a cell $C$ with $q_C>0$. By the conditional sampling argument above, its outcome count given $N_C=r$ has distribution $\operatorname{Binomial}(r,\theta_C)$ for every supported count $r$.

For each realized pair $(N_C,S_C)$, where $S_C=N_C\bar{Y}_C$ is the integer success count, the two KL inversion sets are closed sublevel sets of a lower-semicontinuous extended-valued function on the corresponding compact interval. Their infimum and supremum are therefore attained. Because the pair takes values in a finite set, both reported endpoints are measurable functions of $(N_C,S_C)$.

When $r=0$, the reported interval is $[0,1]$, so coverage holds deterministically. Fix a count $r\ge1$ with positive probability. The Bernoulli endpoint cases are also deterministic. If $\theta_C=0$, every selected label equals zero almost surely, so $\bar{Y}_C=L_C^{\mathrm{KL}}=0$ and the interval contains the truth. If $\theta_C=1$, every selected label equals one almost surely, so $\bar{Y}_C=U_C^{\mathrm{KL}}=1$ and the interval again contains the truth. It remains to treat $0<\theta_C<1$.

Consider lower-endpoint failure. Since the lower inversion set contains $\bar{Y}_C$, one always has $L_C^{\mathrm{KL}}\le\bar{Y}_C$. Thus $L_C^{\mathrm{KL}}>\theta_C$ requires $\bar{Y}_C\ge\theta_C$. It also means that the candidate $u=\theta_C$ is absent from the inversion set, so
\begin{equation*}
 r\kl(\bar{Y}_C,\theta_C)>\log(1/\alpha_C^-).
\end{equation*}
Define the finite set of success counts capable of producing this event by
\begin{equation*}
\begin{aligned}
 \mathcal{K}_r^- \coloneq \left\{ \right.
 &s\in\{0,\ldots,r\}:
 \frac{s}{r}\ge\theta_C,\\
 &r\kl\!\left(\frac{s}{r},\theta_C\right)>\log(1/\alpha_C^-)
 \left.\right\}.
\end{aligned}
\end{equation*}
If $\mathcal{K}_r^-$ is empty, lower-endpoint failure has probability zero. Otherwise let $s_r^- \coloneq \min\mathcal{K}_r^-$ and $z_r^- \coloneq s_r^-/r$. The map $x\mapsto\kl(x,\theta_C)$ is nondecreasing for $x\ge\theta_C$, so lower-endpoint failure is contained in the binomial upper-tail event $\{r\bar{Y}_C\ge s_r^-\}$. Bernoulli Chernoff gives
\begin{align*}
 \Prob\left(L_C^{\mathrm{KL}}>\theta_C\mid N_C=r\right)
 &\le \Prob\left(\bar{Y}_C\ge z_r^-\mid N_C=r\right)\\
 &\le \exp\{-r\kl(z_r^-,\theta_C)\}
 <\alpha_C^-.
\end{align*}

The upper endpoint follows from the corresponding lower tail. Since the upper inversion set contains $\bar{Y}_C$, failure $U_C^{\mathrm{KL}}<\theta_C$ requires $\bar{Y}_C\le\theta_C$ and exclusion of the candidate $u=\theta_C$, hence
\begin{equation*}
 r\kl(\bar{Y}_C,\theta_C)>\log(1/\alpha_C^+).
\end{equation*}
Define
\begin{equation*}
\begin{aligned}
 \mathcal{K}_r^+ \coloneq \left\{ \right.
 & s \in\{0,\ldots,r\}:
 \frac{s}{r}\le\theta_C,\\
 & r\kl\!\left(\frac{s}{r},\theta_C\right)>\log(1/\alpha_C^+)
 \left. \right\}.
\end{aligned}
\end{equation*}
If this set is empty, upper-endpoint failure has probability zero. Otherwise put $s_r^+ \coloneq \max\mathcal{K}_r^+$ and $z_r^+ \coloneq s_r^+/r$. The map $x\mapsto\kl(x,\theta_C)$ is nonincreasing for $x\le\theta_C$, so upper-endpoint failure is contained in $\{r\bar{Y}_C\le s_r^+\}$. The lower-tail Bernoulli Chernoff bound gives
\begin{align*}
 \Prob\left(U_C^{\mathrm{KL}}<\theta_C\mid N_C=r\right)
 &\le \Prob\left(\bar{Y}_C\le z_r^+\mid N_C=r\right)\\
 &\le \exp\{-r\kl(z_r^+,\theta_C)\}
 <\alpha_C^+.
\end{align*}

Averaging these inequalities over only the positive-probability count events, while assigning zero contribution to impossible counts, preserves both one-sided bounds. Summing the two failure probabilities over the fixed specified family gives
\begin{equation*}
\begin{aligned}
 \Prob\Bigl(\exists C\text{ with }q_C>0:\
 &\theta_C\notin[L_C^{\mathrm{KL}},U_C^{\mathrm{KL}}]
 \Bigr)\\
 &\le\sum_C(\alpha_C^-+\alpha_C^+)
 \le\delta.
\end{aligned}
\end{equation*}
The union bound uses no independence among cell statistics and therefore allows overlapping groups.
\end{proof}

\subsection{Hoeffding intervals for bounded outcomes}

Set $a_{\mathrm{H}}=\log(2M/\delta)$ and
\begin{equation*}
\begin{aligned}
 L_C^{\mathrm{H}}
 & \coloneq \max\{0,\bar{Y}_C-\sqrt{a_{\mathrm{H}}/(2N_C)}\},\\
 U_C^{\mathrm{H}}
 & \coloneq \min\{1,\bar{Y}_C+\sqrt{a_{\mathrm{H}}/(2N_C)}\}
 \qquad(N_C>0).
\end{aligned}
\end{equation*}
When $N_C=0$, report $(L_C^{\mathrm{H}},U_C^{\mathrm{H}})=(0,1)$.

\begin{theorem}[Simultaneous finite-sample cell bounds]
\label{thm:finite-bounds-v2}
Assume the audit observations are i.i.d., $Y\in[0,1]$, and the finite specified cell family is fixed independently of the audit sample. Equivalently, an independent design sample may fix the family, after which the conclusion holds conditionally on that design sample. Then
\begin{equation}
 \Prob\left(\forall C\text{ with }q_C>0:\
 L_C^{\mathrm{H}}\le\theta_C\le U_C^{\mathrm{H}}\right)\ge1-\delta.
\end{equation}
For cells with $q_C=0$, report $[0,1]$. The conclusion remains valid for overlapping groups and dependent cell statistics.
\end{theorem}

\begin{proof}[Proof of Theorem~\ref{thm:finite-bounds-v2}]
Fix a positive-mass conditioning event $C$ and condition on any supported count $N_C=r>0$. The selected outcomes are i.i.d. in $[0,1]$ with mean $\theta_C$.

Hoeffding's inequality gives
\begin{equation*}
\begin{aligned}
 \Prob\left(
 \bar{Y}_C-\theta_C>\sqrt{a_{\mathrm{H}}/(2r)}
 \mid N_C=r\right)
 &\le e^{-a_{\mathrm{H}}}\\
 &=\frac{\delta}{2M}
\end{aligned}
\end{equation*}
and
\begin{equation*}
\begin{aligned}
 \Prob\left(
 \theta_C-\bar{Y}_C>\sqrt{a_{\mathrm{H}}/(2r)}
 \mid N_C=r\right)
 &\le e^{-a_{\mathrm{H}}}\\
 &=\frac{\delta}{2M}.
\end{aligned}
\end{equation*}
The truncations at $0$ and $1$ cannot invalidate coverage because $\theta_C\in[0,1]$. When $N_C=0$, the interval is $[0,1]$ and covers with probability one. Unsupported count values have probability zero and contribute nothing to total probability. Averaging the two conditional inequalities over the supported values of $N_C$ therefore yields
\begin{equation*}
\begin{aligned}
 \Prob(\theta_C<L_C^{\mathrm{H}})&\le\frac{\delta}{2M},\\
 \Prob(\theta_C>U_C^{\mathrm{H}})&\le\frac{\delta}{2M}.
\end{aligned}
\end{equation*}
There are at most $M$ positive-mass cells. Summing their two failure probabilities gives
\begin{equation*}
\begin{aligned}
 \Prob\Bigl(\exists C\text{ with }q_C>0:\
 &\theta_C\notin[L_C^{\mathrm{H}},U_C^{\mathrm{H}}]
 \Bigr)\\
 &\le\delta.
\end{aligned}
\end{equation*}
No step factors the joint distribution across cells. Overlapping groups therefore reuse observations without affecting validity.
\end{proof}

We can also bound the sample needed for the Hoeffding intervals to resolve every comparison in a specified family when the means are separated from their thresholds. In the proposition below, $(L_C,U_C)$ denotes $(L_C^{\mathrm{H}},U_C^{\mathrm{H}})$.

\begin{proposition}[Hoeffding separation at a uniform cell margin]
\label{prop:power-v2}
Under the i.i.d.\ bounded-outcome setup of Theorem~\ref{thm:finite-bounds-v2}, fix $\delta,\beta\in(0,1)$ and a collection of at most $M$ specified cells, each with mass at least $q>0$. Fix a comparison threshold $c_C\in[0,1]$ for each cell and a margin $s\in(0,1)$. A labeled sample size of order
\begin{equation}
 \frac{1}{qs^2}\log\frac{2M}{\min\{\delta,\beta\}}
\end{equation}
is sufficient to place every upper endpoint below $c_C$ with probability at least $1-\beta$ whenever every $\theta_C\le c_C-s$. The same sample order places every lower endpoint above $c_C$ with probability at least $1-\beta$ whenever every $\theta_C\ge c_C+s$.
\end{proposition}

\begin{proof}[Proof of Proposition~\ref{prop:power-v2}]
Put
\begin{equation*}
 A_\delta \coloneq \log\frac{2M}{\delta},\qquad
 A_\beta \coloneq \log\frac{2M}{\beta},
\end{equation*}
\begin{equation*}
 b \coloneq \frac{(\sqrt{A_\delta}+\sqrt{A_\beta})^2}{2s^2},
 \qquad k \coloneq \lfloor b\rfloor+1,
\end{equation*}
and define the required expected in-cell count
\begin{equation*}
 \mu_\star \coloneq k+A_\beta+\sqrt{A_\beta^2+2kA_\beta}.
\end{equation*}
It is enough to take
\begin{equation*}
 n\ge\left\lceil\frac{\mu_\star}{q}\right\rceil.
\end{equation*}
To establish both endpoint comparisons under this condition, define
\begin{equation*}
 \rho \coloneq \sqrt{\frac{A_\delta}{2k}},
 \qquad
 \tau \coloneq \sqrt{\frac{A_\beta}{2k}}.
\end{equation*}
The definition $k=\lfloor b\rfloor+1$ implies $k>b$, including when $b$ is an integer. Hence
\begin{align*}
 \rho+\tau
 &=\frac{\sqrt{A_\delta}+\sqrt{A_\beta}}{\sqrt{2k}}\\
 &<\frac{\sqrt{A_\delta}+\sqrt{A_\beta}}{\sqrt{2b}}
 =s.
\end{align*}
Choose the deterministic deviation level
\begin{equation*}
 d \coloneq \frac{\tau+s-\rho}{2}.
\end{equation*}
Since $\rho+\tau<s$,
\begin{equation*}
 \tau<d<s-\rho.
\end{equation*}
It follows that
\begin{equation*}
\begin{aligned}
\exp(-2kd^2)&<\exp(-2k\tau^2)
=e^{-A_\beta}=\frac{\beta}{2M},\\
\rho+d&<s.
\end{aligned}
\end{equation*}

First control the random cell counts. Fix a considered cell $C$, let $q_C=\Prob(C)\ge q$, and write $\mu_C \coloneq nq_C$. Then $N_C\sim\mathrm{Binomial}(n,q_C)$. The sample-size assumption gives
\begin{equation*}
 \mu_C\ge nq\ge q\left\lceil\frac{\mu_\star}{q}\right\rceil
 \ge\mu_\star>k.
\end{equation*}
A binomial lower-tail Chernoff bound yields
\begin{equation*}
 \Prob(N_C<k)
 \le\exp\left\{-\frac{(\mu_C-k)^2}{2\mu_C}\right\}.
\end{equation*}
For $\mu>k$, define $f(\mu) \coloneq (\mu-k)^2/(2\mu)$. Differentiating gives
\begin{equation*}
 f'(\mu)=\frac{1}{2}-\frac{k^2}{2\mu^2}>0.
\end{equation*}
Thus $f(\mu_C)\ge f(\mu_\star)$. The number $\mu_\star$ is the larger solution of
\begin{equation*}
 \frac{(\mu-k)^2}{2\mu}=A_\beta.
\end{equation*}
Indeed, multiplying through by $2\mu$ produces $\mu^2-2(k+A_\beta)\mu+k^2=0$, whose larger root is $k+A_\beta+\sqrt{A_\beta^2+2kA_\beta}$. Consequently
\begin{equation*}
 \Prob(N_C<k)\le e^{-A_\beta}=\frac{\beta}{2M}.
\end{equation*}
A union bound over at most $M$ considered cells shows that all considered counts are at least $k$, except on an event of probability at most $\beta/2$.

Now condition on any realized count $N_C=r\ge k$. As in the proof of Theorem~\ref{thm:finite-bounds-v2}, the $r$ selected outcomes are independent draws from the conditional distribution of $Y$ given $C$. Hoeffding's inequality at deviation $d$ gives
\begin{equation*}
 \Prob(\bar{Y}_C-\theta_C\ge d\mid N_C=r)
 \le e^{-2rd^2}
 \le e^{-2kd^2}
 <\frac{\beta}{2M}.
\end{equation*}
Averaging over $r\ge k$ and union bounding over considered cells costs less than another $\beta/2$. Therefore, outside a total event of probability at most $\beta$, every considered cell has $N_C\ge k$ and $\bar{Y}_C<\theta_C+d$. On the count event, the confidence radius obeys
\begin{equation*}
 \sqrt{\frac{A_\delta}{2N_C}}
 \le\sqrt{\frac{A_\delta}{2k}}=\rho.
\end{equation*}
Under the premise $\theta_C\le c_C-s$, truncation at one cannot increase the upper endpoint, so
\begin{equation*}
 U_C
 \le\bar{Y}_C+\sqrt{\frac{A_\delta}{2N_C}}
 <\theta_C+d+\rho
 \le c_C-s+d+\rho
 <c_C.
\end{equation*}
This proves the simultaneous upper-endpoint conclusion.

For the simultaneous lower-endpoint conclusion, use the lower-tail form of Hoeffding at the same deviation $d$:
\begin{equation*}
 \Prob(\theta_C-\bar{Y}_C\ge d\mid N_C=r)
 \le e^{-2rd^2}
 \le e^{-2kd^2}
 <\frac{\beta}{2M}.
\end{equation*}
The identical count event and union accounting show that, with probability at least $1-\beta$, every considered cell has $\bar{Y}_C>\theta_C-d$ and confidence radius at most $\rho$. Under $\theta_C\ge c_C+s$, truncation at zero cannot decrease the lower endpoint, and
\begin{equation*}
 L_C
 \ge\bar{Y}_C-\sqrt{\frac{A_\delta}{2N_C}}
 >\theta_C-d-\rho
 \ge c_C+s-d-\rho
 >c_C.
\end{equation*}
This proves the simultaneous lower-endpoint conclusion. It remains to trace the order statement. Put
\begin{equation*}
 \Lambda \coloneq \log\frac{2M}{\min\{\delta,\beta\}}.
\end{equation*}
Then $A_\delta,A_\beta\le\Lambda$, $A_\delta+A_\beta\le2\Lambda$, and $\Lambda\ge\log 2$. First,
\begin{equation*}
 (\sqrt{A_\delta}+\sqrt{A_\beta})^2
 \le2(A_\delta+A_\beta),
\end{equation*}
so the defining quantity $b$ inside $k=\lfloor b\rfloor+1$ is at most $4s^{-2}\Lambda$. Because $s\in(0,1)$ and $\Lambda\ge\log 2$, the additive one in $k\le b+1$ is absorbed uniformly; hence $k=O(s^{-2}\Lambda)$. Next,
\begin{equation*}
 \sqrt{A_\beta^2+2kA_\beta}\le A_\beta+k,
\end{equation*}
because squaring the nonnegative sides reduces to $A_\beta^2+2kA_\beta\le A_\beta^2+2kA_\beta+k^2$. Hence $\mu_\star\le2(k+A_\beta)$ and therefore
\begin{equation*}
\mu_\star=O(s^{-2}\Lambda).
\end{equation*}
Finally, $n=\lceil\mu_\star/q\rceil\le\mu_\star/q+1$. Since $q\le1$, $s<1$, and $\Lambda\ge\log2$, this final additive one is also absorbed by a universal multiple of $q^{-1}s^{-2}\Lambda$. This gives the stated total-sample sufficient order; every larger $n$ retains the guarantee.
\end{proof}

\subsection{Variance-sensitive fixed-sample bounds}

For $N_C=r\ge2$, let $S_C^2$ be the unbiased in-cell sample variance, set $a_{\mathrm{EB}}=\log(2M/\delta)$, and define
\begin{equation*}
 U_C^{\mathrm{EB}}
  \coloneq \min\left\{1,\bar{Y}_C+\sqrt{\frac{2S_C^2a_{\mathrm{EB}}}{r}}
 +\frac{7a_{\mathrm{EB}}}{3(r-1)}\right\},
\end{equation*}
with $U_C^{\mathrm{EB}}=1$ for $N_C\le1$.

\begin{proposition}[Simultaneous empirical-Bernstein upper bounds]
\label{prop:eb-v2}
Assume the audit observations are i.i.d., $Y\in[0,1]$, and the finite specified cell family is fixed independently of the audit sample. Equivalently, an independent design sample may fix the family, after which the conclusion holds conditionally on that design sample. Then
\begin{equation}
 \Prob\left(\forall C\text{ with }q_C>0:\ \theta_C\le U_C^{\mathrm{EB}}\right)
 \ge1-\delta.
\end{equation}
The conclusion remains valid for overlapping groups and random cell counts.
\end{proposition}

Applying the same upper-bound construction to $1-Y$ and subtracting from 1 gives the lower counterpart. Allocate separate error budgets to the two directions when reporting both.

\begin{proof}[Proof of Proposition~\ref{prop:eb-v2}]
Fix a cell $C$ with $q_C>0$ and condition first on any supported random-count event $N_C=r$. If $r\le1$, then $U_C^{\mathrm{EB}}=1$, and $\theta_C\le1$ gives coverage deterministically. Suppose therefore that $r\ge2$.

Conditional on $N_C=r$, the selected outcomes are i.i.d. in $[0,1]$ with mean $\theta_C$, empirical mean $\bar{Y}_C$, and unbiased empirical variance $S_C^2$.

Maurer--Pontil Theorem~4 \cite{maurer_empirical_2009} uses the observable variance
\begin{equation*}
 \frac{1}{r(r-1)}\sum_{i<j}(Z_i-Z_j)^2.
\end{equation*}
The identity
\begin{equation*}
 \sum_{i<j}(Z_i-Z_j)^2=r\sum_{i=1}^r(Z_i-\bar{Z})^2
\end{equation*}
shows that this quantity equals the unbiased sample variance $(r-1)^{-1}\sum_i(Z_i-\bar{Z})^2$ used here. The theorem's one-sided empirical-Bernstein inequality states that, for $r\ge2$ i.i.d. variables $Z_1,\ldots,Z_r\in[0,1]$ with mean $\theta$, empirical mean $\bar{Z}$, and unbiased sample variance $S^2$, with probability at least $1-\eta$,
\begin{equation*}
 \theta\le \bar{Z}+
 \sqrt{\frac{2S^2\log(2/\eta)}{r}}
 +\frac{7\log(2/\eta)}{3(r-1)}.
\end{equation*}
Apply this result with $Z_j$ equal to the in-cell labels and $\eta=\delta/M$. Since $\log(2/\eta)=\log(2M/\delta)=a_{\mathrm{EB}}$, this gives
\begin{equation*}
 \Prob(\theta_C>U_C^{\mathrm{EB}}\mid N_C=r)\le\frac{\delta}{M}.
\end{equation*}
Truncation at one preserves the event because $\theta_C\le1$. Unsupported count values have probability zero; averaging over the supported values of $N_C$ gives the same unconditional inequality. A union bound over at most $M$ cells with $q_C>0$ now yields
\begin{equation*}
 \Prob\left(\exists C:q_C>0,\ \theta_C>U_C^{\mathrm{EB}}\right)
 \le M\frac{\delta}{M}=\delta.
\end{equation*}
This argument never uses independence between cell statistics, so overlapping groups are allowed.
\end{proof}

\subsection{Missing outcomes}
\label{app:new-missing}

When some outcomes are unobserved, we can bound each bin's event rate by completing the missing outcomes with zeros and ones. Confidence bounds for the two completed outcomes then give lower and upper bounds for the original mean.

\begin{proposition}[Conservative completion]
\label{prop:new-missing}
Let $(p(X_i),Y_i,M_i)$ be i.i.d. records, where $M_i=1$ means the outcome is observed. No restriction is imposed on the dependence of $M$ on $p(X)$ or $Y$. Define the observable completions $Y^-=MY$ and $Y^+=MY+1-M$. For a fixed bin or group--bin intersection $C$, let $L_C^-$ be a valid lower bound on $\E[Y^-\mid C]$ and $U_C^+$ a valid upper bound on $\E[Y^+\mid C]$. If the sum of the one-sided error allocations over all reported sets and these two directions is at most $\delta$, then simultaneously
\begin{equation}
\label{eq:new-missing-coverage}
L_C^-\le\E[Y\mid C]\le U_C^+
\end{equation}
for every reported positive-mass set, with probability at least $1-\delta$. The rule-out conclusions therefore remain valid without assuming outcomes are missing at random.
\end{proposition}

\begin{proof}
Pointwise $Y^-\le Y\le Y^+$, so the same order holds after conditioning on $C$. Each completion is a binary measurable function of an i.i.d. record. Conditional on the set's sample count, its completed outcomes are i.i.d. Bernoulli with their respective conditional means. The Bernoulli bounds therefore apply separately to both completions. A union bound followed by the mean ordering proves the result. The two completions need not be independent.
\end{proof}

The width between the two completion means is $\rho_C=\Prob(M=0\mid C)$. For example, a true excess of $\Delta$ leaves a lower-completion excess of at least $\Delta-\rho_C$. If $\rho_C\le\Delta/2$, the fixed-set lemma still applies with gap $\Delta/2$. If $\rho_C>t$, then $\E[Y^+\mid C]>t$, so its upper confidence bound also exceeds $t$ on the coverage event.

\subsection{Sampling ruled-out cases}
\label{app:conditional-sampling}

Sampling directly from the ruled-out population changes the probability of observing a score set while preserving its conditional event rate.

\begin{proposition}[Sampling only ruled-out cases]
\label{prop:new-conditional-sampling}
Fix $t_0$ independently of the audit and suppose records are sampled i.i.d. from $D^-=D(\cdot\mid p(X)<t_0)$, with $F_{t_0}^-=\Prob(p(X)<t_0)>0$. Conditional bin means for $C\subset[0,t_0)$ are unchanged, but their probabilities become $\Prob_{D^-}(C)=\Prob_D(C)/F_{t_0}^-$. For any utility threshold $u$ and such score set $S$,
\begin{equation}
\label{eq:new-conditional-gain}
G_{t_0,u}(S)=\frac{F_{t_0}^-}{1-u}\E_{D^-}[(Y-u)\1\{p(X)\in S\}].
\end{equation}
Thus gain signs and bin-mean comparisons are preserved. Applying the detection theorem to the conditional distribution replaces population mass $m$ by $m/F_{t_0}^-$; in particular its leading conditional-audit sample factor is $u(1-u)F_{t_0}^-/(m\Delta^2)$, with the corresponding search and error terms.
\end{proposition}

\begin{proof}
For $C\subset[0,t_0)$, conditioning on $C$ already implies $p(X)<t_0$, proving the mean identity. The probability and integral identities follow from the definition of conditional expectation. The new sample factor follows by substitution in the same i.i.d. theorem, or directly in Lemma~\ref{lem:new-fixed-set}.
\end{proof}

In this sampling model, the audit assesses sets within $[0,t_0)$, and sample size counts draws from that conditional population. The full-population sample count in Theorem~\ref{thm:location-scale-v2} instead includes observations outside the rule-out region.

\subsection{Confidence sequences for repeated inspection}

For a fixed bin or group--bin intersection $C$, let $Y_{C,r}$ be its $r$-th observed outcome and let $\mathcal{F}_{C,r}$ be the filtration generated by its first $r$ outcomes. Predictable bets under the stated conditional-mean premise will give a nonnegative supermartingale, so Ville's inequality can control crossings under repeated inspection.

For each candidate mean $\theta\in[0,1]$, choose bets through a jointly measurable candidate-and-history rule. For fixed $\theta$, each $\lambda_{C,j}(\theta)$ is $\mathcal{F}_{C,j-1}$-measurable and keeps its factor nonnegative. Define
\begin{equation*}
\begin{aligned}
 \mathcal{K}_{C,0}(\theta)&=1,\\
 \mathcal{K}_{C,r}(\theta)
 &=\prod_{j=1}^r
 \{1+\lambda_{C,j}(\theta)(Y_{C,j}-\theta)\}.
\end{aligned}
\end{equation*}
Choose fixed budgets $\delta_C>0$ with $\sum_C\delta_C\le\delta$, and reject a candidate once its capital crosses $1/\delta_C$. Let $\mathcal{A}_{C,r}$ contain the candidates not rejected through in-cell time $r$. Use a measurable reported endpoint and set
\begin{equation*}
\begin{aligned}
 U_{C,r}^{\mathrm{bet}} \coloneq {}&
 \begin{cases}
 \sup\mathcal{A}_{C,r},&\mathcal{A}_{C,r}\ne\varnothing,\ r\ge2,\\
 1,&\mathcal{A}_{C,r}=\varnothing\text{ or }r\le1.
 \end{cases}
\end{aligned}
\end{equation*}
This construction follows predictable betting for bounded means
\cite{waudby-smith_estimating_2024}.

\begin{proposition}[Simultaneous betting confidence sequences]
\label{prop:betting-v2}
For every specified cell $C$ with positive mass, assume that $Y_{C,r}\in[0,1]$ is adapted to $\mathcal{F}_{C,r}$ and satisfies
\begin{equation}
 \E[Y_{C,r}\mid\mathcal{F}_{C,r-1}]=\theta_C
 \quad\text{almost surely for every }r\ge1.
\end{equation}
The protocol runs each betting process above once along its arrival filtration, with predictable bets and nonnegative capital. Then
\begin{equation}
 \Prob\left(
   \forall C\text{ with }q_C>0,\ \forall r\ge0:\
   \theta_C\le U_{C,r}^{\mathrm{bet}}
 \right)\ge1-\delta.
\end{equation}
The premise holds, in particular, for every fixed specified cell under i.i.d.\ global audit observations with $Y\in[0,1]$.
\end{proposition}

Applying this construction to $1-Y$ and subtracting its upper bound from 1 gives a lower bound. Allocate separate error budgets to the two directions when reporting both.

\begin{proof}[Proof of Proposition~\ref{prop:betting-v2}]
Fix a cell $C$ with $q_C>0$. Predictability makes $\lambda_{C,j}(\theta_C)$ measurable with respect to $\mathcal{F}_{C,j-1}$. Therefore
\begin{align*}
 &\E\!\left[
  1+\lambda_{C,j}(\theta_C)(Y_{C,j}-\theta_C)
  \mid\mathcal{F}_{C,j-1}\right]\\
 &\qquad=1+\lambda_{C,j}(\theta_C)
 \{\E[Y_{C,j}\mid\mathcal{F}_{C,j-1}]-\theta_C\}=1.
\end{align*}
Multiplying by the preceding capital and taking conditional expectations gives
\begin{equation*}
 \E[\mathcal{K}_{C,j}(\theta_C)\mid\mathcal{F}_{C,j-1}]
 =\mathcal{K}_{C,j-1}(\theta_C).
\end{equation*}
The factor constraint makes the capital nonnegative, and its initial value is one. Hence $\{\mathcal{K}_{C,j}(\theta_C)\}_{j\ge0}$ is a nonnegative martingale and therefore also a nonnegative supermartingale.

Ville's inequality now gives
\begin{equation*}
 \Prob\left(\sup_{j\ge0}\mathcal{K}_{C,j}(\theta_C)
       \ge\frac{1}{\delta_C}\right)\le\delta_C.
\end{equation*}
On the complementary event, the true candidate $\theta_C$ is never rejected. Since $U_{C,r}^{\mathrm{bet}}=1$ for $r\le1$, coverage at those counts follows from $\theta_C\le1$. For $r\ge2$, the nonrejected set contains $\theta_C$ and is therefore nonempty; the definition then gives $U_{C,r}^{\mathrm{bet}}=\sup\mathcal{A}_{C,r}\ge\theta_C$. Thus $\theta_C\le U_{C,r}^{\mathrm{bet}}$ simultaneously for every $r$. Taking a union bound over the positive-mass cells yields total failure probability at most $\sum_C\delta_C\le\delta$. Dependence created by overlapping groups is irrelevant because the union bound uses only the marginal Ville guarantee for each cell.

It remains to verify that a fixed specified cell in an i.i.d.\ global audit stream satisfies the premise. Define $A_{C,i} \coloneq I_{C,i}$ and
\begin{equation*}
\begin{aligned}
 T_{C,0}& \coloneq 0,\\
 T_{C,r}& \coloneq \inf\{i>T_{C,r-1}:A_{C,i}=1\},\\
 Y_{C,r}& \coloneq Y_{T_{C,r}}.   
\end{aligned}
\end{equation*}
For every fixed $r$, $\Prob(T_{C,r}>n)=\Prob\{\operatorname{Binomial}(n,q_C)<r\}\to0$. A countable intersection therefore makes all arrival indices finite simultaneously almost surely.

To identify the joint distribution of the selected outcomes, let $\nu_C$ denote the conditional distribution of $Y_1$ given $A_{C,1}=1$. For arbitrary Borel sets $D_1,\ldots,D_r\subseteq[0,1]$, sum over the numbers $d_s\ge0$ of nonmembers before successive cell arrivals. Independence of the original observations gives
\begin{align*}
 &\Prob(Y_{C,1}\in D_1,\ldots,Y_{C,r}\in D_r)\\
 &=\sum_{d_1,\ldots,d_r\ge0}
   \prod_{s=1}^r(1-q_C)^{d_s}
   \Prob(A_{C,1}=1,Y_1\in D_s)\\
 &=\prod_{s=1}^r\nu_C(D_s)
   \left\{q_C\sum_{d=0}^\infty(1-q_C)^d\right\}^r
 =\prod_{s=1}^r\nu_C(D_s).
\end{align*}
The factorization holds for every finite collection of Borel sets, so the in-cell arrival sequence is i.i.d. from the conditional law of $Y$ given $C$. Its values remain in $[0,1]$, and
\begin{equation*}
 \E[Y_{C,j}\mid\mathcal{F}_{C,j-1}]=\theta_C.
\end{equation*}
Thus the preceding coverage argument applies. At global audit time $n$, cell $C$ has count $N_C(n)=\sum_{i=1}^nA_{C,i}$. The coverage event holds for every in-cell count $r$, so it also holds after the pathwise substitution $r=N_C(n)$ for every $n$, including any finite data-dependent global inspection time. This transfers in-cell-time validity to monitoring after each global audit arrival.

\end{proof}

\begin{remark}[Confidence constructions and observation protocols]
\label{rem:tighter-v2}
The choice of confidence construction follows the outcome and sampling protocol. Bernoulli--KL inversion yields the binary-outcome algorithm attaining Theorem~\ref{thm:location-scale-v2}, while Hoeffding and empirical-Bernstein bounds allow bounded nonbinary outcomes at a fixed sample size. To inspect an accumulating sample repeatedly, we instead use a betting confidence sequence. Each construction estimates the same specified conditional means, so changing the bound does not change the score sets covered by the rule-out safety guarantee.
\end{remark}

\section{Repeated inspection across the hierarchy}
\label{app:repeated}

We can monitor the full hierarchy by running a continuing betting process for each group--bin intersection and allocating error across intersections and both confidence tails. This extends the preceding time-uniform argument to simultaneous lower and upper bounds throughout the audit.

\begin{definition}[Two-sided betting construction]
\label{def:anytime-hierarchy-v2}
Let audit observations arrive as an i.i.d. sequence. Use the finite hierarchy of Theorem~\ref{thm:location-upper-v2} and fix positive group--cell budgets satisfying $\sum_{g,\ell,j}\alpha_{g,\ell,j}\le\delta$. For every group--cell $C=(B_{\ell,j},g)$ of positive population probability, let $Y_{C,1},Y_{C,2},\ldots$ be the labels in their order of arrival to $C$ and let $\mathcal{F}_{C,r} \coloneq \sigma(Y_{C,1},\ldots,Y_{C,r})$. Allocate $\alpha_C=\alpha_{g,\ell,j}$, and choose positive directional budgets $\alpha_C^-,\alpha_C^+$ with $\alpha_C^-+\alpha_C^+\le\alpha_C$. For every candidate mean $\theta\in[0,1]$, run
\begin{align*}
 \mathcal{K}^{+}_{C,r}(\theta)
 &=\prod_{s=1}^r\{1+\lambda^{+}_{C,s}(\theta)(Y_{C,s}-\theta)\},\\
 \mathcal{K}^{-}_{C,r}(\theta)
 &=\prod_{s=1}^r\{1+\lambda^{-}_{C,s}(\theta)(Y_{C,s}-\theta)\},
\end{align*}
where $\lambda^{\pm}_{C,s}(\theta)$ is $\mathcal{F}_{C,s-1}$-measurable, the candidate-indexed rules and reported endpoints are measurable, every factor is nonnegative, $\lambda^{+}_{C,s}(\theta)\ge0$, and $\lambda^{-}_{C,s}(\theta)\le0$. Reject a candidate from below when $\sup_{u\le r}\mathcal{K}^{+}_{C,u}(\theta)\ge1/\alpha_C^-$ and from above when $\sup_{u\le r}\mathcal{K}^{-}_{C,u}(\theta)\ge1/\alpha_C^+$. Let $\mathcal{C}_{C,r}$ be the candidates not rejected in either direction, and report its convex-hull endpoints
\begin{equation*}
 (L^{\mathrm{bet}}_{C,r},U^{\mathrm{bet}}_{C,r})
  \coloneq (\inf\mathcal{C}_{C,r},\sup\mathcal{C}_{C,r}),
\end{equation*}
using $(0,1)$ if the set is empty.
\end{definition}

\begin{proposition}[Simultaneous confidence bounds under repeated inspection]
\label{prop:anytime-hierarchy-v2}
The two-sided betting construction satisfies
\begin{equation}
\begin{aligned}
\Prob\bigl(&\forall C\text{ with }q_C>0,\ \forall r\ge0:\\
&L^{\mathrm{bet}}_{C,r}\le\theta_C\le U^{\mathrm{bet}}_{C,r}\bigr)
\ge1-\delta.
\end{aligned}
\end{equation}
This joint coverage event supports valid comparisons after every arriving observation and at every threshold, without a new time or threshold correction.
\end{proposition}

\begin{proof}[Proof of Proposition~\ref{prop:anytime-hierarchy-v2}]
Fix a positive-mass cell $C$ and its true mean $\theta_C$. Apply the cellwise Ville argument of Proposition~\ref{prop:betting-v2} to its two capital processes. The positive-bet process uses $Y_{C,r}$ and candidate $\theta_C$; the negative-bet process is the same construction on $1-Y_{C,r}$ with candidate $1-\theta_C$ and the complemented bets. Definition~\ref{def:anytime-hierarchy-v2} supplies the required predictability and nonnegative factors. Their respective crossing probabilities are at most $\alpha_C^-$ and $\alpha_C^+$. Except on an event of probability at most their sum, neither process ever rejects $\theta_C$, so this candidate stays in the accepted set and its convex hull at every in-cell time, including the initial interval $[0,1]$.

Since $\alpha_C^-+\alpha_C^+\le\alpha_C$ and $\sum_C\alpha_C\le\delta$, a union bound gives two-sided coverage for every cell and every in-cell count on one event of probability at least $1-\delta$. Overlap between groups and nesting between bins require no independence. At global time $n$, substitute the realized integer count $r=N_C(n)$ on this common event. Coverage then holds for all global times and any data-dependent inspection time. The event contains no decision threshold, so subsequent threshold comparisons need no further correction.
\end{proof}

\section{Calibration from decision optimality across thresholds}
\label{app:calibration}

At a fixed threshold, vanishing directional regrets place the conditional event rate on the same side of that threshold as the score. Requiring both directions at finitely many thresholds therefore brackets the conditional event rate between neighboring thresholds. We make this bracket explicit before passing to a dense threshold set.

For finite $\cT\subset(0,1)$, define
\begin{equation*}
\begin{aligned}
 t_-(v)& \coloneq \max(\{s\in\cT:s\le v\}\cup\{0\}),\\
 t_+(v)& \coloneq \min(\{s\in\cT:s>v\}\cup\{1\}).
\end{aligned}
\end{equation*}

\begin{theorem}[Finite-grid approximation to calibration]
\label{thm:grid-v2}
The two directional regrets vanish at every threshold in a finite set $\cT$ if and only if
\begin{equation}
  \mu(v)\in[t_-(v),t_+(v)]
\end{equation}
for $F$-almost every $v$. Consequently,
\begin{equation}
 |\mu(v)-v|\le \operatorname{mesh}(\cT\cup\{0,1\})
\end{equation}
on one common full-measure set.
\end{theorem}

\begin{proof}[Proof of Theorem~\ref{thm:grid-v2}]
Suppose both directional regrets vanish at every $s\in\cT$. By Theorem~\ref{thm:decomp-v2}, for each $s$ there is a null set outside which
\begin{equation*}
 v<s\implies\mu(v)\le s,\qquad v\ge s\implies\mu(v)\ge s.
\end{equation*}
Because $Y$ is binary, the conditional mean satisfies $0\le\mu(v)\le1$ outside an additional $F$-null set. The set $\cT$ is finite, so the union of this range-exception set and all threshold-specific exceptional sets is still null. Work outside this common null set and fix $v$. Every $s\in\cT$ with $s>v$ gives $\mu(v)\le s$. Taking the minimum of those thresholds, with the bound $\mu(v)\le1$ if none exists, gives $\mu(v)\le t_+(v)$. Every $s\in\cT$ with $s\le v$ gives $\mu(v)\ge s$. Taking the maximum, with $\mu(v)\ge0$ if none exists, gives $\mu(v)\ge t_-(v)$. This proves the band.

For the reverse implication, assume that $\mu(v)\in[t_-(v),t_+(v)]$ outside a null set. Fix $s\in\cT$. If $v<s$, then $s$ is one of the candidates in the minimum defining $t_+(v)$, so
\begin{equation*}
 \mu(v)\le t_+(v)\le s.
\end{equation*}
If $v\ge s$, then $s$ is one of the candidates in the maximum defining $t_-(v)$, so
\begin{equation*}
 \mu(v)\ge t_-(v)\ge s.
\end{equation*}
Thus $\mu(v)\le s$ below $s$ and $\mu(v)\ge s$ at or above $s$, outside the same null set. The pointwise characterizations in Theorem~\ref{thm:decomp-v2} now give $\UpReg_s(p)=\DownReg_s(p)=0$. Since $s$ was arbitrary, both directional regrets vanish at every threshold in $\cT$. This proves the reverse implication.

The two endpoints $t_-(v)$ and $t_+(v)$ are consecutive elements of $\cT\cup\{0,1\}$. Both $v$ and $\mu(v)$ lie between them on the common full-measure set. Therefore
\begin{equation*}
 |\mu(v)-v|\le t_+(v)-t_-(v)
 \le\operatorname{mesh}(\cT\cup\{0,1\}).
\end{equation*}
\end{proof}

A dense countable threshold set makes these brackets arbitrarily narrow. The following corollary recovers calibration by requiring both directional conditions on one common full-measure set.

\begin{corollary}[Calibration recovered from a dense boundary set]
\label{cor:cal-v2}
Let $\mathcal{D}\subset(0,1)$ be a fixed countable dense set. Then $\Reg_t(p)=0$ for every $t\in\mathcal{D}$ if and only if $\E[Y\mid p(X)]=p(X)$ almost surely.
\end{corollary}

\begin{proof}[Proof of Corollary~\ref{cor:cal-v2}]
Suppose first that $\E[Y\mid p(X)]=p(X)$ almost surely. Then $\mu(v)=v$ for $F$-almost every $v$. For any $t\in\mathcal{D}$, values $v<t$ satisfy $\mu(v)=v<t$, and values $v\ge t$ satisfy $\mu(v)=v\ge t$. Both directional regrets vanish by Theorem~\ref{thm:decomp-v2}. Corollary~\ref{cor:full-swap-decomp-v2} then gives $\Reg_t(p)=0$.

Conversely, suppose $\Reg_t(p)=0$ for every $t\in\mathcal{D}$. Fix $k\ge1$. For each $j=0,\ldots,2^k-1$, density supplies a point
\begin{equation*}
 d_{k,j}\in\mathcal{D}\cap(j2^{-k},(j+1)2^{-k}).
\end{equation*}
Let $\cT_k \coloneq \{d_{k,j}:0\le j\le2^k-1\}$. Consecutive elements of $\cT_k\cup\{0,1\}$ are separated by less than $2^{1-k}$, so
\begin{equation*}
 \operatorname{mesh}(\cT_k\cup\{0,1\})<2^{1-k}.
\end{equation*}
Corollary~\ref{cor:full-swap-decomp-v2} writes $\Reg_t(p)$ as the sum of two nonnegative directional regrets. Hence $\Reg_t(p)=0$ implies $\UpReg_t(p)=\DownReg_t(p)=0$ at every threshold in $\cT_k$, which is the premise needed below. Theorem~\ref{thm:grid-v2} gives a measurable set $E_k$ with $F(E_k)=1$ on which $|\mu(v)-v|<2^{1-k}$. Countable subadditivity gives
\begin{equation*}
\begin{aligned}
 F\left(\bigcap_{k\ge1}E_k\right)
 &=1-F\left(\bigcup_{k\ge1}E_k^c\right)\\
 &\ge1-\sum_{k\ge1}F(E_k^c)=1.
\end{aligned}
\end{equation*}
Thus the intersection has full measure. On that one set the inequality $|\mu(v)-v|<2^{1-k}$ holds for every $k$, forcing $\mu(v)=v$. Therefore $\E[Y\mid p(X)]=p(X)$ almost surely.
\end{proof}

If only rule-out safety is imposed at every threshold, the conclusion is instead $\mu(p(X))\le p(X)$ almost surely. Indeed, on a common full-measure set for a countable dense threshold family, $v<t$ implies $\mu(v)\le t$; letting such thresholds approach $v<1$ from above gives $\mu(v)\le v$, while the endpoint $v=1$ follows from $Y\le1$. The converse follows immediately from $\mu(v)\le v<t$ below each threshold. The complementary directional condition is needed for equality.

For example, $\mu(v)=v/2$ gives rule-out safety at every threshold. At any $t$ with $\Prob\{t\le p(X)<2t\}>0$, the policy takes action for some cases whose conditional event rates are below $t$, so $\DownReg_t(p)>0$.

Approximate calibration also bounds the gain on any below-threshold interval. Define
\begin{equation*}
\operatorname{CutCE}(p)=\sup_I\left|\E[(Y-p(X))\1\{p(X)\in I\}]\right|,
\end{equation*}
where the supremum is over all intervals $I\subseteq[0,1]$ \citep{rossellini_can_2025}. For $I\subset[0,t)$,
\begin{align*}
U_{p,t}(I)={}&\E[(Y-p(X))\1\{p(X)\in I\}]\\
&-\E[(t-p(X))\1\{p(X)\in I\}]\\
\le{}&\operatorname{CutCE}(p).
\end{align*}
Thus $G_t(I)\le\operatorname{CutCE}(p)/(1-t)$. A zero error implies rule-out safety, while the preceding example shows that rule-out safety need not imply calibration.

\subsection{Calibration comparisons and the one-sided distinction}
\label{app:new-calibration-comparisons}

We can also compare rule-out safety with accurate prediction of threshold-decision losses. For binary forecasts, requiring the predicted and realized expected losses to agree for every threshold rule and loss table recovers calibration, which is stronger than the one-sided condition.

\begin{proposition}[Binary threshold-loss reliability]
\label{prop:new-threshold-calibration}
Suppose a binary forecast with event probability $p(X)$ predicts the correct expected loss for every binary threshold decision rule and every binary outcome--action loss table. Then
\begin{equation}
\label{eq:new-threshold-loss-residual}
\E[(Y-p(X))\1\{p(X)\le s\}]=0\quad\text{for every }s\in[0,1].
\end{equation}
This implies calibration, $\E[Y\mid p(X)]=p(X)$ almost surely, and hence full score-conditional rule-out safety at every threshold. The converse implication from rule-out safety to this loss-reliability property is false.
\end{proposition}

\begin{proof}
Take decision $a_s(p(X))=\1\{p(X)\le s\}$ and loss $\ell(y,a)=ya$. Predicted and realized expected losses differ by the displayed residual. Their equality for every $s$ makes the finite signed measure $\nu(A)=\E[(Y-p(X))\1\{p(X)\in A\}]$ vanish on all lower half-lines and on the whole domain. Differences give zero on half-open intervals, and uniqueness of finite signed measures gives $\nu=0$ on all Borel score sets. Its Radon--Nikodym density $\mu(v)-v$ is therefore zero almost everywhere. Calibration implies $\mu(v)=v<t$ below any threshold, proving rule-out safety. Conversely, take $p(X)$ uniform on $[0,1]$ and $\mu(v)=v/2$. Then $\mu(v)\le v$, so rule-out safety holds at every threshold, while $\E[Y-p(X)]=-1/4\ne0$ and even the constant-action loss is not correctly predicted.
\end{proof}

\citet{sahoo_reliable_2021} study threshold calibration for real-outcome forecast distributions. The proposition above formulates a binary analogue through agreement between predicted and realized threshold-decision losses. Equation~\eqref{eq:new-average-calibration} gives the comparison with cutoff calibration error.

\section{Detection with linear population queries}
\label{app:queries}

To quantify how fixed summaries limit score resolution, we consider tests based on exact expectations of a fixed finite family of bounded query functions. The number of queries determines whether these summaries can distinguish a localized violation from a rule-out null.

Fix $t\in(0,1)$ and a score law $F$ that is atomless on $[0,t)$, and write
\begin{equation*}
 F_t^- \coloneq F([0,t))>0.
\end{equation*}
At interval mass $m$, we establish a query complexity of $\Theta(F_t^-/m)$, attained by localized bin-mean queries. The null and alternative laws below preserve $F$ and vary only the score-conditional event rate.

\begin{definition}[Linear statistical-query audit]
\label{def:sq-v2}
A $K$-query audit fixes bounded measurable functions $q_1,\ldots,q_K:[0,1]\times\{0,1\}\to\mathbb{R}$. The population oracle returns
\begin{equation*}
 z_k=\E[q_k(p(X),Y)],\qquad k=1,\ldots,K.
\end{equation*}
The audit's decision is an arbitrary measurable function of $(F,z_1,\ldots,z_K)$. It is
\emph{sound} if it accepts every distribution satisfying $\mu(v)\le t$ for $F$-almost every
$v<t$.
\end{definition}

\begin{definition}[Uniformly elevated interval]
\label{def:violation-v2}
For $m>0$ and $\Delta>0$, an $(m,\Delta)$ violation is an interval $S\subset[0,t)$ with $F(S)\ge m$ such that $\mu(v)\ge t+\Delta$ for $F$-almost every $v\in S$.
\end{definition}

\begin{theorem}[Indistinguishability for finitely many linear queries]
\label{thm:sq-lower-v2}
Fix $t\in(0,1)$ and a score law $F$ that is atomless on $[0,t)$, and write $F_t^- \coloneq F([0,t))>0$. Let $0<\Delta\le\min(t,1-t)$ and $K\ge0$. For every sound $K$-query audit and every $0<m\le F_t^-/(K+1)$, there exist two distributions $P$ and $Q$ with the same score marginal $F$ such that $Q$ satisfies $\mu_Q(v)\le t$ for $F$-almost every $v<t$, $P$ contains an $(m,\Delta)$ violation, and $\E_P[q_k(p(X),Y)]=\E_Q[q_k(p(X),Y)]$ for every fixed query $k$. Consequently, the population audit accepts $P$.
\end{theorem}

\begin{proof}[Proof of Theorem~\ref{thm:sq-lower-v2}]
Because $F$ is atomless on $[0,t)$, the restricted cumulative function
\begin{equation*}
 H(x) \coloneq F([0,x)\cap[0,t)),\qquad x\in[0,t],
\end{equation*}
is continuous, nondecreasing, and runs from $0$ to $F_t^-$. For $j=0,\ldots,K+1$, the bounds $0<m\le F_t^-/(K+1)$ give $jm\in[0,F_t^-]$. Continuity supplies $a_j\in[0,t]$ with $H(a_j)=jm$; choose these points in nondecreasing order. The intervals $I_j=[a_{j-1},a_j)$, $j=1,\ldots,K+1$, are consecutive and pairwise disjoint. Atomlessness removes endpoint mass, so $F(I_j)=H(a_j)-H(a_{j-1})=m$. This construction also covers score laws with gaps.

For a binary outcome, each query is affine in the conditional risk. Define
\begin{equation*}
 b_k(v) \coloneq q_k(v,1)-q_k(v,0).
\end{equation*}
Each $b_k$ is bounded and measurable because $q_k$ is bounded and measurable on the two outcome slices. Consequently, every integral below is finite. For interval $I_j$, define its response vector
\begin{equation*}
 u_j \coloneq \left(\int_{I_j}b_1(v)dF(v),\ldots,
             \int_{I_j}b_K(v)dF(v)\right)\in\mathbb{R}^K.
\end{equation*}
If $K=0$, the response space is $\mathbb{R}^0$ and its sole response vector is zero; set $\gamma_1=1$. If $K\ge1$, there are $K+1$ vectors in a $K$-dimensional space, so they are linearly dependent. In either case there is a nonzero vector $\gamma=(\gamma_1,\ldots,\gamma_{K+1})$ satisfying
\begin{equation*}
 \sum_{j=1}^{K+1}\gamma_j u_j=0.
\end{equation*}
Divide by $\max_j|\gamma_j|$ and, if necessary, multiply by $-1$. After this normalization, $|\gamma_j|\le1$ for all $j$ and $\gamma_{j^*}=1$ for some index $j^*$.

Define the null-admissible conditional risk
\begin{equation*}
 \mu_Q(v) \coloneq 
 \begin{cases}
 t,&v\in\bigcup_{j=1}^{K+1}I_j,\\
 v,&v\notin\bigcup_{j=1}^{K+1}I_j.
 \end{cases}
\end{equation*}
For $v<t$, this function is at most $t$, so $Q$ satisfies the pointwise one-sided condition. Define
\begin{equation*}
 \mu_P(v) \coloneq \mu_Q(v)+\Delta\sum_{j=1}^{K+1}\gamma_j\1\{v\in I_j\}.
\end{equation*}
On any $I_j$, $\mu_P(v)=t+\Delta\gamma_j$. The assumptions $|\gamma_j|\le1$ and $\Delta\le\min(t,1-t)$ imply $0\le t-\Delta\le\mu_P(v)\le t+\Delta\le1$. Off the intervals, $\mu_P=\mu_Q$. Both functions are measurable because they are assembled from the measurable identity map and finitely many interval indicators. They define joint laws with score marginal $F$ through the Bernoulli kernels
\begin{equation*}
\begin{aligned}
 Y\mid p(X)=v&\sim\operatorname{Bernoulli}(\mu_Q(v))
 &&\text{under }Q,\\
 Y\mid p(X)=v&\sim\operatorname{Bernoulli}(\mu_P(v))
 &&\text{under }P,
\end{aligned}
\end{equation*}
respectively. On $I_{j^*}$, $\mu_P=t+\Delta$, so $P$ contains an $(m,\Delta)$ violation.

It remains to verify that every query answer matches. Conditional on $p(X)=v$, the binary outcome has mean $\mu(v)$, and therefore
\begin{equation*}
\begin{aligned}
&\E[q_k(p(X),Y)\mid p(X)=v]\\
&\quad=q_k(v,0)+\mu(v)\{q_k(v,1)-q_k(v,0)\}\\
&\quad=q_k(v,0)+\mu(v)b_k(v).
\end{aligned}
\end{equation*}
The tower property under each of the two measurable Bernoulli kernels now expresses the unconditional query expectation as the integral of this conditional expectation. Subtracting the two finite integrals gives
\begin{equation*}
\begin{aligned}
&\E_P[q_k(p(X),Y)]-\E_Q[q_k(p(X),Y)]\\
&\quad=\int(\mu_P(v)-\mu_Q(v))b_k(v)\,dF(v)\\
&\quad=\Delta\sum_{j=1}^{K+1}\gamma_j\int_{I_j}b_k(v)\,dF(v)\\
&\quad=\Delta\left(\sum_{j=1}^{K+1}\gamma_j u_j\right)_k=0.
\end{aligned}
\end{equation*}
The score marginal also matches by construction. The audit receives exactly the same input under $P$ and $Q$. Soundness forces it to accept $Q$, so it must accept $P$ as well.
\end{proof}

\begin{remark}[Population-query and empirical-sampling models]
Theorem~\ref{thm:sq-lower-v2} equates exact population expectations. Finite-sample vectors $(n^{-1}\sum_i q_k(p(X_i),Y_i))_{k\le K}$ additionally carry variance and distributional information. Section~\ref{sec:location-scale-v2} analyzes that sampling model directly.
\end{remark}

\begin{theorem}[Query complexity at a fixed threshold]
\label{thm:sq-dim-v2}
Fix $t\in(0,1)$ and a score law $F$ that is atomless on $[0,t)$, write $F_t^- \coloneq F([0,t))>0$, and let $m\in(0,F_t^-]$ and $0<\Delta\le\min(t,1-t)$. Within the population linear statistical-query model, every sound audit that rejects every $(m,\Delta)$ violation requires at least $\lfloor F_t^-/m\rfloor$ queries. A localized audit with at most $\lceil2F_t^-/m\rceil$ below-threshold bin-mean queries is sound and rejects every such violation. Thus the optimal query dimension in this model is $\Theta(F_t^-/m)$.
\end{theorem}

\begin{proof}[Proof of Theorem~\ref{thm:sq-dim-v2}]
Let $J \coloneq \lfloor F_t^-/m\rfloor$.

For the lower bound, suppose a sound audit uses $K<J$ queries. Pack $J$ pairwise disjoint consecutive intervals of $F$-mass $m$ inside $[0,t)$. The inequality $K<J=\lfloor F_t^-/m\rfloor$ gives $K+1\le J\le F_t^-/m$, hence $m\le F_t^-/(K+1)$, which is the mass premise of Theorem~\ref{thm:sq-lower-v2}. That proof requires only more intervals than response coordinates. Here $J>K$, so the same nullspace construction produces a null-admissible law and a query-indistinguishable law with an $(m,\Delta)$ violation. The audit accepts the latter, contradicting the requirement that it reject every such violation. Therefore $K\ge J$.

For the upper bound, set $L \coloneq \lceil2F_t^-/m\rceil$ and $q \coloneq F_t^-/L\le m/2$. Apply the continuous restricted cumulative function from the preceding proof at the levels $0,q,\ldots,Lq$. This yields half-open consecutive quantile bins $B_1,\ldots,B_L$ that partition $[0,t)$ up to an $F$-null set and each have positive mass $q$. Because the audit receives $F$, fix the $L$ outcome-mass queries
\begin{equation*}
 r_\ell=\E[Y\1\{p(X)\in B_\ell\}],\qquad \ell=1,\ldots,L,
\end{equation*}
and form $r_\ell/F(B_\ell)$. Accept if and only if every bin mean is at most $t$.

Under a law with $\mu(v)\le t$ almost everywhere below $t$,
\begin{equation*}
 \E[Y\mid p(X)\in B_\ell]
 =\frac{1}{F(B_\ell)}\int_{B_\ell}\mu(v)dF(v)\le t,
\end{equation*}
so the audit is sound.

Now let $S\subset[0,t)$ be an interval with $F(S)\ge m$ and $\mu(v)\ge t+\Delta$ almost everywhere on $S$. The positive-mass bins met by an interval form a consecutive block in the ordered partition, modulo the common set of partition endpoints, which is $F$-null by atomlessness. Some bin must lie in $S$ modulo an $F$-null set. If $S$ meets three or more consecutive bins in positive mass, every bin strictly between its two endpoint bins lies in $S$ modulo endpoint null sets, which proves the claim. Otherwise $S$ meets at most two bins in positive mass. If neither lies in $S$ modulo an $F$-null set, each intersection has mass strictly less than $q$, and therefore
\begin{equation*}
 F(S)<2q\le m.
\end{equation*}
This contradicts $F(S)\ge m$. Hence some $B_\ell$ is contained in $S$ modulo an $F$-null set, and on that bin
\begin{equation*}
 \E[Y\mid p(X)\in B_\ell]
 =\frac{1}{F(B_\ell)}\int_{B_\ell}\mu(v)dF(v)
 \ge t+\Delta>t.
\end{equation*}
The localized audit rejects. Its query count is $L$, which proves the upper bound. To trace the order constants, put $x \coloneq F_t^-/m\ge1$. The lower count obeys $\lfloor x\rfloor\ge x/2$, while the upper count obeys $\lceil2x\rceil\le2x+1\le3x$. Hence the lower and upper query counts differ from $x$ by only universal multiplicative constants, proving the stated $\Theta(F_t^-/m)$ conclusion.
\end{proof}

\section{Experimental protocols and supplementary results}
\label{app:supporting-interval-experiments-v2}

We give the simulation designs and error allocations underlying the empirical demonstrations, followed by supplementary numerical results. All outcomes are generated from the specified laws, with NHANES supplying the observed covariates for the semi-synthetic experiments.

\subsection{Simulation and inference conventions}

We hold the constructed score fixed and repeat each simulation independently 4,000 times at every setting and sample size. For each detection test or comparison panel, we construct fixed-sample Bernoulli--KL intervals with one $0.05$ family-wise error budget shared across its specified bins, grids, groups, and confidence tails. This allocation gives simultaneous 95\% coverage for the corresponding bin means.

We report how often the stated event occurs across the 4,000 simulation replicates and quantify Monte Carlo uncertainty using one-sided Clopper--Pearson bounds. If the event occurs in $k$ of $R$ replicates, with tail allocation $\gamma$, the lower bound is $0$ for $k=0$ and $\operatorname{Beta}^{-1}(\gamma;k,R-k+1)$ otherwise; the upper bound is $1$ for $k=R$ and $\operatorname{Beta}^{-1}(1-\gamma;k+1,R-k)$ otherwise. For a simultaneous Monte Carlo family of $M_{\mathrm{MC}}$ one-sided bounds, use $\gamma=0.05/M_{\mathrm{MC}}$ for each bound. When reporting a minimum over placements, include the underlying placement bounds in this family before taking their minimum. The 63 null checks use the separate upper-bound family specified below. At different sample sizes, the observations may be prefixes of the same simulated sequence, but each size receives a fixed-sample analysis.

\subsection{Interval-detection protocol and supplementary results}

The construction takes $p(X)=tU$ with $U$ uniform on $[0,1]$, so $p$ is uniform below the threshold and every observation receives the rule-out decision. Under the null, every observation has Bernoulli event rate $t=0.20$. Each alternative raises the true event rate to $t+\Delta$ on one contiguous score interval and leaves it at $t$ elsewhere, with $\Delta\in\{0.10,0.20\}$ and interval probability $m\in\{0.25,0.125,0.0625\}$. The tested audit sizes are the powers of two from $512$ through $131{,}072$.

The specified hierarchy contains five nested dyadic partitions, with bin probabilities from $1/2$ through $1/32$. A placement grid crosses each finest-bin position at eight alignment phases, so adjacent tested interval starts differ by at most $1/256$ in ruled-out population mass. The group-specific branch fixes $\Delta=0.20$, applies the same hierarchy within one group of prevalence $0.25$, and extends the audit-size grid through $262{,}144$. Target-group membership is generated independently of the score and affected-interval membership, so probability $0.25m$ of the full simulated dataset belongs jointly to the target group and affected interval. This branch isolates joint-mass thinning for one target group.

We compare the known-interval test, which receives the affected interval, with a grid scan supplied with $m$ and a nested scan over all five partitions. Each rejects when a tested set's lower confidence bound exceeds $t$. The known-interval test assigns its $0.05$ error budget to that set, while the scans distribute the same total budget over the bins in their partition or hierarchy.

To assess sensitivity to location, we evaluate each alternative at every start on the placement mesh. We report the minimum scan detection frequency and the minimum of the simultaneous Monte Carlo lower bounds over those starts. The 80\% detection target is reached at the smallest tested sample size for which this lower bound is at least $0.80$; the known-interval test uses its bound without minimizing over locations. This gives a finite-mesh comparison of the location cost characterized over all intervals by Theorem~\ref{thm:location-scale-v2}.

Figure~\ref{fig:location} reports the operating curves and crossings. Its left panel connects each raw detection frequency to its simultaneous Monte Carlo lower bound and fixes $m=0.0625,\Delta=0.20$. The right panel uses those lower bounds to report crossings for $\Delta=0.20$ across the three interval masses. Table~\ref{tab:location-crossings} gives all six configurations. The known-interval test reaches the target first throughout. Searching over locations increases the crossing, and adaptation across represented masses adds a further increase at $m=0.0625$. Reducing the joint group--bin mass fourfold moves the nested scan fourfold along the tested audit-size grid.

Across 63 null settings, the largest observed rejection rate was $0.85\%$, corresponding to 34 rejections in 4,000 simulated datasets. For these settings, we divide a separate $5\%$ Monte Carlo error budget equally among 63 one-sided Clopper--Pearson upper bounds. The largest upper bound, rounded upward, is $1.42\%$. With simultaneous confidence of at least $95\%$, all 63 rejection probabilities are therefore below the within-audit error target of $5\%$.

\begin{table}[t]
\centering
\caption{Smallest tested sample size at which the Monte Carlo lower confidence bound on detection probability reaches $0.80$. Methods that search for the interval must meet the target at every tested location.}
\label{tab:location-crossings}
\resizebox{\columnwidth}{!}{%
\begin{tabular}{ccrrr}
\toprule
\multicolumn{2}{c}{Planted alternative}
& \multicolumn{3}{c}{Audit size at 80\% detection}\\
\cmidrule(lr){1-2}\cmidrule(lr){3-5}
Mass $m$ & Excess $\Delta$ & Known interval & Grid scan & Nested scan\\
\midrule
\multirow{2}{*}{$0.25$}
 & $0.10$ & $1{,}024$ & $4{,}096$  & $4{,}096$\\
 & $0.20$ & $512$     & $1{,}024$  & $1{,}024$\\
\addlinespace
\multirow{2}{*}{$0.125$}
 & $0.10$ & $2{,}048$ & $8{,}192$  & $8{,}192$\\
 & $0.20$ & $512$     & $2{,}048$  & $2{,}048$\\
\addlinespace
\multirow{2}{*}{$0.0625$}
 & $0.10$ & $4{,}096$ & $16{,}384$ & $32{,}768$\\
 & $0.20$ & $1{,}024$ & $4{,}096$  & $8{,}192$\\
\bottomrule
\end{tabular}}
\end{table}

\subsection{Score-resolution protocol and supplementary results}

The synthetic resolution experiment draws $p(X)$ uniformly on $[0.02,0.60)$ and then draws $Y\mid p(X)\sim\operatorname{Bernoulli}\{\mu(p(X))\}$, where
\begin{equation*}
\mu(p(X))=
\begin{cases}
p(X), &p(X)\in[0.02,0.10)\cup[0.20,0.60),\\
0.60, &p(X)\in[0.10,0.12),\\
0.04, &p(X)\in[0.12,0.20).
\end{cases}
\end{equation*}
The fine bin occupies one fifth of its coarse containing bin, and hence
\begin{equation*}
0.2(0.60)+0.8(0.04)=0.152<0.20<0.60.
\end{equation*}
Since scores are uniform, the event rate among all ruled-out cases is
\begin{equation*}
\begin{aligned}
&\E[Y\mid p(X)<0.20]\\
&\quad=\frac{0.08(0.06)+0.02(0.60)+0.08(0.04)}{0.18}\\
&\quad=\frac{1}{9}.
\end{aligned}
\end{equation*}
The population NPV is therefore approximately $88.9\%$, above the $80\%$ target, so this construction meets the pooled criterion despite the unsafe fine bin.

To compare the two resolutions, we fix full-support partitions with 50 bins of width $0.02$ and 10 bins of width $0.10$. We split one $0.05$ family-wise error budget equally between the partitions, then divide each share across its bins and both confidence tails to obtain simultaneous 95\% coverage. Both partitions use the same simulated datasets at sample sizes $500,1{,}000,2{,}000,5{,}000,10{,}000,20{,}000$, and $50{,}000$. The fine bin has population mass $0.0345$.

The panels of Figure~\ref{fig:bernkl-resolution} summarize these intervals in two ways. The left averages each bin's lower and upper bounds across datasets, so its shading represents the range between averaged bounds. The right compares each dataset's bounds with $t$ to report separately how often the fine-bin violation is detected and coarse-bin rule-out safety is established, with Monte Carlo lower confidence bars.

For example, at sample size $5{,}000$, the average coarse-bin upper bound is $0.2003$, yet we establish coarse-bin rule-out safety on 1,999 of the 4,000 datasets because the corresponding upper bounds are at most $0.20$. This illustrates why the averaged bounds need not cross $t$ when we establish coarse-bin rule-out safety on about half the simulated datasets. At every tested sample size, we neither establish fine-bin rule-out safety nor detect an unsafe coarse bin on any of the 4,000 datasets, so the corresponding curves would coincide at zero. The remaining binwise comparisons are inconclusive.

\subsection{NHANES cohort and fixed score}

The analytic dataset combines twelve public releases. Within each of the 2015--2016 and 2017--2018 cycles, participant records from the Demographics (DEMO), Body Measures (BMX), Blood Pressure (BPX), Total Cholesterol (TCHOL), HDL, and Glycohemoglobin (GHB) releases are linked by \texttt{SEQN}; the cycle-specific tables are then concatenated without survey weights. The two Demographics releases contain $19{,}225$ records. Restricting to adults aged at least 18 leaves $11{,}848$ records; requiring the complete covariate panel excludes $1{,}783$ and leaves $10{,}065$. Systolic blood pressure is the mean of the available first three examination measurements. The five \texttt{RIDRETH1} categories define the race/ethnicity audit strata. The group-localization scenario designates the Non-Hispanic Black stratum (\texttt{RIDRETH1}=4), whose $2{,}150$ complete records provide sufficient empirical mass for group-conditioned audit bins.

The observed covariates and group categories supply the empirical joint distribution for the semi-synthetic population. For each feature $j$, define $z_j=(x_j-a_j)/s_j$ using Table~\ref{tab:nhanes-score}. We combine these standardized covariates with fixed weights to construct the baseline logit and event probability
\begin{equation*}
\eta_0(x)=-2.20+\sum_jw_jz_j,
\qquad
r_0(x)=\operatorname{logit}^{-1}\{\eta_0(x)\}.
\end{equation*}
At the covariate-centered reference point, where every $z_j=0$, the intercept gives event probability $\operatorname{logit}^{-1}(-2.20)=0.0998$. Across the complete-case empirical distribution, $r_0(X)$ has mean $0.195$ and median $0.104$. The fixed weights produce heterogeneous scores over the observed covariate combinations.

Let $A(x)$ indicate a Non-Hispanic Black adult. The function $r_0(x)$ also serves as the initially calibrated score. We construct the score
\begin{equation*}
p(x)=\operatorname{logit}^{-1}
\{\eta_0(x)-cA(x)\},
\qquad
c=0.5625.
\end{equation*}
The offset $c=0.5625$ multiplies the affected group's predicted odds by $e^{-c}=0.570$, preserving its score ordering while leaving the other scores unchanged. We then generate outcomes under the two laws below to examine group-specific underprediction and an unsafe interval with small excess.

\begin{table}[t]
\centering
\caption{Synthetic baseline-score specification. Centers and scales are complete-case empirical
moments; fixed weights multiply the standardized covariates.}
\label{tab:nhanes-score}
\resizebox{\columnwidth}{!}{%
\begin{tabular}{lrrr}
\toprule
Feature & Center $a_j$ & Scale $s_j$ & Weight $w_j$\\
\midrule
Age (years) & $49.063388$ & $18.398723$ & $0.85$\\
Male indicator & $0.483954$ & $0.499742$ & $0.30$\\
Body-mass index & $29.600219$ & $7.208342$ & $0.45$\\
Systolic blood pressure & $125.483491$ & $18.885156$ & $0.55$\\
Total cholesterol & $188.235469$ & $41.576303$ & $0.30$\\
HDL cholesterol & $53.612817$ & $16.525036$ & $-0.35$\\
HbA1c & $5.829806$ & $1.129894$ & $0.75$\\
\bottomrule
\end{tabular}}
\end{table}

\subsection{NHANES outcome generation and supplementary results}

In the group-localization scenario, outcomes follow $Y\mid X=x\sim\operatorname{Bernoulli}(r_0(x))$. Thus $r_0(x)$ is the true event probability while $p(x)$ is the fixed score. The induced score-conditional event rate is
\begin{equation*}
\mu_{\mathrm{group}}(v)=\E[r_0(X)\mid p(X)=v].
\end{equation*}

The resolution scenario retains the same score and uses the true event probability
\begin{equation*}
r_{\mathrm{res}}(x)=
\begin{cases}
0.21,&p(x)\in[0.10,0.12),\\
r_0(x),&\text{otherwise}.
\end{cases}
\end{equation*}
The planted fine-bin rate is $t+0.01=0.21$ at the downstream threshold $t=0.20$. Retaining $r_0$ outside that bin gives the containing coarse bin $[0.10,0.20)$ event rate $0.18435$, on the safe side of the same threshold. The score-conditional event rate is $\mu_{\mathrm{res}}(v)=\E[r_{\mathrm{res}}(X)\mid p(X)=v]$. The two panels use distinct prespecified response laws. Shared covariate draws and latent uniforms couple the two scenarios within each simulated stream.

The fine bin has population mass $0.042921$. Its one-percentage-point event-rate gap and its share of the family-wise error budget make detection require many generated labels. To display that observation burden, the running-size curve extends to $2{,}000{,}000$ draws, which provide about $85{,}842$ fine-bin labels in expectation. Each of the 4,000 simulated streams draws covariate records i.i.d.\ from the empirical distribution, generates observations through size $2{,}000{,}000$, and evaluates fixed prefixes at 500, 1,000, 2,000, 5,000, 10,000, 20,000, 50,000, 100,000, 200,000, 500,000, 1,000,000, and 2,000,000. The full-support grids, five-category race/ethnicity group collection, and 95\% confidence level are fixed before simulation. Each panel receives one $0.05$ family-wise error budget.

The group-localization panel evaluates two fixed score partitions under the same outcome law $r_0(x)$. The partition based on the unperturbed score $r_0(x)$ is the calibrated negative control: it records how often a group--bin lower endpoint exceeds the bin's upper edge when the score equals the true event probability. The partition based on the score $p(x)$ measures the underprediction created by the group offset. One $0.05$ budget first splits equally between these partitions and then equally between the width-$0.02$ and width-$0.01$ grids. Each grid share covers every bin, both tails, the unstratified population, and five race/ethnicity groups. The resolution panel splits its budget equally between the unstratified width-$0.02$ and width-$0.10$ grids, then across each grid's bins and both tails. This allocation matches the synthetic resolution experiment. The plotted bins are reported views of these full families. The left panel makes post-audit comparisons at specified bin edges; the right panel applies the downstream threshold $0.20$ to both grids.

Sample size counts generated draws rather than distinct NHANES participants.

In the left panel of Figure~\ref{fig:nhanes-bernkl}, the red curve reports how often the upper confidence bound on the event rate among all cases with scores in $[0.02,0.04)$ is at most $0.04$. The blue curve reports how often this upper bound is at most $0.04$ while the event-rate lower bound for subgroup members in the same bin exceeds $0.04$. A supplementary comparison using finer bins instead requires a group-specific bin-mean lower bound to exceed the upper edge of either finer bin, $[0.02,0.03)$ or $[0.03,0.04)$. That comparison combines the coarse-bin rule-out safety guarantee at $0.04$ with a group-specific comparison at the finer bin's upper edge. Both combined events use the same family of bin-mean confidence intervals with simultaneous coverage.

In the right panel, coarse safety means that the bin-mean upper endpoint on $[0.10,0.20)$ is at most the threshold $0.20$. The fine-grid conjunction additionally requires the bin-mean lower endpoint on $[0.10,0.12)$ to exceed $0.20$. The simultaneous bounds can therefore establish coarse-bin rule-out safety and detect a violation in the contained fine bin using the same simulated cohort.

Red reports how often coarse-bin rule-out safety is guaranteed, and blue reports how often coarse-bin rule-out safety is guaranteed while a violation is still detected on the same simulated cohort. Both frequencies are computed across the same 4,000 simulated cohorts. Downward error bars are simultaneous one-sided 95\% Clopper--Pearson Monte Carlo lower bounds.
Detection of an unsafe coarse bin and a fine-bin rule-out safety guarantee each occur in at most one of 4,000 simulated cohorts at any displayed size, so their reverse curves would be visually indistinguishable from zero.

\end{document}